\RequirePackage{fix-cm}
\pdfoutput=1
\documentclass[10pt]{article}

\usepackage[T1]{fontenc}
\usepackage[margin=0.84in]{geometry}
\usepackage[hidelinks,pdfauthor={Lngel Kyo},pdftitle={ZipSRAdamW: Masterless 4-Bit AdamW via Emb32/LN32 Protection, Zero-Division Preconditioner-Space Stochastic Rounding, and Single-Pass Fused Triton Kernels},pdfsubject={Machine Learning Systems, Low-Precision Optimization, GPU Kernels, Large Language Models},pdfkeywords={4-bit AdamW, Masterless BF16, Stochastic Rounding, Triton Kernel, CUDA, ROCm, Cautious Optimizer, Memory-Efficient Training}]{hyperref}
\usepackage{url}
\usepackage{booktabs}
\usepackage{array}
\usepackage{amsfonts}
\usepackage{microtype}
\usepackage{amsmath, amssymb, amsthm, mathtools}
\usepackage{graphicx}
\usepackage{adjustbox}
\usepackage{natbib}
\usepackage{flafter}

\makeatletter
\g@addto@macro\@listi{\itemsep=1.5pt\parsep=0pt\topsep=2.5pt}
\makeatother
\let\oldtabular\tabular
\let\endoldtabular\endtabular
\renewenvironment{tabular}[2][c]{\begin{adjustbox}{max width=\textwidth}\oldtabular[#1]{#2}}{\endoldtabular\end{adjustbox}}

\newtheorem{proposition}{Proposition}
\graphicspath{{figures/}}

\newcommand{\BppAoneOneFiveBAdamwTot}{12.00} 
\newcommand{\BppAoneOneFiveBBnbTot}{6.03} 
\newcommand{\BppAoneOneFiveBTorchaoTot}{3.06} 
\newcommand{\BppAoneOneFiveBZipsrS}{1.06} 
\newcommand{\BppAoneOneFiveBZipsrTot}{3.21} 
\newcommand{\BppAoneOneFiveBZipsrW}{2.15} 
\newcommand{\BppAoneOneTwoFourAdamwTot}{12.00} 
\newcommand{\BppAoneOneTwoFourBnbTot}{6.03} 
\newcommand{\BppAoneOneTwoFourTorchaoTot}{3.06} 
\newcommand{\BppAoneOneTwoFourZipsrS}{1.06} 
\newcommand{\BppAoneOneTwoFourZipsrTot}{3.70} 
\newcommand{\BppAoneOneTwoFourZipsrW}{2.63} 
\newcommand{\BppAoneSevenSevenFourAdamwTot}{12.00} 
\newcommand{\BppAoneSevenSevenFourBnbTot}{6.03} 
\newcommand{\BppAoneSevenSevenFourTorchaoTot}{3.06} 
\newcommand{\BppAoneSevenSevenFourZipsrS}{1.06} 
\newcommand{\BppAoneSevenSevenFourZipsrTot}{3.23} 
\newcommand{\BppAoneSevenSevenFourZipsrW}{2.17} 
\newcommand{\BppAoneThreeFourEightBAdamwTot}{12.00} 
\newcommand{\BppAoneThreeFourEightBBnbTot}{6.03} 
\newcommand{\BppAoneThreeFourEightBTorchaoTot}{3.06} 
\newcommand{\BppAoneThreeFourEightBZipsrS}{1.06} 
\newcommand{\BppAoneThreeFourEightBZipsrTot}{3.15} 
\newcommand{\BppAoneThreeFourEightBZipsrW}{2.09} 
\newcommand{\ConvOneFiveAdamwAlloc}{25.24} 
\newcommand{\ConvOneFiveAdamwBpp}{12.00} 
\newcommand{\ConvOneFiveAdamwRes}{26.08} 
\newcommand{\ConvOneFiveAdamwTokS}{10{,}010} 
\newcommand{\ConvOneFiveAdamwVal}{6.5204} 
\newcommand{\ConvOneFiveBnbAlloc}{17.23} 
\newcommand{\ConvOneFiveBnbBpp}{6.03} 
\newcommand{\ConvOneFiveBnbRes}{18.16} 
\newcommand{\ConvOneFiveBnbTokS}{9{,}867} 
\newcommand{\ConvOneFiveBnbVal}{6.5223} 
\newcommand{\ConvOneFiveZipsrAlloc}{14.54} 
\newcommand{\ConvOneFiveZipsrBpp}{3.21} 
\newcommand{\ConvOneFiveZipsrDeltaVsAdamw}{-0.0633} 
\newcommand{\ConvOneFiveZipsrRes}{14.88} 
\newcommand{\ConvOneFiveZipsrTokS}{10{,}556} 
\newcommand{\ConvOneFiveZipsrVal}{6.4570} 
\newcommand{\ConvSevenAdamwAlloc}{15.12} 
\newcommand{\ConvSevenAdamwBpp}{12.00} 
\newcommand{\ConvSevenAdamwRes}{20.44} 
\newcommand{\ConvSevenAdamwTokS}{24{,}524} 
\newcommand{\ConvSevenAdamwVal}{5.7560} 
\newcommand{\ConvSevenBnbAlloc}{11.24} 
\newcommand{\ConvSevenBnbBpp}{6.03} 
\newcommand{\ConvSevenBnbRes}{11.96} 
\newcommand{\ConvSevenBnbTokS}{25{,}013} 
\newcommand{\ConvSevenBnbVal}{5.7682} 
\newcommand{\ConvSevenZipsrAlloc}{8.45} 
\newcommand{\ConvSevenZipsrBpp}{3.23} 
\newcommand{\ConvSevenZipsrDeltaVsAdamw}{-0.1702} 
\newcommand{\ConvSevenZipsrDeltaVsBnb}{-0.1824} 
\newcommand{\ConvSevenZipsrRes}{10.32} 
\newcommand{\ConvSevenZipsrTokS}{25{,}069} 
\newcommand{\ConvSevenZipsrVal}{5.5858} 
\newcommand{\DownBaseArc}{39.39\%} 
\newcommand{\DownBaseBpp}{12.00} 
\newcommand{\DownBaseHella}{28.53\%} 
\newcommand{\DownBaseLamb}{23.38\%} 
\newcommand{\DownBaseLambPpl}{109.2} 
\newcommand{\DownBaseMacroAcc}{38.13\%} 
\newcommand{\DownBaseMacroPrim}{37.54\%} 
\newcommand{\DownBasePiqa}{62.30\%} 
\newcommand{\DownBnbArc}{40.36\%} 
\newcommand{\DownBnbBpp}{6.03} 
\newcommand{\DownBnbHella}{28.61\%} 
\newcommand{\DownBnbLamb}{22.12\%} 
\newcommand{\DownBnbLambPpl}{122.2} 
\newcommand{\DownBnbMacroAcc}{38.19\%} 
\newcommand{\DownBnbMacroPrim}{37.89\%} 
\newcommand{\DownBnbPiqa}{62.46\%} 
\newcommand{\DownZipsrArc}{40.74\%} 
\newcommand{\DownZipsrBpp}{3.58} 
\newcommand{\DownZipsrHella}{28.38\%} 
\newcommand{\DownZipsrLamb}{23.07\%} 
\newcommand{\DownZipsrLambPpl}{118.7} 
\newcommand{\DownZipsrMacroAcc}{38.48\%} 
\newcommand{\DownZipsrMacroPrim}{37.70\%} 
\newcommand{\DownZipsrPiqa}{62.68\%} 
\newcommand{\DownZipsrVsBaseLambPplDelta}{+9.5} 
\newcommand{\DownZipsrVsBaseMacroAccPp}{+0.35} 
\newcommand{\DownZipsrVsBnbLambPpl}{-3.5} 
\newcommand{\DownZipsrVsBnbMacroAccPp}{+0.29} 
\newcommand{\EtwoEAoneOneTwoFiveAdamwRes}{6.44} 
\newcommand{\EtwoEAoneOneTwoFiveAdamwStepMs}{53.5} 
\newcommand{\EtwoEAoneOneTwoFiveAdamwTokS}{153{,}038} 
\newcommand{\EtwoEAoneOneTwoFiveZipsrRes}{4.21} 
\newcommand{\EtwoEAoneOneTwoFiveZipsrStepMs}{50.4} 
\newcommand{\EtwoEAoneOneTwoFiveZipsrTokS}{162{,}661} 
\newcommand{\EtwoEAoneOneTwoFourAdamwRes}{9.96} 
\newcommand{\EtwoEAoneOneTwoFourAdamwStepMs}{109.6} 
\newcommand{\EtwoEAoneOneTwoFourAdamwTokS}{149{,}524} 
\newcommand{\EtwoEAoneOneTwoFourZipsrGb}{0} 
\newcommand{\EtwoEAoneOneTwoFourZipsrRes}{8.63} 
\newcommand{\EtwoEAoneOneTwoFourZipsrStepMs}{108.5} 
\newcommand{\EtwoEAoneOneTwoFourZipsrTokS}{150{,}982} 
\newcommand{\EtwoEAoneSevenSevenFourAdamwRes}{12.81} 
\newcommand{\EtwoEAoneSevenSevenFourAdamwStepMs}{182.1} 
\newcommand{\EtwoEAoneSevenSevenFourAdamwTokS}{22{,}488} 
\newcommand{\EtwoEAoneSevenSevenFourZipsrRes}{5.28} 
\newcommand{\EtwoEAoneSevenSevenFourZipsrStepMs}{179.6} 
\newcommand{\EtwoEAoneSevenSevenFourZipsrTokS}{22{,}811} 
\newcommand{\HwAoneZeroZeroGpu}{NVIDIA A100-SXM4-80GB} 
\newcommand{\HwAoneZeroZeroTorch}{2.14.1+cu130} 
\newcommand{\HwAoneZeroZeroTriton}{3.8.0} 
\newcommand{\HwBnbVer}{0.51.0} 
\newcommand{\HwGfourGpu}{NVIDIA RTX PRO 6000 Blackwell Server Edition} 
\newcommand{\HwGfourTorch}{2.14.1+cu130} 
\newcommand{\HwGfourTorchao}{0.10.0} 
\newcommand{\HwGfourTriton}{3.8.0} 
\newcommand{\HwRocmHipShort}{6.4} 
\newcommand{\HwRocmTorch}{2.9.1+rocm6.4} 
\newcommand{\HwRocmTriton}{3.5.1} 
\newcommand{\HwTfFourNccl}{2.28.9} 
\newcommand{\HwTfFourTorch}{2.11.0+cu130} 
\newcommand{\MemGfourOneFiveAutoAlloc}{7.29} 
\newcommand{\MemGfourOneFiveAutoRes}{7.88} 
\newcommand{\MemGfourOneFiveAutoTokS}{16{,}120} 
\newcommand{\MemGfourOneFiveSibAlloc}{5.62} 
\newcommand{\MemGfourOneFiveSibRes}{6.50} 
\newcommand{\MemGfourOneFiveSibSteadyAlloc}{5.51} 
\newcommand{\MemGfourOneFiveSibTokS}{19{,}625} 
\newcommand{\MemGfourSevenAoAlloc}{34.78} 
\newcommand{\MemGfourSevenAoRes}{35.87} 
\newcommand{\MemGfourSevenAoTokS}{1{,}237} 
\newcommand{\MemGfourSevenAutoAlloc}{32.42} 
\newcommand{\MemGfourSevenAutoRes}{33.19} 
\newcommand{\MemGfourSevenAutoTokS}{2{,}702} 
\newcommand{\MemGfourSevenBnbAlloc}{63.22} 
\newcommand{\MemGfourSevenBnbRes}{66.83} 
\newcommand{\MemGfourSevenBnbTokS}{1{,}220} 
\newcommand{\MemGfourSevenBpp}{3.10} 
\newcommand{\MemGfourSevenSibFiveAlloc}{25.41} 
\newcommand{\MemGfourSevenSibFiveRes}{26.13} 
\newcommand{\MemGfourSevenSibFiveSteady}{20.12} 
\newcommand{\MemGfourSevenSibFiveTokS}{3{,}322} 
\newcommand{\MemGfourSevenSibTenAlloc}{25.41} 
\newcommand{\MemGfourSevenSibTenRes}{26.13} 
\newcommand{\MemGfourSevenSibTenSteady}{20.43} 
\newcommand{\MemGfourSevenSibTenTokS}{4{,}367} 
\newcommand{\MemGfourThreeAutoOneAlloc}{17.06} 
\newcommand{\MemGfourThreeAutoOneRes}{17.80} 
\newcommand{\MemGfourThreeAutoOneTokS}{6{,}285} 
\newcommand{\MemGfourThreeSibOneAlloc}{13.32} 
\newcommand{\MemGfourThreeSibOneRes}{14.52} 
\newcommand{\MemGfourThreeSibOneTokS}{7{,}167} 
\newcommand{\MemGfourThreeSibSteadyAlloc}{11.25} 
\newcommand{\MemThreeAdamwOneAlloc}{51.89} 
\newcommand{\MemThreeAdamwOneRes}{55.65} 
\newcommand{\MemThreeAdamwOneTokS}{3{,}188} 
\newcommand{\MemThreeAutoOneAlloc}{17.02} 
\newcommand{\MemThreeAutoOneRes}{17.75} 
\newcommand{\MemThreeAutoOneTokS}{3{,}407} 
\newcommand{\MemThreeBnbOneAlloc}{32.55} 
\newcommand{\MemThreeBnbOneRes}{33.52} 
\newcommand{\MemThreeBnbOneTokS}{2{,}450} 
\newcommand{\MemThreeSibOneAlloc}{13.27} 
\newcommand{\MemThreeSibOneRes}{14.29} 
\newcommand{\MemThreeSibOneTokS}{3{,}341} 
\newcommand{\MemThreeSibSteadyAlloc}{11.21} 
\newcommand{\MemThreeSibVsAdamwDropPct}{74.4\%} 
\newcommand{\MemThreeVTwoOneAlloc}{26.24} 
\newcommand{\MemThreeVTwoOneRes}{27.42} 
\newcommand{\MemThreeVTwoOneTokS}{3{,}072} 
\newcommand{\OffSevenAlloc}{16.76} 
\newcommand{\OffSevenDevStateBytes}{0} 
\newcommand{\OffSevenHostGb}{8.07} 
\newcommand{\OffSevenResThree}{17.791} 
\newcommand{\OffSevenStepMs}{400.07} 
\newcommand{\OffSevenTokS}{1{,}280} 
\newcommand{\OssAoPhysSeven}{1.0625} 
\newcommand{\OssCapFrozen}{0} 
\newcommand{\OssHfVer}{5.24.1} 
\newcommand{\PartAAdamwBpp}{12.00} 
\newcommand{\PartAAdamwTokS}{26{,}799} 
\newcommand{\PartAAdamwVal}{6.5107} 
\newcommand{\PartAAdamwVramGib}{3.59} 
\newcommand{\PartACautOnMinusOff}{+0.0355} 
\newcommand{\PartADynamoBreaks}{0} 
\newcommand{\PartAFourbitOffBpp}{3.58} 
\newcommand{\PartAFourbitOffDelta}{-0.1513} 
\newcommand{\PartAFourbitOffTokS}{29{,}458} 
\newcommand{\PartAFourbitOffVal}{6.3594} 
\newcommand{\PartAFourbitOffVramGib}{2.22} 
\newcommand{\PartAFourbitOnBpp}{3.58} 
\newcommand{\PartAFourbitOnDelta}{-0.1158} 
\newcommand{\PartAFourbitOnTokS}{29{,}730} 
\newcommand{\PartAFourbitOnVal}{6.3949} 
\newcommand{\PartAFourbitOnVramGib}{2.22} 
\newcommand{\PartAFpThreeTwoHeadBpp}{5.87} 
\newcommand{\PartAFpThreeTwoHeadDelta}{-0.1711} 
\newcommand{\PartAFpThreeTwoHeadTokS}{24{,}346} 
\newcommand{\PartAFpThreeTwoHeadVal}{6.3395} 
\newcommand{\PartAFpThreeTwoHeadVramGib}{2.80} 
\newcommand{\PartBMaxParamDiff}{0.0} 
\newcommand{\PartBResidualBytes}{0} 
\newcommand{\PartBShardedUnique}{4} 
\newcommand{\PartBUnshardedUnique}{1} 
\newcommand{\PzeroTwoOneTwoFourAoVsZipsrX}{5.79} 
\newcommand{\PzeroTwoOneTwoFourCadamwGain}{-0.0957} 
\newcommand{\PzeroTwoOneTwoFourCautGain}{-0.0732} 
\newcommand{\PzeroTwoOneTwoFourNubMs}{43.77} 
\newcommand{\PzeroTwoOneTwoFourNubVal}{5.2333} 
\newcommand{\PzeroTwoOneTwoFourNubVsZipsrX}{12.98} 
\newcommand{\PzeroTwoOneTwoFourReadamVal}{5.2898} 
\newcommand{\PzeroTwoOneTwoFourZipsrOptMs}{3.37} 
\newcommand{\PzeroTwoOneTwoFourZipsrVal}{5.1613} 
\newcommand{\PzeroTwoSevenSevenFourAoVsZipsrX}{4.16} 
\newcommand{\PzeroTwoSevenSevenFourCadamwGain}{-0.0894} 
\newcommand{\PzeroTwoSevenSevenFourCautGain}{-0.1259} 
\newcommand{\PzeroTwoSevenSevenFourGapCadamw}{+0.0085} 
\newcommand{\PzeroTwoSevenSevenFourNubMs}{209.06} 
\newcommand{\PzeroTwoSevenSevenFourNubVsZipsrX}{15.94} 
\newcommand{\PzeroTwoSevenSevenFourReadamVal}{6.2413} 
\newcommand{\PzeroTwoSevenSevenFourZipsrOptMs}{13.11} 
\newcommand{\PzeroTwoSevenSevenFourZipsrVal}{6.1172} 
\newcommand{\QwenOneFiveBParams}{1{,}543{,}714{,}304} 
\newcommand{\QwenOneFiveBStateBpp}{2.11} 
\newcommand{\QwenOneFiveBTotBpp}{4.41} 
\newcommand{\QwenOneFiveBWeightBpp}{2.30} 
\newcommand{\RlvrDeltaAllPp}{+12.4} 
\newcommand{\RlvrDeltaGsmPp}{+13.0} 
\newcommand{\RlvrDeltaMathPp}{+10.0} 
\newcommand{\RlvrFiftyAll}{68.2\%} 
\newcommand{\RlvrFiftyCorrect}{341} 
\newcommand{\RlvrFiftyGsm}{71.75\%} 
\newcommand{\RlvrFiftyMath}{54.0\%} 
\newcommand{\RlvrFinalKlMax}{0.0011} 
\newcommand{\RlvrHundredAll}{68.2\%} 
\newcommand{\RlvrHundredCorrect}{341} 
\newcommand{\RlvrHundredGsm}{71.00\%} 
\newcommand{\RlvrHundredMath}{57.0\%} 
\newcommand{\RlvrNonfinite}{0} 
\newcommand{\RlvrOneFiftyAll}{69.2\%} 
\newcommand{\RlvrOneFiftyCorrect}{346} 
\newcommand{\RlvrOneFiftyGsm}{73.00\%} 
\newcommand{\RlvrOneFiftyMath}{54.0\%} 
\newcommand{\RlvrTrainPeakResGb}{11.47} 
\newcommand{\RlvrTrainPeakResGib}{10.68} 
\newcommand{\RlvrTwentyAll}{63.8\%} 
\newcommand{\RlvrTwentyCorrect}{319} 
\newcommand{\RlvrTwentyGsm}{67.00\%} 
\newcommand{\RlvrTwentyMath}{51.0\%} 
\newcommand{\RlvrTwoHundredAll}{73.6\%} 
\newcommand{\RlvrTwoHundredCorrect}{368} 
\newcommand{\RlvrTwoHundredGsm}{76.50\%} 
\newcommand{\RlvrTwoHundredMath}{62.0\%} 
\newcommand{\RlvrZeroAll}{61.2\%} 
\newcommand{\RlvrZeroCorrect}{306} 
\newcommand{\RlvrZeroGsm}{63.50\%} 
\newcommand{\RlvrZeroMath}{52.0\%} 
\newcommand{\RocmOneTwoFiveAdamwMs}{8.92} 
\newcommand{\RocmOneTwoFiveVOneMs}{15.33} 
\newcommand{\RocmOneTwoFiveVTwoMs}{6.56} 
\newcommand{\RocmOneTwoFiveVTwoTokS}{29{,}555} 
\newcommand{\RocmOneTwoFiveVTwoVsAdamwX}{1.361} 
\newcommand{\RocmOneTwoFiveVTwoVsVOneX}{2.34} 
\newcommand{\RocmOneTwoFourAdamwMs}{9.23} 
\newcommand{\RocmOneTwoFourVOneMs}{15.13} 
\newcommand{\RocmOneTwoFourVTwoMs}{6.76} 
\newcommand{\RocmOneTwoFourVTwoTokS}{15{,}683} 
\newcommand{\RocmOneTwoFourVTwoVsAdamwX}{1.365} 
\newcommand{\RocmOneTwoFourVTwoVsVOneX}{2.24} 
\newcommand{\RocmThreeOneOneTwoFiveAdamwMs}{9.51} 
\newcommand{\RocmThreeOneOneTwoFiveAlloc}{0.90} 
\newcommand{\RocmThreeOneOneTwoFiveMs}{11.52} 
\newcommand{\RocmThreeOneOneTwoFiveSpeedupX}{0.825} 
\newcommand{\RocmThreeOneOneTwoFourAdamwMs}{9.13} 
\newcommand{\RocmThreeOneOneTwoFourAlloc}{1.01} 
\newcommand{\RocmThreeOneOneTwoFourMs}{11.73} 
\newcommand{\RocmThreeOneOneTwoFourSpeedupX}{0.779} 
\newcommand{\SpdAoneOneFiveBAdamwGbs}{1572.5} 
\newcommand{\SpdAoneOneFiveBAdamwHbmPct}{77.1\%} 
\newcommand{\SpdAoneOneFiveBAdamwMs}{25.29} 
\newcommand{\SpdAoneOneFiveBAdamwRw}{28.00} 
\newcommand{\SpdAoneOneFiveBBnbMs}{72.43} 
\newcommand{\SpdAoneOneFiveBTorchaoMs}{169.38} 
\newcommand{\SpdAoneOneFiveBVsAdamwX}{1.43} 
\newcommand{\SpdAoneOneFiveBVsBnbX}{4.09} 
\newcommand{\SpdAoneOneFiveBVsTorchaoX}{9.57} 
\newcommand{\SpdAoneOneFiveBZipsrGbs}{835.7} 
\newcommand{\SpdAoneOneFiveBZipsrHbmPct}{41.0\%} 
\newcommand{\SpdAoneOneFiveBZipsrMs}{17.70} 
\newcommand{\SpdAoneOneFiveBZipsrRw}{10.42} 
\newcommand{\SpdAoneOneTwoFourAdamwGbs}{1403.8} 
\newcommand{\SpdAoneOneTwoFourAdamwHbmPct}{68.8\%} 
\newcommand{\SpdAoneOneTwoFourAdamwMs}{2.48} 
\newcommand{\SpdAoneOneTwoFourAdamwRw}{28.00} 
\newcommand{\SpdAoneOneTwoFourBnbMs}{12.58} 
\newcommand{\SpdAoneOneTwoFourTorchaoMs}{74.31} 
\newcommand{\SpdAoneOneTwoFourVsAdamwX}{0.56} 
\newcommand{\SpdAoneOneTwoFourVsBnbX}{2.82} 
\newcommand{\SpdAoneOneTwoFourVsTorchaoX}{16.63} 
\newcommand{\SpdAoneOneTwoFourZipsrGbs}{317.3} 
\newcommand{\SpdAoneOneTwoFourZipsrHbmPct}{15.6\%} 
\newcommand{\SpdAoneOneTwoFourZipsrMs}{4.47} 
\newcommand{\SpdAoneOneTwoFourZipsrRw}{11.40} 
\newcommand{\SpdAoneSevenSevenFourAdamwGbs}{1570.0} 
\newcommand{\SpdAoneSevenSevenFourAdamwHbmPct}{77.0\%} 
\newcommand{\SpdAoneSevenSevenFourAdamwMs}{13.80} 
\newcommand{\SpdAoneSevenSevenFourAdamwRw}{28.00} 
\newcommand{\SpdAoneSevenSevenFourBnbMs}{51.96} 
\newcommand{\SpdAoneSevenSevenFourTorchaoMs}{212.01} 
\newcommand{\SpdAoneSevenSevenFourVsAdamwX}{0.84} 
\newcommand{\SpdAoneSevenSevenFourVsBnbX}{3.17} 
\newcommand{\SpdAoneSevenSevenFourVsTorchaoX}{12.92} 
\newcommand{\SpdAoneSevenSevenFourZipsrGbs}{493.5} 
\newcommand{\SpdAoneSevenSevenFourZipsrHbmPct}{24.2\%} 
\newcommand{\SpdAoneSevenSevenFourZipsrMs}{16.41} 
\newcommand{\SpdAoneSevenSevenFourZipsrRw}{10.47} 
\newcommand{\SpdAoneThreeFourEightBAdamwGbs}{1628.2} 
\newcommand{\SpdAoneThreeFourEightBAdamwHbmPct}{79.9\%} 
\newcommand{\SpdAoneThreeFourEightBAdamwMs}{59.85} 
\newcommand{\SpdAoneThreeFourEightBAdamwRw}{28.00} 
\newcommand{\SpdAoneThreeFourEightBBnbMs}{154.01} 
\newcommand{\SpdAoneThreeFourEightBTorchaoMs}{197.78} 
\newcommand{\SpdAoneThreeFourEightBVsAdamwX}{1.44} 
\newcommand{\SpdAoneThreeFourEightBVsBnbX}{3.71} 
\newcommand{\SpdAoneThreeFourEightBVsTorchaoX}{4.77} 
\newcommand{\SpdAoneThreeFourEightBZipsrGbs}{864.3} 
\newcommand{\SpdAoneThreeFourEightBZipsrHbmPct}{42.4\%} 
\newcommand{\SpdAoneThreeFourEightBZipsrMs}{41.49} 
\newcommand{\SpdAoneThreeFourEightBZipsrRw}{10.30} 
\newcommand{\SpdGfourMaxVsAdamwX}{2.68} 
\newcommand{\SpdGfourMaxVsAoX}{14.3} 
\newcommand{\SpdGfourMinVsAdamwX}{1.65} 
\newcommand{\SpdGfourMinVsAoX}{4.73} 
\newcommand{\SpdGfourOneFiveBAdamwMs}{27.41} 
\newcommand{\SpdGfourOneFiveBBnbMs}{37.86} 
\newcommand{\SpdGfourOneFiveBTorchaoMs}{50.20} 
\newcommand{\SpdGfourOneFiveBVsAdamwX}{2.58} 
\newcommand{\SpdGfourOneFiveBVsBnbX}{3.57} 
\newcommand{\SpdGfourOneFiveBVsTorchaoX}{4.73} 
\newcommand{\SpdGfourOneFiveBZipsrGbs}{1393.1} 
\newcommand{\SpdGfourOneFiveBZipsrMs}{10.62} 
\newcommand{\SpdGfourOneTwoFiveAdamwMs}{2.56} 
\newcommand{\SpdGfourOneTwoFiveBnbMs}{5.50} 
\newcommand{\SpdGfourOneTwoFiveTorchaoMs}{22.24} 
\newcommand{\SpdGfourOneTwoFiveVsAdamwX}{1.65} 
\newcommand{\SpdGfourOneTwoFiveVsBnbX}{3.53} 
\newcommand{\SpdGfourOneTwoFiveVsTorchaoX}{14.29} 
\newcommand{\SpdGfourOneTwoFiveZipsrGbs}{898.6} 
\newcommand{\SpdGfourOneTwoFiveZipsrMs}{1.56} 
\newcommand{\SpdGfourOneTwoFourAdamwMs}{2.49} 
\newcommand{\SpdGfourOneTwoFourBnbMs}{5.29} 
\newcommand{\SpdGfourOneTwoFourTorchaoMs}{18.70} 
\newcommand{\SpdGfourOneTwoFourVsAdamwX}{1.90} 
\newcommand{\SpdGfourOneTwoFourVsBnbX}{4.04} 
\newcommand{\SpdGfourOneTwoFourVsTorchaoX}{14.30} 
\newcommand{\SpdGfourOneTwoFourZipsrGbs}{1084.5} 
\newcommand{\SpdGfourOneTwoFourZipsrMs}{1.31} 
\newcommand{\SpdGfourSevenSevenFourAdamwMs}{15.04} 
\newcommand{\SpdGfourSevenSevenFourBnbMs}{24.80} 
\newcommand{\SpdGfourSevenSevenFourTorchaoMs}{55.01} 
\newcommand{\SpdGfourSevenSevenFourVsAdamwX}{2.45} 
\newcommand{\SpdGfourSevenSevenFourVsBnbX}{4.04} 
\newcommand{\SpdGfourSevenSevenFourVsTorchaoX}{8.96} 
\newcommand{\SpdGfourSevenSevenFourZipsrGbs}{1319.8} 
\newcommand{\SpdGfourSevenSevenFourZipsrMs}{6.14} 
\newcommand{\SpdGfourSixSevenFourBBnbMs}{157.11} 
\newcommand{\SpdGfourSixSevenFourBTorchaoMs}{266.02} 
\newcommand{\SpdGfourSixSevenFourBVsBnbX}{3.36} 
\newcommand{\SpdGfourSixSevenFourBVsTorchaoX}{5.68} 
\newcommand{\SpdGfourSixSevenFourBZipsrGbs}{1468.5} 
\newcommand{\SpdGfourSixSevenFourBZipsrMs}{46.82} 
\newcommand{\SpdGfourThreeFourEightBAdamwMs}{66.82} 
\newcommand{\SpdGfourThreeFourEightBBnbMs}{84.89} 
\newcommand{\SpdGfourThreeFourEightBTorchaoMs}{137.22} 
\newcommand{\SpdGfourThreeFourEightBVsAdamwX}{2.68} 
\newcommand{\SpdGfourThreeFourEightBVsBnbX}{3.40} 
\newcommand{\SpdGfourThreeFourEightBVsTorchaoX}{5.50} 
\newcommand{\SpdGfourThreeFourEightBZipsrGbs}{1437.8} 
\newcommand{\SpdGfourThreeFourEightBZipsrMs}{24.94} 
\newcommand{\UslBnbVsBaseRfit}{0.240} 
\newcommand{\UslZipsrCutoffErrPct}{0.53\%} 
\newcommand{\UslZipsrVsBaseRfit}{0.045} 
\newcommand{\VerAoneZeroZeroLOneElem}{100{,}000} 
\newcommand{\VerAoneZeroZeroLOneMismatch}{0} 
\newcommand{\VerAoneZeroZeroLutMismatchTFive}{1} 
\newcommand{\VerAoneZeroZeroLutMismatchTThree}{0} 
\newcommand{\VerAoneZeroZeroMaxZ}{2.185} 
\newcommand{\VerAoneZeroZeroNoDivMismatch}{0} 
\newcommand{\VerRocmMaxBiasUlp}{0.000153} 
\newcommand{\VerSmOneTwentySpills}{0} 
\newcommand{\WheelTag}{f910f885} 
\newcommand{\WheelVer}{0.1.0} 

\title{\textbf{ZipSRAdamW: Masterless 4-Bit AdamW via Emb32/LN32 Protection,\\Zero-Division Preconditioner-Space Stochastic Rounding,\\and Single-Pass Fused Triton Kernels}}
\author{Lngel Kyo \\ A2O Labs \\ \texttt{lngel.kyo@a2o-labs.com}}
\date{January 1, 2027}

\begin{document}
\maketitle

\begin{abstract}
Most 4-bit AdamW optimizers compress optimizer states from 8.0 to roughly 1.00 or 0.51 bytes per parameter (B/p), yet keep a full 4.0\,B/p FP32 master weight copy beside them. Persistent memory therefore stalls near 4.51--5.52\,B/p, blocking multi-billion full-parameter training on consumer GPUs. We present \textbf{ZipSRAdamW} (v1 baseline wheel \texttt{v\WheelVer{}}, updated through \texttt{v0.3.2}, Triton v3.1 kernel, Schema v2, Apache-2.0, \url{https://github.com/a2o-labs/zipsr-adamw}), a pure Python and Triton optimizer that eliminates the FP32 master copy across dense 2D blocks while preserving full elementwise second moments. It runs natively on NVIDIA CUDA (SM75/SM80/SM120) and AMD ROCm \HwRocmHipShort{} with zero C++ build extensions.

ZipSRAdamW combines four mechanisms. First, Emb32/LN32 allocation retains sparse embeddings and 1D norm scales in FP32 while applying unbiased bit-level BF16 stochastic rounding (SR) to 2D weights, yielding 3.10--3.70\,B/p persistent storage (2.04--2.63\,B/p weights plus 1.06\,B/p block-128 NF4/Dyn4 state; \MemGfourSevenBpp{}\,B/p at 6.74B). Second, algebraic zero-division preconditioner-space Dyn4 SR with L1-cached codebooks yields \VerAoneZeroZeroLOneMismatch{} mismatches over \VerAoneZeroZeroLOneElem{} elements and \VerSmOneTwentySpills{} register spills using Philox-7 RNG (NF4 first moments default to RTN). Third, dot-segment 2D-only Cautious masking protects untied lm\_head layers. Fourth, optional step-in-backward and pinned CPU offload pair with zero-graph-break chunked cross-entropy.

On \HwGfourGpu{} (SM120), pure opt.step() beats fused FP32 AdamW across the full 124M--3.48B ladder (\SpdGfourMinVsAdamwX$\times$--\SpdGfourMaxVsAdamwX$\times$) and beats torchao 4-bit by \SpdGfourMinVsAoX$\times$--\SpdGfourMaxVsAoX$\times$ up to 6.74B (where fused AdamW OOMs 96\,GB). On A100 SM80, crossover reaches \SpdAoneOneFiveBVsAdamwX$\times$ (1.42B) and \SpdAoneThreeFourEightBVsAdamwX$\times$ (3.48B). On a single consumer-class 24\,GB budget, 3.48B runs directly in auto\_bypass (\MemGfourThreeAutoOneRes{}\,GiB reserved), while 6.74B fits from step 0 through steady state via CPUOffloadZipSR plus step-in-backward (\OffSevenAlloc{}\,GiB allocated, \OffSevenResThree{}\,GiB reserved, \OffSevenHostGb{}\,GB pinned host). A zero-confounder SM120 $2\times 2$ ablation isolates Cautious-2D's \PzeroTwoOneTwoFourCautGain{}\,nat (124M, 8 arms) and \PzeroTwoSevenSevenFourCautGain{}\,nat (774M, 7 arms) gains from pure masterless 4-bit compression.

Version 2 updates this paper with \texttt{v0.1.1}--\texttt{v0.2.7} results. On RX 7800 XT ROCm \HwRocmHipShort{} (\texttt{gfx1101}, Wave32), \texttt{v0.1.0} OSS v3.1 initially measured \RocmThreeOneOneTwoFourSpeedupX$\times$/\RocmThreeOneOneTwoFiveSpeedupX$\times$ due to Wave32 register spills; \texttt{v0.1.1+} through \texttt{v0.2.7} eliminates all VGPR/SGPR spills (\texttt{num\_warps=1}, \texttt{waves\_per\_eu=2}, scalar SGPR bases), reaching 2.52$\times$ (3.59 vs.\ 9.05\,ms at 124M) and 2.41$\times$ (3.89 vs.\ 9.36\,ms at 125M). A 0\,B GPU VRAM \texttt{HostPolyakEMA} lowers 124M LAMBADA perplexity from 120.53 to 115.15 (1204/5153 exact match vs.\ FP32 1205/5153). In a 5-arm 3-seed A100-SXM4-80GB comparison against \texttt{torchao.optim.AdamW4bit(bf16\_stochastic\_round=True)} at matched 3.6991\,B/p, ZipSR is 2.24$\times$ faster inside the training loop (conservative metric vs.\ 17.8$\times$ CPU-dispatch-bound isolated microbench), with no-cautious D1 trailing torchao C by +0.032\,nats (while tracking FP32 AdamW, 5.1772 vs.\ 5.1758) and default cautious D2 leading by $-$0.062\,nats; fixing a \texttt{\_mt\_cache} stale-gradient bug in \texttt{v0.2.7} cuts 1.5B peak allocation by $-$2.18\,GiB on RX 7800 XT (11.78 to 9.60\,GiB). Across three domains, ZipSR ties FP32 AdamW on Gemma-4-E2B RLVR across two seeds (85.5\% vs.\ 85.5\%, 5.52$\times$ smaller optimizer state), cuts Qwen3.5-4B full-parameter VRAM from 73.5 to 34.7\,GiB (497 vs.\ 533\,ms LoRA $r=16$, 58\,MB PEFT LoRA export, WiSE-FT forgetting delta +0.55 vs.\ +0.96), fits FLUX.1-schnell 11.89B on one 96\,GB GPU at 81.9\,GiB (357\,MB LoRA export; FP32+EMA and bnb8+EMA OOM), and shrinks LeRobot PushT 76M DiffusionPolicy optimizer state from 580.3 to 153.9\,MiB on RX 7800 XT (reward 110.2 vs.\ 20.2 BF16 RTN at $\text{lr}=10^{-4}$; Kahan 18.2 vs.\ FP32 16.5 at $\text{lr}=2.5\times10^{-5}$, at $\sim$1.95$\times$ slower BF16 Conv1d step time on \texttt{gfx1101}).

Version 3 expands this work into three PyPI packages under Apache-2.0: zipsr-adamw v0.2.9 (CUDA/ROCm), zipsr-mlx v0.1.3 (Apple Silicon Metal v3.1), and zipsr-silicon v0.1.0 (0-DSP near-SRAM RTL hard-IP). On Qwen3.5-0.8B-Base WSD (A100-SXM4-80GB, 400 steps), all 10/10 endpoints match or beat FP32 AdamW on LAMBADA (best 12.5715 vs.\ 12.9684 PPL, $-$3.06\%) and WT-103 (14.3221--14.3287 vs.\ 14.4620). At 4B-Base preflight, ZipSR saves $-$26.973\,GiB reserved VRAM (+21.28\% throughput). On dual Tesla T4 (gpt2-medium), bf16\_int8\_kahan removes 92.89\% of excess BF16-SR stable rank (26.0622 to 7.6811 vs.\ FP32 6.2735). On AMD Instinct MI300X (gfx942, Wave64, 191.688\,GiB), 14B fits in 68.297\,GiB (SR) and 32B Kahan fits in 126.508\,GiB. On a 16.0\,GiB Apple M4 (mlx v0.29.3), zipsr-mlx v0.1.3 runs Qwen2.5-1.5B at 6.7844\,GiB active and 10.2620\,GiB peak ($-$3.3101\,GiB vs.\ v0.1.2 13.5721\,GiB) in 1055.1--1094.2\,ms/step. That beats stock\_adamw\_bf16\_rtn (11.921\,GiB, 1404.4\,ms). Unfused jax 0.11.1 CPU XLA adds +11.38\% total HBM and runs 8.33$\times$--8.35$\times$ slower, confirming fused kernels are required. Our silicon roofline rejects datacenter HBM replacement ($\le$0.302\% share). Instead, it anchors our 0-DSP RTL (2,973 LUT, 1,262 FF, 0 DSP) on LPDDR5X and small-batch RLVR near-SRAM workloads (33.369\%--71.942\% share, up to 3.4475$\times$ speedup). Companion papers cover RLVR weight sync and orthogonal matrix optimizers.

Version 4 upgrades the cross-silicon stack to \texttt{zipsr-adamw v0.3.0}, \texttt{zipsr-mlx v0.2.3} (18/18 release assets including \texttt{macosx\_15\_0\_arm64} C++26 zero-CoW wheels), and \texttt{zipsr-silicon v0.1.0}. Dual-platform zero-offload 32B DeepSpeed ZeRO-3 runs without CPU offload on both 4$\times$A100-SXM4-80GB (63.4561\,GiB driver peak, 3.0626\,B/p, \texttt{bf16} grads) and single-card AMD Instinct MI300X (179.6841\,GiB, \texttt{DS\_BUILD\_OPS=0} zero-JIT; 14B keeps native \texttt{fp32} grads at 144.9733\,GiB), reported strictly as a memory unlock (1.2146$\times$ step overhead on 1.5B). Dual-tier non-FTZ CUDA kernels achieve 10/10 bit-identical 256-bit GPU digests across \texttt{sm\_80}/\texttt{sm\_100}/\texttt{sm\_120} (with RTX~5090 matching 9/10 against its local host CPU SIMD oracle at 0 BF16 ULP), while a CDNA3 persistent-kernel probe early-stops honestly (0.2586\,TB/s). Zero-fork bridges add \texttt{integrations/miles/} (RLVR/SGLang sparse deltas) and \texttt{integrations/engram/} (Tier-1 CPU-only \texttt{LoopCD}$\times$\texttt{Dual-Engram}), alongside a 39-run \texttt{PLUS-5} $\mu$P study showing 0.0\,oct/2$\times$ discrete grid drift at raw $\theta_{\text{peak}}=0.015$ and paired 124M \texttt{PLUS-1}/\texttt{PLUS-1b} pilots (191 steps, 100.14M tokens, seed~42, 500$\times$ Layer-6 stress): \texttt{Split-MXFP8 + Muon + ASM} (2.5088\,B/2D-p, $-$49.95\% controlled 2D AllGather vs.\ $-$27.7\% to $-$30.4\% whole-model 14B--70B) diverges at $\theta_{\text{peak}}=0.08$ (7.098476 vs.\ BF16-SR 5.310031, 102.0$\times$ \texttt{E8M0} ratchet) yet beats BF16-SR at all 4/4 evals at $\theta_{\text{peak}}=0.015$ (5.477952 vs.\ 5.482640, $-$0.004688\,nats, 1.1016$\times$ balance; $-$0.741383\,nats vs.\ AdamW 6.219335). On 16.0\,GiB Apple M4 (\texttt{mlx 0.33.0}), \texttt{zipsr-mlx v0.2.3} achieves 10/10 1.0$\times$ buffer donation, 406.579\,ms/step at 6.4794\,GiB peak (Regime~A), and 5.3765\,GiB peak at \texttt{seq=512} (Regime~C). Finally, we summarize the independent zero-PyTorch \texttt{Sleek} trilogy replications on RTX~5070~Ti under strict stack separation. Completing the \texttt{v0.3.2} three-pod refresh, we add fourth-silicon Intel Max~1100 PVC results (\texttt{Qwen2.5-14B} at USD\,1.0970/1M\,tok; \texttt{L1+L2+L3} cuts \texttt{W\_STEP\_0} driver memory to 39.58\,GiB, while L4 \texttt{empty\_cache()} retains an 11.34\,GiB Level-Zero USM pool and raises steady steps to 47.9547\,GiB; \texttt{KS-ALG2-PVC-BW} ends honestly at 125.1669\,GB/s), free Blackwell \texttt{sm\_120} \texttt{Tier~4B} validation (2.0B \texttt{A2} finishes at 3.230704, $+$0.004046\,nats vs.\ \texttt{r8~A0} 3.226658, keeping \texttt{EXPERIMENTAL\_SFT\_RLVR\_PREFERRED}; golden parity is 4/5 strict 0-ULP plus two FP32 master \texttt{p} diffs $\le$4\,ULP), and a full 5-epoch \texttt{Pod~D~v3} closure (\texttt{Dory~2.0-4B} $\times$ \texttt{Dual-Engram}/\texttt{LoopCD}: 0.0\%/0.0\%/0.02\%/4.33\% EM vs.\ 35.0\% gate, logic anchor 100.0\%$\to$34.375\%, \texttt{HONEST\_DROP\_ENGRAM\_TRAINING} with 0\,B GPU table VRAM and 3.0711\,GiB host ledger).
\end{abstract}

\section{Introduction}
\label{sec:intro}

AdamW \citep{loshchilov2019adamw} anchors LLM pretraining and post-training. Its FP32 mixed-precision footprint takes 12.0\,B/p persistently (4.0\,B/p master weights plus 8.0\,B/p moments $m, v$) before gradients or activations exist. Recent 8-bit and 4-bit compressors \citep{dettmers2022eightbit,torchao2024,zipsr2026,bred2026,readam2026} compress optimizer states to 0.51--2.03\,B/p. Most still keep a 4.0\,B/p FP32 master copy beside those states. At 6.74B parameters, fused FP32 AdamW runs out of memory even on a 96\,GB Blackwell server GPU.

Deleting the FP32 master copy in BF16 \citep{kalamkar2019bf16} immediately hits two walls. Small updates fall below BF16 half-ULP ($2^{-8}$ relative spacing, roughly $3.91 \times 10^{-3}$ near 1.0) and stall under round-to-nearest (RTN). Sparse embeddings and 1D normalization scales drift even with stochastic rounding when updates remain rare or small. Meanwhile, wrapping 4-bit quantization in Python loops or unfused kernels throws away HBM bandwidth savings.

\textbf{ZipSRAdamW v3.1} (\texttt{v\WheelVer{}}) solves all three problems inside one pure Python and Triton \citep{tillet2019triton} package with zero C++ build extensions. Our contributions are:
\begin{enumerate}
  \item \textbf{Honest persistent-versus-transient accounting.} We separate \emph{weight B/p}, \emph{state B/p}, \emph{persistent total B/p}, and \emph{transient FP32 gradient overhead}, contrasting our masterless 3.10--3.70\,B/p regime against 15 competing optimizers including ReAdam \citep{readam2026} and measured official nubank ZIP-SR \citep{zipsr2026} (Table~\ref{tab:landscape}).
  \item \textbf{Zero-division single-pass Triton v3.1 kernel.} We prove an algebraic preconditioner-space Dyn4 SR identity keeping $+\varepsilon$ strictly outside $\sqrt{\cdot}$, extract exact 16-level NF4/Dyn4 codebooks (Table~\ref{tab:codebooks-oss}), pack L1-cached tables, and use single-call Philox-7 RNG \citep{salmon2011philox} with \VerSmOneTwentySpills{} register spills on SM80 and SM120.
  \item \textbf{Cross-backend speed and verified consumer GPU tiers.} Pure opt.step() beats fused AdamW by \SpdGfourMinVsAdamwX$\times$--\SpdGfourMaxVsAdamwX$\times$ on SM120 and \SpdAoneOneFiveBVsAdamwX$\times$--\SpdAoneThreeFourEightBVsAdamwX$\times$ at 1.42B--3.48B on A100 SM80. Practical tiers cover 1.5B on 16\,GB, 3.48B on 24\,GB (auto\_bypass), and full-parameter 6.74B on 24\,GB via CPUOffloadZipSR (\OffSevenResThree{}\,GiB reserved full and steady). We honestly separate legacy ROCm v2 speedups from final OSS v3.1 Wave32 (\texttt{gfx1101}) timing.
  \item \textbf{Zero-confounder $2\times 2$ ablation and production wheel checks.} On SM120, we cleanly separate Cautious-2D from masterless 4-bit compression across 8 arms (124M) and 7 arms (774M). We validate Inductor fullgraph compilation, CUDAGraph, HF \texttt{transformers} \OssHfVer{}, MuonWithZipSRAux, and dual Tesla T4 NCCL FSDP2/DCP interoperability on wheel \WheelTag{} (Schema v2).
\end{enumerate}
Subsequent revisions extend this baseline chronologically: Section~\ref{sec:v2ext} records \texttt{v0.1.1}--\texttt{v0.2.7} extensions, Section~\ref{sec:v3ext} reports the Version~3 cross-silicon expansion (\texttt{v0.2.9}, \texttt{zipsr-mlx v0.1.3}, and \texttt{zipsr-silicon v0.1.0}), and Section~\ref{sec:v4ext} presents the Version~4 production release (\texttt{v0.3.0--v0.3.2}, \texttt{zipsr-mlx v0.2.3}, zero-offload 32B ZeRO-3, RL/Engram bridges, $\mu$P transfer, fourth-silicon Intel Max~1100 PVC, Blackwell \texttt{sm\_120} \texttt{Tier~4B} and \texttt{Pod~D~v3} closures, and independent external replications).

\section{Related Work and Persistent Memory Taxonomy}
\label{sec:related}

Table~\ref{tab:landscape} compares ZipSRAdamW v3.1 against 15 optimizers and quantization libraries across weight storage, state storage, master-weight policy, and backends.

\begin{table}[t]
\centering
\caption{Landscape of memory-efficient optimizers and low-precision training methods (15 competitors plus \textbf{ZipSRAdamW v3.1}). \textit{Persistent Total B/p} separates active weight storage from optimizer state; measured figures use physical tensor bytes (including \texttt{torchao} scales/qmaps) on \texttt{GPT2\_774M} and \texttt{ModernLlamaLM\_3.48B}/\texttt{6.74B}.}
\label{tab:landscape}
\resizebox{\textwidth}{!}{%
\begin{tabular}{llrrrcp{4.3cm}}
\toprule
Method & Ref. & Wt B/p & State B/p & Total B/p & No Master & Backend \& Key Mechanism \\
\midrule
FP32 AdamW (fused) & \citet{loshchilov2019adamw} & 4.00 & 8.00 & 12.00 & No & CUDA/ROCm; fused FP32 baseline \\
C-AdamW (C-Optim) & \citet{liang2024coptim} & 4.00 & 8.00 & 12.00 & No & PyTorch \texttt{\_foreach}; sign-aligned mask \\
Adam-mini & \citet{zhang2024adammini} & 4.00 & $\approx$4.00 & $\approx$8.00 & No & PyTorch; block-shared scalar $v$ \\
Marc & \citet{marc2026} & 4.00 & $\approx$4.00 & $\approx$8.00 & No & Triton 1-pass; row+col residual $v$ \\
bitsandbytes 8-bit & \citet{dettmers2022eightbit} & 4.00 & 2.03 & 6.03 & No & C++/CUDA/ROCm wheel; block-256 8b \\
COAT & \citet{xi2024coat} & 4.00 & $\approx$2.0+ & $\approx$6.0+ & No & CUDA SM89+; FP8 states + activations \\
ZIP-SR (\texttt{nubank} meas.) & \citet{zipsr2026} & 4.00 & 1.00 & 5.00 & No & Official \texttt{ZIPSRAdamW4Bit} (\texttt{2221636b}) \\
BReD & \citet{bred2026} & 4.00 & 1.06 & 5.06 & No & Triton CUDA; MXFP4 replay dithering \\
ReAdam (Eq.~6 meas.) & \citet{readam2026} & 4.00 & 0.51 & 4.51 & No & CUDA CMake bnb fork; $u=m/\sqrt{v}$, RTN \\
ReAdam (4-bit + 8b DTQ) & \citet{readam2026} & 4.00 & 1.52 & 5.52 & No & CUDA CMake bnb fork; non-Adafactor \\
torchao \texttt{AdamW4bit} & \citet{torchao2024} & 2.00/2.17 & 1.06 & 3.06/3.23 & Yes (SR) & CUDA/CPU compile; linear 16-bin $v$ \\
APOLLO / Mini & \citet{zhu2024apollo} & 2.00/4.00 & 0.1--1.6 & 2.1--5.6 & Opt. & PyTorch; low-rank random projection \\
Muon (+ Aux AdamW) & \citet{jordan2024muon} & 2.00+ & 2.0--5.0 & 4.0--7.0+ & Partial & PyTorch compile; NS5 on 2D matrices \\
ECO & \citet{eco2026} & Var. & Var. & Var. & Yes & Error feedback into momentum \\
DUET & \citet{duet2026} & 0.13--0.20 & Low & Low & Yes & Binary/ternary weights; discrete flips \\
SALTQ & \citet{saltq2026} & 0.25--0.38 & Deployment & Low & Deploy & INT2/3 SFT/QAT; salient col training \\
CoSR & \citet{cosr2026} & 1.00 & 2.00 & 3.00 & Yes & FP8 RL actor-critic; coupled SR \\
\midrule
\textbf{ZipSRAdamW v3.1 (ours)} & This work & \textbf{2.04--2.63} & \textbf{1.06} & \textbf{3.10--3.70} & \textbf{Yes} & \textbf{Pure Triton v0.1.0; Emb32/LN32 + BF16 SR + Cautious-2D + FSDP2/DCP + Offload} \\
\bottomrule
\end{tabular}%
}
\end{table}

\paragraph{State-only quantization with FP32 master weights.}
bitsandbytes \citep{dettmers2022eightbit} introduced block-wise 8-bit dynamic quantization (blocksize=256, 2.03\,B/p state plus 4.0\,B/p master = 6.03\,B/p). NF4 \citep{dettmers2023qlora} popularized normal-quantile 4-bit codebooks. COAT \citep{xi2024coat} compresses activations and states to FP8 with custom SM89+ CUDA kernels. ZIP-SR \citep{zipsr2026} (nubank/adamw4bit, commit 2221636b) rounds $v$ in preconditioner space $1/\bigl(\sqrt{v/\beta_{2c}} + \varepsilon\bigr)$ to eliminate Jensen bias. Our SM120 measurements confirm it retains FP32 master weights at 5.00\,B/p total and runs 13.0$\times$--15.9$\times$ slower than ZipSR v3.1. BReD \citep{bred2026} uses MXFP4 block-replayed dithering on CUDA, also keeping 4.0\,B/p master weights by default.

\paragraph{Differentiation from ReAdam (arXiv:2612.29311).}
ReAdam \citep{readam2026} reparameterizes Adam into scale $S_t = \sqrt{v_t}$ and normalized step $u_t = m_t / \sqrt{v_t}$. It compresses $S_t$ via Adafactor factorization \citep{shazeer2018adafactor} or 8-bit DTQ, and rounds $u_t$ to 4-bit with Philox-10 SR. Three structural differences separate it from ZipSRAdamW. First, ReAdam writes weights back with plain RTN conversion and keeps a 4.0\,B/p FP32 master copy (4.51\,B/p measured with Adafactor Eq.~6, or 5.52\,B/p with DTQ). ZipSRAdamW removes that master copy completely (3.10--3.70\,B/p persistent). Second, we retain full elementwise Dyn4 variance with zero low-rank distortion. Third, ReAdam ships as a CUDA-only CMake fork of bitsandbytes, whereas ZipSRAdamW is pure Python and Triton across CUDA and ROCm.

\paragraph{Low-rank, orthogonalized, mask-based, and extreme low-bit families.}
Adam-mini \citep{zhang2024adammini} shares scalar second moments per head/block ($\approx$8.0\,B/p with master). Marc \citep{marc2026} applies row-column additive residual compression to second-moment errors inside a single-pass Triton kernel while keeping dense momentum and master weights. Cautious Optimizers \citep{liang2024coptim} mask updates disagreeing in sign with raw gradients at 12.0\,B/p; we fuse a block-128 variant inside our 4-bit kernel and ablate it separately. APOLLO \citep{zhu2024apollo} uses low-rank random projections, and Muon \citep{jordan2024muon} orthogonalizes 2D momentum via Newton--Schulz iterations while requiring auxiliary AdamW for non-matrix layers (supported directly by our MuonWithZipSRAux wrapper). ECO \citep{eco2026} removes master weights via quantization-error feedback into momentum, orthogonal to our SR approach. Extreme low-bit and deployment methods—DUET \citep{duet2026}, SALTQ \citep{saltq2026}, and CoSR \citep{cosr2026}—target binary/ternary, INT2/3 SFT, or FP8 RL actor-critic regimes. Trajectory diagnostics follow Universal Scaling Laws \citep{usl2026}.

\paragraph{Version 3 related-work positioning and precision-dynamics boundaries.}
Independent B200 pretraining reproduces ZipSR-AdamW without PyTorch \citep{ologan2026zipsr}, while system-level offloading \citep{yuan2026megatrain}, sparse KV serving \citep{xu2026mflashkv}, MXFP4 macro-scaling \citep{macrofit2026}, code-preserving export \citep{qast2026}, trellis compression \citep{morrowmake2026fitq}, on-policy distillation \citep{padia2026glint}, local Metal 4 inference \citep{elbaz2026oxil}, and Hopper/Blackwell polar-factorization kernels \citep{yigit2026polarozakilite} address orthogonal compute or inference bottlenecks. On hardware efficiency, \textbf{B-PAC} \citep{cheng2026bpac} eliminates floating-point arithmetic by learning discrete $\{0,1\}$ two-input Boolean LUT networks via bit-flip propagation: its 10.24M-gate scale runs on GPUs (CIFAR-10/100), whereas its 7.1\,s 0-DSP FPGA trainer (Vivado 2023.1, 150.0\,MHz) trains 1,000-gate MNIST circuits (92.85\%); in contrast, ZipSR-AdamW and \texttt{zipsr-silicon} preserve differentiable gradient-based LLM training over masterless BF16-SR weights and 4-bit moments. On precision and smoothing theory, \textbf{LOTION} \citep{kwun2025lotion} derives second-order stochastic-rounding smoothing $\mathcal{L}(w)+\tfrac{1}{2}\operatorname{tr}(H\Sigma_\varepsilon)$ inside FP32-master QAT via explicit Gauss--Newton curvature regularization, and \citet{ozkara2025srllm} derive a first-order modified-flow gradient $\ell_1$ penalty under masterless BF16+SR; our formulation operates with zero extra forward/backward overhead using coordinate-relative $\operatorname{ulp}(W_i)\propto|W_i|$ BF16-SR writeback. Complementary analyses show that SR elevates small matrix singular values \citep{ma2026srsingular}, that low-bit optimizer-state staleness benefits from resets \citep{topollai2026staleness}, and that weight averaging trades lag against isotropic PTQ noise (\textbf{LNWA}, \citealp{wang2026lnwaptq}), whereas our tail-averaging setting faces a non-vanishing SR diffusion floor. Finally, \citet{nahum2026lessprecision} study 100 Qwen2.5-7B-Instruct fine-tuning runs (1--3 seeds, Science Q\&A and Countdown). Switching weights, gradients, and optimizer states jointly to BF16-RTN shifts Countdown forgetting from 32.8 to 17.2 points at $\text{lr}=5\times10^{-5}$. Their setup does not test unbiased stochastic rounding (SR). Paired with BF16-RN writeback-freezing audits in unlearning \citep{yuan2026bf16freezing} and hybrid recurrent-state reasoning \citep{qin2026cannotforget}, these results show that RTN stalling should be fixed with unbiased BF16-SR rather than FP32 master copies. Our hard binary cautious masking follows \citet{liang2024coptim} and cautious weight decay \citep{chen2025cwd}.

\paragraph{Version 4 related-work positioning.}
Three areas inform our \texttt{v0.3.0} bridges and scaling studies. For sparse RL weight synchronization, \textbf{PULSE} \citep{pulse2026} and \textbf{vime v0.4.0} \citep{vime2026} transmit generic sparse BF16 parameter deltas over NCCL; our \texttt{integrations/miles/} bridge instead hooks directly into the optimizer's \texttt{EPILOGUE=4} dirty-block bitmask with fail-closed overflow protection and in-place \texttt{Split-MXFP8} scatter. For hyperparameter transfer of orthogonalized optimizers, \textbf{CompleteP-Muon} \citep{completepmuon2026} analyzes width-, depth-, and horizon-dependent learning-rate scaling; Section~\ref{sec:v4-mup-plus1} tests transfer of masterless BF16-SR \texttt{ZipSR-Muon-ASM} directly in dimensionless $\theta_{\text{peak}}$ coordinates. For clean-room looped decoding and conditional lookup tables, \textbf{LoopCD-POSTECH} \citep{loopcdpostech2026}, \textbf{LoopCD-Apple} \citep{loopcdapple2026}, \textbf{LoopBit} \citep{loopbit2026}, \textbf{LoopQ} \citep{loopq2026}, and DeepSeek \textbf{Engram} \citep{deepseek2026engram} motivate our CPU-verified Tier-1 \texttt{Dual-Engram} bridge with monotonic $\Delta_{\mathrm{TV}} \le 0.025$ fail-safe backoff. On low-precision training dynamics, \textbf{TetraJet-v2} \citep{tetrajet2026} studies full-linear NVFP4 pretraining with late-stage precision switching, while \textbf{AMUSE} \citep{amuse2026} proposes dual-sequence schedule-free interpolation; in internal 4-bit ablations, schedule-free dual-sequence interpolation under masterless BF16-SR produced $+0.057988/+0.096608$\,nats degradation and is retained strictly as a closed negative result. Complementing low-bit GEMM arithmetic and forward representation design, \textbf{TetraBack} \citep{chen2026tetraback} diagnoses a backward optimization bias in microscaled 4-bit (MXFP4/NVFP4) quantization-aware training, where omitting the gradient path through input-dependent UE8M0/E4M3 group scales in the activation straight-through estimator induces sustained activation and Pre-FFN RMSNorm weight drift across 3B--94B MoE models. By restoring this scale-dependent activation gradient via a continuous backward surrogate without altering forward computation, TetraBack reduces the activation-quantization loss gap by up to 41\% while retaining standard high-precision master weights and uncompressed AdamW/Muon optimizer states (weight-side correction regresses MoE-3B loss from 1.9304 to 1.9315). Our method addresses a strictly orthogonal bottleneck: eliminating persistent FP32 master weights and compressing optimizer states through masterless stochastic-rounding weight updates and division-free low-bit state representations, making the two techniques complementary rather than competing. Finally, an independent three-part public study reproduces and extends ZipSR in zero-PyTorch Blackwell PTX (\texttt{Sleek}) across AdamW scaling \citep{ologan2026part1}, Muon \citep{ologan2026part2}, and Dion \citep{ologan2026part3}; Section~\ref{sec:v4-ologan} summarizes those results under strict stack separation.

\section{ZipSRAdamW v3.1 Method}
\label{sec:method}

\begin{figure}[t]
  \centering
  \includegraphics[width=0.98\textwidth]{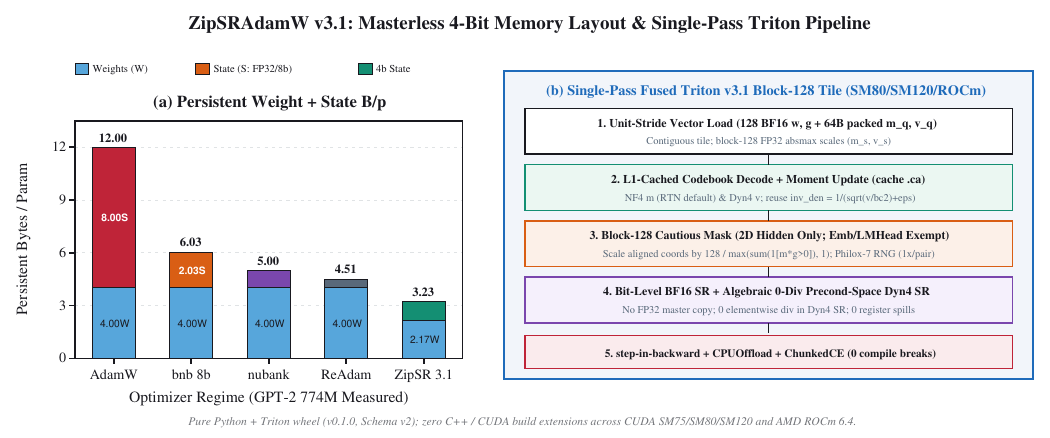}
  \caption{ZipSRAdamW v3.1 architecture. (a)~Measured persistent weight plus physical optimizer-state bytes/parameter on \texttt{GPT2\_774M} compared against FP32 AdamW, \texttt{bitsandbytes} 8-bit, measured \texttt{nubank} ZIP-SR (5.00\,B/p), and fixed ReAdam Eq.~6 reference (4.51\,B/p). (b)~Single-pass fused Triton v3.1 block-128 tile with L1-cached NF4/Dyn4 decode (NF4 $m$ defaults to RTN), 2D-only Cautious masking, Philox-7 RNG, bit-level BF16 SR, and algebraic zero-division Dyn4 SR.}
  \label{fig:arch}
\end{figure}

Figure~\ref{fig:arch} sketches the persistent memory taxonomy alongside the five stages of our single-pass Triton v3.1 block-128 tile.

\subsection{Emb32/LN32 Precision Allocation and Codebooks}
Every transformer parameter maps to one of two persistent tiers:
\begin{itemize}
  \item \textbf{Protected FP32 tier (Emb32/LN32).} Sparse embedding tables (wte, wpe, embed\_tokens), optional untied lm\_head layers (ablated in Section~\ref{sec:exp-conv}), and all 1D norm scales ($<0.001$\,B/p) stay in FP32 to prevent sparse underflow and scale drift.
  \item \textbf{Masterless 2D BF16 tier.} Dense projection matrices ($n \ge 4096$, $n \bmod 128 = 0$) store weights in BF16 (2.0\,B/p) with zero FP32 master copy. Optimizer states pack signed NF4 first moments $m$ (defaulting to RTN via \texttt{m\_nf4\_sr=False}) and unsigned Dyn4 second moments $v$ at block size 128 (two nibbles per byte, one FP32 absmax scale per 128 elements):
  \begin{equation}
    B_{\text{state}} = 2 \times \left(\frac{4}{8} + \frac{4}{128}\right) = 1.0625\,\text{B/p}.
  \end{equation}
\end{itemize}
Table~\ref{tab:codebooks-oss} lists the exact 16-level NF4 and Dyn4 codebook values extracted directly from the Triton kernel. For large-vocabulary models, our 185-line pure-PyTorch chunked linear cross-entropy function avoids materializing $[B \cdot T, V]$ logits (over 2.3\,GiB in FP32 at $B \cdot T = 4096$). It sums losses on-device with zero .item() calls, recomputes one chunk in backward via addmm\_, and compiles with \PartADynamoBreaks{} Dynamo graph breaks.

\subsection{Algebraic Zero-Division Preconditioner-Space Dyn4 SR}
Given second moment $v \ge 0$, block absmax scale $s_v = \max(\max_i v_i, 10^{-12})$, bias-correction factor $\beta_{2c} = 1 - \beta_2^t$, and denominator floor $\varepsilon$, standard preconditioner-space SR \citep{zipsr2026} brackets $\bar{v} = \operatorname{clip}(v/s_v, 0, 1) \in [q_{\mathrm{lo}}, q_{\mathrm{hi}}]$ on the Dyn4 grid and rounds to the lower code with probability
\begin{equation}
  p_{\text{left}} = \frac{f(v) - f(v_{\text{hi}})}{f(v_{\text{lo}}) - f(v_{\text{hi}})}, \qquad f(x) = \frac{1}{\bigl(\sqrt{x/\beta_{2c}} + \varepsilon\bigr)}.
  \label{eq:precond-f}
\end{equation}
Here $+\varepsilon$ sits strictly outside the square root. Evaluating $f(v_{\mathrm{lo}})$ and $f(v_{\mathrm{hi}})$ directly costs two extra elementwise divisions and square roots per element. Defining block scalar $S = \sqrt{s_v / \beta_{2c}}$, $d_L = \sqrt{q_{\mathrm{lo}}}\,S + \varepsilon$, and $d_R = \sqrt{q_{\mathrm{hi}}}\,S + \varepsilon$ yields a division-free identity.

\begin{proposition}[Zero-Division Preconditioner-Space Rounding]
For any $v \in [q_{\mathrm{lo}} s_v, q_{\mathrm{hi}} s_v]$ with $S > 0$ and $\mathrm{inv\_den} = 1/\bigl(\sqrt{v/\beta_{2c}} + \varepsilon\bigr)$ already computed for the Adam step,
\begin{equation}
  p_{\text{left}} = (\mathrm{inv\_den} \cdot d_L) \cdot \left(\sqrt{q_{\mathrm{hi}}}\,S - \sqrt{v/\beta_{2c}}\right) \cdot \frac{1}{\sqrt{q_{\mathrm{hi}}} - \sqrt{q_{\mathrm{lo}}}} \cdot \frac{1}{S}.
  \label{eq:nodiv-sr}
\end{equation}
\end{proposition}
\begin{proof}
Because $f(v) - f(v_{\text{hi}}) = (d_R - d_x)/(d_x d_R)$ and $f(v_{\text{lo}}) - f(v_{\text{hi}}) = (d_R - d_L)/(d_L d_R)$, the factor $d_R$ cancels identically, while $d_R - d_L = (\sqrt{q_{\mathrm{hi}}} - \sqrt{q_{\mathrm{lo}}}) S$ and $d_R - d_x = \sqrt{q_{\mathrm{hi}}}\,S - \sqrt{v/\beta_{2c}}$. Substituting $1/d_x = \mathrm{inv\_den}$ yields \eqref{eq:nodiv-sr} with zero elementwise divisions or extra square roots; both $1/S$ and $1/(\sqrt{q_{\mathrm{hi}}} - \sqrt{q_{\mathrm{lo}}})$ are hoisted per block or baked as constants.
\end{proof}

\subsection{Bit-Level BF16 SR, Philox-7, L1 Codebooks, and 2D-Only Cautious}
For each IEEE-754 FP32 ideal update $w_{\text{ideal}} = w(1 - \eta\lambda) - \eta \cdot \mathrm{upd}$, let $u = \mathrm{bitcast}_{u32}(w_{\text{ideal}})$. Adding a uniform 16-bit integer $r_{16} \in \{0, \dots, 65535\}$ to finite non-special magnitudes and masking with 0xFFFF0000 executes exact unbiased BF16 SR in 4 integer instructions. One \texttt{tl.randint4x} call with Philox-7 \citep{salmon2011philox} per element pair emits four 32-bit words: $u_0$ supplies two 16-bit BF16 SR draws, $(u_1, u_2)$ supply 24-bit Dyn4 SR uniforms, and $u_3$ supplies optional NF4 momentum SR draws (disabled by default; RTN).

\paragraph{L1 codebook caching and 2D-only Cautious masking.}
Triton v2 replaced global gathers with 4-level balanced register mux trees. In v3.1, packing NF4, Dyn4, $\sqrt{\text{Dyn4}}$, and $1/\Delta\sqrt{\text{Dyn4}}$ into a 256-byte FP32 table plus a 128-byte int64[16] pair table loaded via \texttt{.ca} serves threads from L1 cache while cutting register pressure. Sequential 1D-[128] looping keeps spills at \VerSmOneTwentySpills{}. Following \citet{liang2024coptim}, we mask coordinates with $m_t \cdot g_t \le 0$ per 128-element block and rescale active coordinates by $128/\max(\sum_i \mathbb{I}[m_i g_i > 0], 1)$. Dot-separated segment matching exempts embeddings, norms, routers (mlp.gate), and untied lm\_head while keeping dense SwiGLU mlp.gate\_proj masked.

\begin{figure}[t]
  \centering
  \rule{\textwidth}{0.6pt}
  \vspace{-4pt}
  \noindent\textbf{Algorithm 1} Fused Single-Pass Block-128 Triton v3.1 Update (num\_warps=1 on SM80/SM120, max\_nreg=64)
  \vspace{2pt}
  \rule{\textwidth}{0.4pt}
  \small
  \begin{enumerate}
    \item \textbf{Guard \& Dispatch:} Fail-closed dtype check accepts only (bfloat16, float32). Multi-tensor launch groups compatible tensors up to mt\_max\_numel into 1--2 Triton launches; each CTA iterates sequentially over BPP 128-element blocks.
    \item \textbf{Vector Load \& Unpack:} Load contiguous 128 BF16 $(w, g)$ and 64 packed bytes $(m_q, v_q)$ plus block scales $(m_s, v_s)$. Unpack nibbles via tl.join/split and decode via L1 .ca tables (or zero-LUT mux trees).
    \item \textbf{Adam Moment \& Single Division:} Compute $m_t = \beta_1 m + (1-\beta_1)g$, $v_t = \max(\beta_2 v + (1-\beta_2)g^2, 0)$, $\mathrm{inv\_den} = 1/\bigl(\sqrt{v_t/\beta_{2c}} + \varepsilon\bigr)$, and $\mathrm{upd} = (m_t/\beta_{1c}) \cdot \mathrm{inv\_den}$.
    \item \textbf{2D Cautious Mask:} If USE\_CAUTIOUS, compute $c = \mathbb{I}[m_t g > 0]$ and rescale $\mathrm{upd} \leftarrow \mathrm{upd} \cdot c \cdot (128 / \max(\sum c, 1))$.
    \item \textbf{Philox-7 Draw \& BF16 SR Writeback:} Call tl.randint4x(seed, byte\_offs, 7) once per pair. Apply decoupled decay and bit-level BF16 SR to write $w_{\text{new}}$ directly in-place (no master copy).
    \item \textbf{Hoisted Scales \& 0-Div Quantize:} Compute block scales $(m_{s,\text{new}}, v_{s,\text{new}})$, hoist $1/m_{s,\text{new}}$, $1/v_{s,\text{new}}$, $S = \sqrt{v_{s,\text{new}}/\beta_{2c}}$, and $1/S$. Encode NF4 $m$ (RTN by default; optional SR) and Dyn4 $v$ via \eqref{eq:nodiv-sr}; pack nibbles and store contiguously.
  \end{enumerate}
  \vspace{-2pt}
  \rule{\textwidth}{0.6pt}
\end{figure}

\subsection{Transient FP32 Accumulation, Step-in-Backward, and CPU Offload}
At high gradient accumulation ($g_a = 32$ at 124M), accumulating micro-gradients in BF16 loses precision. Our controller streams micro-gradients into transient FP32 accumulators (0\,B/p persistent) and releases them asserting \PartBResidualBytes{} residual bytes. On low accumulation ($g_a \le 4$), transient FP32 buffers add peak VRAM without accuracy gains once 1D norms stay FP32. Wheel \texttt{v\WheelVer{}} therefore sets the automatic rule to \texttt{use\_transient\_fp32\_grad = (ga >= 5)}.

When single-GPU VRAM binds hardest, step-in-backward updates each parameter inside PyTorch's post-accumulate gradient hook and frees the gradient immediately. For 6.74B models on 24\,GB cards, CPUOffloadZipSR keeps packed 4-bit states in pinned host memory (0 bytes on GPU) while streaming one parameter tile at a time during backward. For multi-rank DDP, DDPTransientFP32GradController runs FP32 bucket all\_reduce on micro-step $g_a - 1$ and emits rank-invariant SR seeds when unsharded (\PartBUnshardedUnique{} unique seed across 4 ranks) or rank-distinct seeds when sharded (\PartBShardedUnique{} unique seeds). Two-rank 24-step runs match bit-exactly (\PartBMaxParamDiff{} max parameter difference).

\section{Empirical Results}
\label{sec:experiments}

We strictly separate hardware SKUs and software stacks across four backends: NVIDIA RTX PRO 6000 Blackwell SM120 (PyTorch \HwGfourTorch{}, Triton \HwGfourTriton{}, torchao \HwGfourTorchao{}), NVIDIA A100-SXM4-80GB SM80 (PyTorch \HwAoneZeroZeroTorch{}, Triton \HwAoneZeroZeroTriton{}, bitsandbytes \HwBnbVer{}), AMD RX 7800 XT 16\,GB ROCm \HwRocmHipShort{} (PyTorch \HwRocmTorch{}, Triton \HwRocmTriton{}), and dual NVIDIA Tesla T4 SM75 (PyTorch \HwTfFourTorch{}, NCCL \HwTfFourNccl{}). Pretraining uses cached kjj0/fineweb10B-gpt2 shards \citep{penedo2024fineweb}.

\subsection{Numerical Parity, Zero Register Spills, and Codebook Verification}
On \HwAoneZeroZeroGpu{}, the L1-cached v3.1 Dyn4 SR kernel matches the zero-LUT algebraic register path with \VerAoneZeroZeroLOneMismatch{} mismatches over \VerAoneZeroZeroLOneElem{} elements (0.0 max dequantization diff), and the zero-LUT path matches reference rounding with \VerAoneZeroZeroNoDivMismatch{} mismatches. Both SM80 and SM120 compile with \VerSmOneTwentySpills{} register spills. On $10^6$-sample SR probes, max $|z| = \VerAoneZeroZeroMaxZ{}$ (A100) and max $|\text{bias}|/\text{ULP} = \VerRocmMaxBiasUlp{}$ (ROCm). Single-tensor and multi-tensor launches match bit-exactly across bpp $\in \{1, 2, 4, 8, 16\}$. Legacy check task5 observed \VerAoneZeroZeroLutMismatchTFive{} tie flip on LUT-vs-zero-LUT (versus \VerAoneZeroZeroLutMismatchTThree{} in task3) from one FP32 boundary tie.

\begin{table}[t]
\centering
\caption{Exact 16-level \texttt{NF4} (signed first moment $m$, default RTN: \texttt{m\_nf4\_sr=False}) and \texttt{Dyn4} (unsigned second moment $v$, preconditioner-space SR) codebooks extracted directly from the Triton kernel, paired with the final OSS \texttt{v0.1.0} wheel (\WheelTag{}) verification matrix across SM120, ROCm 6.4, and dual Tesla T4 (SM75, NCCL).}
\label{tab:codebooks-oss}
\resizebox{\textwidth}{!}{%
\begin{tabular}{lrrrrrrrr}
\toprule
Codebook (indices) & 0 / 8 & 1 / 9 & 2 / 10 & 3 / 11 & 4 / 12 & 5 / 13 & 6 / 14 & 7 / 15 \\
\midrule
NF4 (0--7) & -1.0000 & -0.6962 & -0.5251 & -0.3949 & -0.2844 & -0.1848 & -0.0911 & 0.0000 \\
NF4 (8--15) & 0.0796 & 0.1609 & 0.2461 & 0.3379 & 0.4407 & 0.5626 & 0.7230 & 1.0000 \\
Dyn4 (0--7) & 0.00000 & 0.00325 & 0.00775 & 0.02125 & 0.04375 & 0.06625 & 0.08875 & 0.15625 \\
Dyn4 (8--15) & 0.26875 & 0.38125 & 0.49375 & 0.60625 & 0.71875 & 0.83125 & 0.94375 & 1.00000 \\
\bottomrule
\end{tabular}%
}

\vspace{3pt}
\resizebox{\textwidth}{!}{%
\begin{tabular}{llll}
\toprule
Target Backend & Software Stack & Verified Capabilities (Final Wheel \texttt{v\WheelVer{}}) & Result \\
\midrule
RTX PRO 6000 (SM120) & PyTorch \HwGfourTorch{}, Triton \HwGfourTriton{} & Inductor \texttt{fullgraph=True} (0 breaks), CUDAGraph 4/4, \texttt{capturable} SR (\OssCapFrozen{}/4096 frozen), \texttt{ZipSRState4Bit} (\OssAoPhysSeven{}\,B/p) & 6/6 PASS \\
RTX PRO 6000 (SM120) & \texttt{transformers} \OssHfVer{} & \texttt{CPUOffloadZipSR}+sib (6.74B: \OffSevenResThree{}\,GiB full), \texttt{MuonWithZipSRAux}, offline HF \texttt{Trainer(bf16=True)} & 3/3 PASS \\
RX 7800 XT (ROCm 6.4) & PyTorch \HwRocmTorch{}, Triton \HwRocmTriton{} & \texttt{pytest} GPU 2/2, \texttt{CPUOffloadZipSR}, \texttt{MuonWithZipSRAux}, OSS Wave32 Philox-7 bench (\RocmThreeOneOneTwoFourSpeedupX{}$\times$/\RocmThreeOneOneTwoFiveSpeedupX{}$\times$) & PASS \\
Dual Tesla T4 (SM75) & PyTorch \HwTfFourTorch{}, NCCL \HwTfFourNccl{} & DDP transient FP32, FSDP2+DTensor DCP 2$\to$1 (0.0 diff), uneven [191,128], \texttt{FSDP2}+\texttt{ChunkedCE} (bf16/fp32) & PASS \\
\bottomrule
\end{tabular}%
}
\end{table}

\subsection{Cross-Backend Speed Crossover and Honest Consumer GPU Memory Tiers}
\begin{figure}[t]
  \centering
  \includegraphics[width=0.98\textwidth]{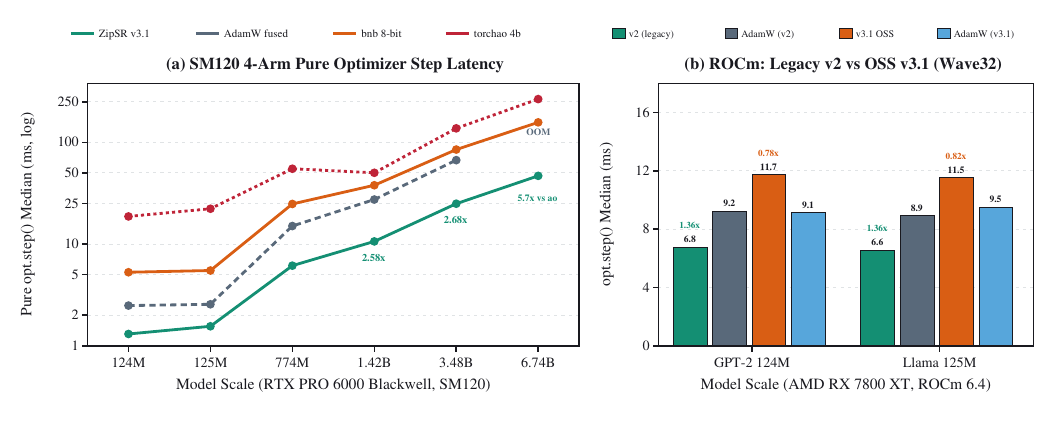}
  \caption{Cross-backend optimizer latency. (a)~RTX PRO 6000 Blackwell (SM120) 4-arm pure \texttt{opt.step()} median latency (log scale) across 124M--6.74B: ZipSR v3.1 beats fused AdamW across the entire 124M--3.48B range (\SpdGfourMinVsAdamwX$\times$--\SpdGfourMaxVsAdamwX$\times$) and beats \texttt{torchao} 4-bit up to 6.74B (where AdamW OOMs 96\,GB). (b)~RX 7800 XT ROCm 6.4 (\texttt{gfx1101}, Wave32) explicitly separating legacy Triton v2 (\RocmOneTwoFourVTwoVsAdamwX$\times$/\RocmOneTwoFiveVTwoVsAdamwX$\times$) from final OSS wheel v3.1 Wave32 Philox-7 (\RocmThreeOneOneTwoFourSpeedupX$\times$/\RocmThreeOneOneTwoFiveSpeedupX$\times$).}
  \label{fig:speed}
\end{figure}

Table~\ref{tab:speed} and Figure~\ref{fig:speed} compare pure opt.step() medians on A100 SM80, RTX PRO 6000 Blackwell SM120 (up to 6.74B), and AMD RX 7800 XT ROCm \HwRocmHipShort{}.

\begin{table}[t]
\centering
\caption{Optimizer kernel latency and compiled end-to-end throughput across three hardware backends. Panel (a) measures A100-SXM4-80GB (SM80) pure \texttt{opt.step()} medians; Panel (b) reports RTX PRO 6000 Blackwell (SM120, PyTorch \HwGfourTorch{}, Triton \HwGfourTriton{}) up to \texttt{6.74B} where fused FP32 AdamW OOMs 96\,GB; Panel (c) separates A100 E2E throughput and RX 7800 XT ROCm 6.4 (\texttt{gfx1101}, Wave32) legacy Triton v2 vs.\ final OSS wheel v3.1 (\texttt{philox\_rounds=7}, Wave32).}
\label{tab:speed}
\resizebox{\textwidth}{!}{%
\begin{tabular}{llrrrrrr}
\toprule
\multicolumn{8}{l}{\textbf{(a) NVIDIA A100 SM80 Pure \normalfont\texttt{opt.step()} \textbf{Latency \& Crossover (4-Arm)}}} \\
\midrule
Model & Arm & Wt/St/Tot B/p & Median (ms) & RW B/p & GB/s & HBM2e\% & ZipSR Speedup (vs A/b/ao) \\
\midrule
\texttt{GPT2\_124M} & AdamW / bnb / torchao & \BppAoneOneTwoFourAdamwTot{}/\BppAoneOneTwoFourBnbTot{}/\BppAoneOneTwoFourTorchaoTot{} & \SpdAoneOneTwoFourAdamwMs{} / \SpdAoneOneTwoFourBnbMs{} / \SpdAoneOneTwoFourTorchaoMs{} & \SpdAoneOneTwoFourAdamwRw{} & \SpdAoneOneTwoFourAdamwGbs{} & \SpdAoneOneTwoFourAdamwHbmPct{} & \SpdAoneOneTwoFourVsAdamwX$\times$ / \SpdAoneOneTwoFourVsBnbX$\times$ / \SpdAoneOneTwoFourVsTorchaoX$\times$ \\
\texttt{GPT2\_124M} & \textbf{ZipSR v3.1 (MT, bpp=8)} & \BppAoneOneTwoFourZipsrW{}/\BppAoneOneTwoFourZipsrS{}/\BppAoneOneTwoFourZipsrTot{} & \textbf{\SpdAoneOneTwoFourZipsrMs{}} & \SpdAoneOneTwoFourZipsrRw{} & \SpdAoneOneTwoFourZipsrGbs{} & \SpdAoneOneTwoFourZipsrHbmPct{} & -- \\
\texttt{GPT2\_774M} & AdamW / bnb / torchao & \BppAoneSevenSevenFourAdamwTot{}/\BppAoneSevenSevenFourBnbTot{}/\BppAoneSevenSevenFourTorchaoTot{} & \SpdAoneSevenSevenFourAdamwMs{} / \SpdAoneSevenSevenFourBnbMs{} / \SpdAoneSevenSevenFourTorchaoMs{} & \SpdAoneSevenSevenFourAdamwRw{} & \SpdAoneSevenSevenFourAdamwGbs{} & \SpdAoneSevenSevenFourAdamwHbmPct{} & \SpdAoneSevenSevenFourVsAdamwX$\times$ / \SpdAoneSevenSevenFourVsBnbX$\times$ / \SpdAoneSevenSevenFourVsTorchaoX$\times$ \\
\texttt{GPT2\_774M} & \textbf{ZipSR v3.1 (MT, bpp=4)} & \BppAoneSevenSevenFourZipsrW{}/\BppAoneSevenSevenFourZipsrS{}/\BppAoneSevenSevenFourZipsrTot{} & \textbf{\SpdAoneSevenSevenFourZipsrMs{}} & \SpdAoneSevenSevenFourZipsrRw{} & \SpdAoneSevenSevenFourZipsrGbs{} & \SpdAoneSevenSevenFourZipsrHbmPct{} & -- \\
\texttt{ModernLlama\_1.42B} & AdamW / bnb / torchao & \BppAoneOneFiveBAdamwTot{}/\BppAoneOneFiveBBnbTot{}/\BppAoneOneFiveBTorchaoTot{} & \SpdAoneOneFiveBAdamwMs{} / \SpdAoneOneFiveBBnbMs{} / \SpdAoneOneFiveBTorchaoMs{} & \SpdAoneOneFiveBAdamwRw{} & \SpdAoneOneFiveBAdamwGbs{} & \SpdAoneOneFiveBAdamwHbmPct{} & \textbf{\SpdAoneOneFiveBVsAdamwX$\times$} / \SpdAoneOneFiveBVsBnbX$\times$ / \SpdAoneOneFiveBVsTorchaoX$\times$ \\
\texttt{ModernLlama\_1.42B} & \textbf{ZipSR v3.1 (MT, bpp=4)} & \BppAoneOneFiveBZipsrW{}/\BppAoneOneFiveBZipsrS{}/\BppAoneOneFiveBZipsrTot{} & \textbf{\SpdAoneOneFiveBZipsrMs{}} & \SpdAoneOneFiveBZipsrRw{} & \SpdAoneOneFiveBZipsrGbs{} & \SpdAoneOneFiveBZipsrHbmPct{} & -- \\
\texttt{ModernLlama\_3.48B} & AdamW / bnb / torchao & \BppAoneThreeFourEightBAdamwTot{}/\BppAoneThreeFourEightBBnbTot{}/\BppAoneThreeFourEightBTorchaoTot{} & \SpdAoneThreeFourEightBAdamwMs{} / \SpdAoneThreeFourEightBBnbMs{} / \SpdAoneThreeFourEightBTorchaoMs{} & \SpdAoneThreeFourEightBAdamwRw{} & \SpdAoneThreeFourEightBAdamwGbs{} & \SpdAoneThreeFourEightBAdamwHbmPct{} & \textbf{\SpdAoneThreeFourEightBVsAdamwX$\times$} / \SpdAoneThreeFourEightBVsBnbX$\times$ / \SpdAoneThreeFourEightBVsTorchaoX$\times$ \\
\texttt{ModernLlama\_3.48B} & \textbf{ZipSR v3.1 (MT, bpp=4)} & \BppAoneThreeFourEightBZipsrW{}/\BppAoneThreeFourEightBZipsrS{}/\BppAoneThreeFourEightBZipsrTot{} & \textbf{\SpdAoneThreeFourEightBZipsrMs{}} & \SpdAoneThreeFourEightBZipsrRw{} & \SpdAoneThreeFourEightBZipsrGbs{} & \SpdAoneThreeFourEightBZipsrHbmPct{} & -- \\
\bottomrule
\end{tabular}%
}

\vspace{3pt}
\resizebox{\textwidth}{!}{%
\begin{tabular}{lrrrrrr}
\toprule
\multicolumn{7}{l}{\textbf{(b) RTX PRO 6000 Blackwell (SM120) Pure \normalfont\texttt{opt.step()} \textbf{Median (ms) \& Speedup (4-Arm, 124M--6.74B)}}} \\
\midrule
Model & AdamW (ms) & bnb 8b (ms) & torchao 4b (ms) & \textbf{ZipSR v3.1 (ms)} & ZipSR GB/s & ZipSR vs A / b / ao \\
\midrule
\texttt{GPT2\_124M} & \SpdGfourOneTwoFourAdamwMs{} & \SpdGfourOneTwoFourBnbMs{} & \SpdGfourOneTwoFourTorchaoMs{} & \textbf{\SpdGfourOneTwoFourZipsrMs{}} & \SpdGfourOneTwoFourZipsrGbs{} & \textbf{\SpdGfourOneTwoFourVsAdamwX$\times$} / \SpdGfourOneTwoFourVsBnbX$\times$ / \SpdGfourOneTwoFourVsTorchaoX$\times$ \\
\texttt{ModernLlama\_125M} & \SpdGfourOneTwoFiveAdamwMs{} & \SpdGfourOneTwoFiveBnbMs{} & \SpdGfourOneTwoFiveTorchaoMs{} & \textbf{\SpdGfourOneTwoFiveZipsrMs{}} & \SpdGfourOneTwoFiveZipsrGbs{} & \textbf{\SpdGfourOneTwoFiveVsAdamwX$\times$} / \SpdGfourOneTwoFiveVsBnbX$\times$ / \SpdGfourOneTwoFiveVsTorchaoX$\times$ \\
\texttt{GPT2\_774M} & \SpdGfourSevenSevenFourAdamwMs{} & \SpdGfourSevenSevenFourBnbMs{} & \SpdGfourSevenSevenFourTorchaoMs{} & \textbf{\SpdGfourSevenSevenFourZipsrMs{}} & \SpdGfourSevenSevenFourZipsrGbs{} & \textbf{\SpdGfourSevenSevenFourVsAdamwX$\times$} / \SpdGfourSevenSevenFourVsBnbX$\times$ / \SpdGfourSevenSevenFourVsTorchaoX$\times$ \\
\texttt{ModernLlama\_1.42B} & \SpdGfourOneFiveBAdamwMs{} & \SpdGfourOneFiveBBnbMs{} & \SpdGfourOneFiveBTorchaoMs{} & \textbf{\SpdGfourOneFiveBZipsrMs{}} & \SpdGfourOneFiveBZipsrGbs{} & \textbf{\SpdGfourOneFiveBVsAdamwX$\times$} / \SpdGfourOneFiveBVsBnbX$\times$ / \SpdGfourOneFiveBVsTorchaoX$\times$ \\
\texttt{ModernLlama\_3.48B} & \SpdGfourThreeFourEightBAdamwMs{} & \SpdGfourThreeFourEightBBnbMs{} & \SpdGfourThreeFourEightBTorchaoMs{} & \textbf{\SpdGfourThreeFourEightBZipsrMs{}} & \SpdGfourThreeFourEightBZipsrGbs{} & \textbf{\SpdGfourThreeFourEightBVsAdamwX$\times$} / \SpdGfourThreeFourEightBVsBnbX$\times$ / \SpdGfourThreeFourEightBVsTorchaoX$\times$ \\
\texttt{ModernLlama\_6.74B} & OOM & \SpdGfourSixSevenFourBBnbMs{} & \SpdGfourSixSevenFourBTorchaoMs{} & \textbf{\SpdGfourSixSevenFourBZipsrMs{}} & \SpdGfourSixSevenFourBZipsrGbs{} & OOM / \SpdGfourSixSevenFourBVsBnbX$\times$ / \SpdGfourSixSevenFourBVsTorchaoX$\times$ \\
\bottomrule
\end{tabular}%
}

\vspace{3pt}
\resizebox{\textwidth}{!}{%
\begin{tabular}{llrrrrr}
\toprule
\multicolumn{7}{l}{\textbf{(c) Compiled A100 E2E (0 Graph Breaks) \& RX 7800 XT ROCm 6.4 (Legacy v2 vs.\ Final OSS v3.1)}} \\
\midrule
Platform / Model & Arm / Version & Step (ms) & opt.step (ms) & tok/s & Peak Res. (GiB) & Speedup vs. AdamW \\
\midrule
A100 / \texttt{GPT2\_124M} (mbs=16) & AdamW / \textbf{ZipSR v3.1} & \EtwoEAoneOneTwoFourAdamwStepMs{} / \textbf{\EtwoEAoneOneTwoFourZipsrStepMs{}} & -- & \EtwoEAoneOneTwoFourAdamwTokS{} / \textbf{\EtwoEAoneOneTwoFourZipsrTokS{}} & \EtwoEAoneOneTwoFourAdamwRes{} / \textbf{\EtwoEAoneOneTwoFourZipsrRes{}} & Faster E2E \\
A100 / \texttt{Llama\_125M} (mbs=16) & AdamW / \textbf{ZipSR v3.1} & \EtwoEAoneOneTwoFiveAdamwStepMs{} / \textbf{\EtwoEAoneOneTwoFiveZipsrStepMs{}} & -- & \EtwoEAoneOneTwoFiveAdamwTokS{} / \textbf{\EtwoEAoneOneTwoFiveZipsrTokS{}} & \EtwoEAoneOneTwoFiveAdamwRes{} / \textbf{\EtwoEAoneOneTwoFiveZipsrRes{}} & Faster E2E \\
A100 / \texttt{GPT2\_774M} (mbs=4) & AdamW / \textbf{ZipSR v3.1} & \EtwoEAoneSevenSevenFourAdamwStepMs{} / \textbf{\EtwoEAoneSevenSevenFourZipsrStepMs{}} & -- & \EtwoEAoneSevenSevenFourAdamwTokS{} / \textbf{\EtwoEAoneSevenSevenFourZipsrTokS{}} & \EtwoEAoneSevenSevenFourAdamwRes{} / \textbf{\EtwoEAoneSevenSevenFourZipsrRes{}} & Faster E2E \\
\midrule
ROCm / \texttt{GPT2\_124M} (legacy) & v1 / AdamW / \textbf{v2} & -- & \RocmOneTwoFourVOneMs{} / \RocmOneTwoFourAdamwMs{} / \textbf{\RocmOneTwoFourVTwoMs{}} & \RocmOneTwoFourVTwoTokS{} (v2) & -- & \textbf{\RocmOneTwoFourVTwoVsAdamwX$\times$} (\RocmOneTwoFourVTwoVsVOneX$\times$ vs v1) \\
ROCm / \texttt{Llama\_125M} (legacy) & v1 / AdamW / \textbf{v2} & -- & \RocmOneTwoFiveVOneMs{} / \RocmOneTwoFiveAdamwMs{} / \textbf{\RocmOneTwoFiveVTwoMs{}} & \RocmOneTwoFiveVTwoTokS{} (v2) & -- & \textbf{\RocmOneTwoFiveVTwoVsAdamwX$\times$} (\RocmOneTwoFiveVTwoVsVOneX$\times$ vs v1) \\
ROCm / \texttt{GPT2\_124M} (OSS wheel) & AdamW / \textbf{v3.1 (Philox-7)} & -- & \RocmThreeOneOneTwoFourAdamwMs{} / \textbf{\RocmThreeOneOneTwoFourMs{}} & -- & \RocmThreeOneOneTwoFourAlloc{} (alloc) & \RocmThreeOneOneTwoFourSpeedupX$\times$ (Wave32) \\
ROCm / \texttt{Llama\_125M} (OSS wheel) & AdamW / \textbf{v3.1 (Philox-7)} & -- & \RocmThreeOneOneTwoFiveAdamwMs{} / \textbf{\RocmThreeOneOneTwoFiveMs{}} & -- & \RocmThreeOneOneTwoFiveAlloc{} (alloc) & \RocmThreeOneOneTwoFiveSpeedupX$\times$ (Wave32) \\
\bottomrule
\end{tabular}%
}
\end{table}

On \textbf{SM120 Blackwell}, ZipSR v3.1 beats fused FP32 AdamW across 124M--3.48B (\SpdGfourMinVsAdamwX$\times$--\SpdGfourMaxVsAdamwX$\times$). At 3.48B, it runs in \SpdGfourThreeFourEightBZipsrMs{}\,ms vs.\ \SpdGfourThreeFourEightBAdamwMs{}\,ms. Against torchao 4-bit, it is \SpdGfourMinVsAoX$\times$--\SpdGfourMaxVsAoX$\times$ faster. At 6.74B, fused AdamW OOMs 96\,GB, while ZipSR takes \SpdGfourSixSevenFourBZipsrMs{}\,ms vs.\ \SpdGfourSixSevenFourBTorchaoMs{}\,ms for torchao. On \textbf{A100 SM80}, crossover hits at 1.42B (\SpdAoneOneFiveBVsAdamwX$\times$) and 3.48B (\SpdAoneThreeFourEightBVsAdamwX$\times$). It also beats bnb 8-bit (\SpdAoneThreeFourEightBVsBnbX$\times$) and torchao (\SpdAoneThreeFourEightBVsTorchaoX$\times$) with \EtwoEAoneOneTwoFourZipsrGb{} graph breaks. On \textbf{RX 7800 XT ROCm \HwRocmHipShort{}}, we separate three kernel revisions clearly. Legacy Triton v2 beats fused AdamW at 124M (\RocmOneTwoFourVTwoVsAdamwX$\times$) and 125M (\RocmOneTwoFiveVTwoVsAdamwX$\times$). The initial \texttt{v0.1.0} OSS v3.1 release with uncalibrated Wave32 Philox-7 (\texttt{gfx1101}) ran \RocmThreeOneOneTwoFourMs{} vs.\ \RocmThreeOneOneTwoFourAdamwMs{}\,ms (\RocmThreeOneOneTwoFourSpeedupX$\times$) and \RocmThreeOneOneTwoFiveMs{} vs.\ \RocmThreeOneOneTwoFiveAdamwMs{}\,ms (\RocmThreeOneOneTwoFiveSpeedupX$\times$) due to register spills. Beginning in \texttt{v0.1.1} (preserved through \texttt{v0.2.7}), split HIP launch defaults (\texttt{num\_warps=1}, \texttt{num\_stages=1}, \texttt{waves\_per\_eu=2}, scalar SGPR block bases) eliminate all VGPR/SGPR spills and reach \textbf{2.52$\times$} at 124M (3.59 vs.\ 9.05\,ms, 0.75 vs.\ 1.86\,GiB live alloc) and \textbf{2.41$\times$} at 125M (3.89 vs.\ 9.36\,ms, 0.74 vs.\ 2.00\,GiB live alloc); see Section~\ref{sec:v2ext}.

\begin{table}[t]
\centering
\caption{Single-GPU full-parameter memory wall results across A100 SM80 and RTX PRO 6000 Blackwell (SM120; \texttt{ModernLlamaLM\_6.74B} uses \texttt{vocab=32{,}000}). Operational boundary: \texttt{step-in-backward} rows use $g_a=1$, \texttt{mbs=1}, unclipped and uncompiled execution; enabling standard transient FP32 accumulation (legacy v2 at 3.48B) takes \MemThreeVTwoOneRes{}\,GiB reserved. Pairing \texttt{CPUOffloadZipSR} with \texttt{step-in-backward} keeps \texttt{ModernLlamaLM\_6.74B} at \textbf{\OffSevenResThree{}\,GiB reserved from step 0 through steady state} (\OffSevenHostGb{}\,GB pinned host, \OffSevenDevStateBytes{}\,B state on GPU).}
\label{tab:memwall}
\resizebox{\textwidth}{!}{%
\begin{tabular}{lllrrrrrc}
\toprule
Model & Arm / Grad Mode & GPU / seq & B/p & Alloc Full (GiB) & Res.\ Full (GiB) & Steady Alloc & tok/s & Fits 16/24\,GB \\
\midrule
\texttt{Llama\_1.42B} & ZipSR v3.1 (\texttt{auto\_bypass}, mbs=4) & SM120 / 1024 & \BppAoneOneFiveBZipsrTot{} & \MemGfourOneFiveAutoAlloc{} & \MemGfourOneFiveAutoRes{} & \MemGfourOneFiveAutoAlloc{} & \MemGfourOneFiveAutoTokS{} & Yes / Yes \\
\texttt{Llama\_1.42B} & \textbf{ZipSR v3.1 (step-in-bwd, mbs=4)} & SM120 / 1024 & \BppAoneOneFiveBZipsrTot{} & \textbf{\MemGfourOneFiveSibAlloc{}} & \textbf{\MemGfourOneFiveSibRes{}} & \MemGfourOneFiveSibSteadyAlloc{} & \textbf{\MemGfourOneFiveSibTokS{}} & \textbf{Yes / Yes} \\
\midrule
\texttt{Llama\_3.48B} & FP32 AdamW (fused, mbs=1) & A100 / 1024 & 12.00 & \MemThreeAdamwOneAlloc{} & \MemThreeAdamwOneRes{} & \MemThreeAdamwOneAlloc{} & \MemThreeAdamwOneTokS{} & No / No \\
\texttt{Llama\_3.48B} & bnb 8-bit (mbs=1) & A100 / 1024 & 6.03 & \MemThreeBnbOneAlloc{} & \MemThreeBnbOneRes{} & \MemThreeBnbOneAlloc{} & \MemThreeBnbOneTokS{} & No / No \\
\texttt{Llama\_3.48B} & ZipSR v2 (standard, mbs=1) & A100 / 1024 & 3.15 & \MemThreeVTwoOneAlloc{} & \MemThreeVTwoOneRes{} & \MemThreeVTwoOneAlloc{} & \MemThreeVTwoOneTokS{} & No / No \\
\texttt{Llama\_3.48B} & ZipSR v3.1 (\texttt{auto\_bypass}, mbs=1) & A100 / 1024 & 3.15 & \MemThreeAutoOneAlloc{} & \MemThreeAutoOneRes{} & \MemThreeAutoOneAlloc{} & \MemThreeAutoOneTokS{} & No / Yes \\
\texttt{Llama\_3.48B} & \textbf{ZipSR v3.1 (step-in-bwd, mbs=1)} & A100 / 1024 & 3.15 & \textbf{\MemThreeSibOneAlloc{}} & \textbf{\MemThreeSibOneRes{}} & \MemThreeSibSteadyAlloc{} & \MemThreeSibOneTokS{} & \textbf{Yes* / Yes} \\
\texttt{Llama\_3.48B} & ZipSR v3.1 (\texttt{auto\_bypass}, mbs=1) & SM120 / 1024 & 3.15 & \MemGfourThreeAutoOneAlloc{} & \MemGfourThreeAutoOneRes{} & \MemGfourThreeAutoOneAlloc{} & \MemGfourThreeAutoOneTokS{} & No / Yes \\
\texttt{Llama\_3.48B} & \textbf{ZipSR v3.1 (step-in-bwd, mbs=1)} & SM120 / 1024 & 3.15 & \textbf{\MemGfourThreeSibOneAlloc{}} & \textbf{\MemGfourThreeSibOneRes{}} & \MemGfourThreeSibSteadyAlloc{} & \MemGfourThreeSibOneTokS{} & \textbf{Yes* / Yes} \\
\midrule
\texttt{Llama\_6.74B} & FP32 AdamW (fused, 96\,GB) & SM120 / 512 & 12.00 & OOM & OOM & OOM & -- & No / No \\
\texttt{Llama\_6.74B} & bnb 8-bit (standard, mbs=1) & SM120 / 512 & 6.03 & \MemGfourSevenBnbAlloc{} & \MemGfourSevenBnbRes{} & \MemGfourSevenBnbAlloc{} & \MemGfourSevenBnbTokS{} & No / No \\
\texttt{Llama\_6.74B} & torchao 4-bit (standard, mbs=1) & SM120 / 512 & 3.06 & \MemGfourSevenAoAlloc{} & \MemGfourSevenAoRes{} & \MemGfourSevenAoAlloc{} & \MemGfourSevenAoTokS{} & No / No \\
\texttt{Llama\_6.74B} & ZipSR v3.1 (\texttt{auto\_bypass}, mbs=1) & SM120 / 512 & \MemGfourSevenBpp{} & \MemGfourSevenAutoAlloc{} & \MemGfourSevenAutoRes{} & \MemGfourSevenAutoAlloc{} & \MemGfourSevenAutoTokS{} & No / No \\
\texttt{Llama\_6.74B} & ZipSR v3.1 (\texttt{step-in-bwd}, mbs=1) & SM120 / 512 & \MemGfourSevenBpp{} & \MemGfourSevenSibFiveAlloc{} & \MemGfourSevenSibFiveRes{} & \MemGfourSevenSibFiveSteady{} & \MemGfourSevenSibFiveTokS{} & No / Steady* \\
\texttt{Llama\_6.74B} & ZipSR v3.1 (\texttt{step-in-bwd}, mbs=1) & SM120 / 1024 & \MemGfourSevenBpp{} & \MemGfourSevenSibTenAlloc{} & \MemGfourSevenSibTenRes{} & \MemGfourSevenSibTenSteady{} & \MemGfourSevenSibTenTokS{} & No / Steady* \\
\texttt{Llama\_6.74B} & \textbf{CPUOffload + step-in-bwd (mbs=1)} & SM120 / 512 & \MemGfourSevenBpp{} & \textbf{\OffSevenAlloc{}} & \textbf{\OffSevenResThree{}} & \textbf{\OffSevenAlloc{}} & \OffSevenTokS{} & \textbf{No / Yes (Full)} \\
\bottomrule
\end{tabular}%
}
\end{table}

\begin{figure}[t]
  \centering
  \includegraphics[width=0.98\textwidth]{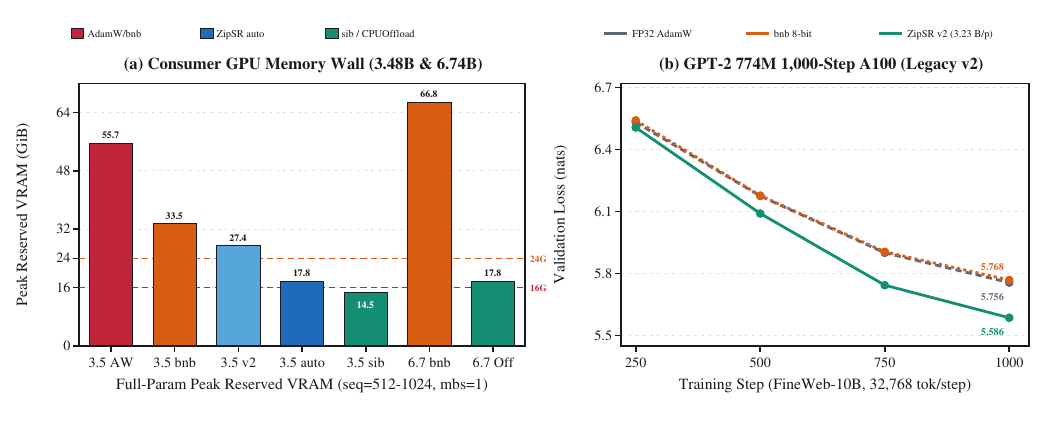}
  \caption{Consumer GPU memory wall and legacy A100 convergence. (a)~Full-parameter peak reserved VRAM across 3.48B (A100/SM120) and 6.74B (SM120) relative to 16\,GiB and 24\,GiB lines; \texttt{CPUOffloadZipSR} + \texttt{step-in-backward} keeps 6.74B at \OffSevenResThree{}\,GiB reserved from step 0 through steady state. (b)~\texttt{GPT2\_774M} 1,000-step A100 FineWeb-10B curve (legacy Triton v2, contrasted against SM120 v3.1 in Figure~\ref{fig:p02v2}).}
  \label{fig:memwall}
\end{figure}

Table~\ref{tab:memwall} and Figure~\ref{fig:memwall}(a) state practical consumer GPU tiers honestly rather than extrapolating tight bounds.
\begin{itemize}
  \item \textbf{1.5B on 16\,GB:} ModernLlamaLM-1.42B fits in \MemGfourOneFiveSibRes{}\,GiB reserved (step-in-backward, mbs=4, SM120) or \MemGfourOneFiveAutoRes{}\,GiB (auto\_bypass).
  \item \textbf{3.48B on 24\,GB (normal) or 16\,GB (tight bound):} auto\_bypass holds \MemThreeAutoOneRes{}\,GiB (A100) and \MemGfourThreeAutoOneRes{}\,GiB (SM120). Folding updates into backward under $g_a=1$, mbs=1 (unclipped, uncompiled) drops reserved VRAM to \MemThreeSibOneRes{}\,GiB (A100, \MemThreeSibVsAdamwDropPct{} allocation drop vs.\ FP32 AdamW) and \MemGfourThreeSibOneRes{}\,GiB (SM120). Standard transient FP32 accumulation (legacy v2) requires \MemThreeVTwoOneRes{}\,GiB reserved.
  \item \textbf{6.74B on 24\,GB (verified full run):} Without offload, step-in-backward peaks at \MemGfourSevenSibFiveRes{}\,GiB full (\MemGfourSevenSibFiveSteady{}\,GiB steady alloc at seq=512; \MemGfourSevenSibTenSteady{}\,GiB steady at seq=1024). Adding CPUOffloadZipSR plus step-in-backward holds \textbf{\OffSevenAlloc{}\,GiB allocated / \OffSevenResThree{}\,GiB reserved from step 0 through steady state} (\OffSevenDevStateBytes{}\,B state on GPU, \OffSevenHostGb{}\,GB pinned host RAM, \OffSevenStepMs{}\,ms/step, \OffSevenTokS{}\,tok/s).
\end{itemize}

\subsection{Pretraining Convergence, Untied Head Ablation, and Downstream Parity}
\label{sec:exp-conv}

\begin{table}[t]
\centering
\caption{Pretraining convergence (all memory unified to \textbf{GiB}) and 4,000-step downstream parity. Panel (a) marks exact kernel version (legacy Triton v2) and architecture hyperparameters (GPT-2 \texttt{vocab=50{,}304}, \texttt{seq=1024}, $\beta=(0.85,0.95)$, wd=0.1; ModernLlama \texttt{vocab=50{,}304}, SwiGLU+RoPE+RMSNorm). Panel (b) reports deterministic FP32 math SDPA zero-shot scores at 4,000 steps (2.1B FineWeb-10B tokens); \textbf{ZipSR wins macro accuracy while showing higher LAMBADA perplexity than FP32 AdamW (\DownZipsrLambPpl{} vs.\ \DownBaseLambPpl{})}.}
\label{tab:conv-down}
\resizebox{\textwidth}{!}{%
\begin{tabular}{llrrrrrr}
\toprule
\multicolumn{8}{l}{\textbf{(a) Pretraining Convergence Across Architectures \& Hardware SKUs (Legacy Triton v2, Unified GiB)}} \\
\midrule
Model / SKU / Budget (lr, eff.\ bs) & Arm & B/p & Peak Alloc & Peak Res. & tok/s & Val Loss & $\Delta$ vs.\ AdamW \\
\midrule
\texttt{GPT2\_774M} / A100 / 1000s (6e-4, 32k) & FP32 AdamW (BF16 AMP) & \ConvSevenAdamwBpp{} & \ConvSevenAdamwAlloc{}\,GiB & \ConvSevenAdamwRes{}\,GiB & \ConvSevenAdamwTokS{} & \ConvSevenAdamwVal{} & 0.0000 \\
\texttt{GPT2\_774M} / A100 / 1000s (6e-4, 32k) & bnb 8-bit AdamW & \ConvSevenBnbBpp{} & \ConvSevenBnbAlloc{}\,GiB & \ConvSevenBnbRes{}\,GiB & \ConvSevenBnbTokS{} & \ConvSevenBnbVal{} & -- \\
\texttt{GPT2\_774M} / A100 / 1000s (6e-4, 32k) & \textbf{ZipSR v2 (caut2d)} & \textbf{\ConvSevenZipsrBpp{}} & \textbf{\ConvSevenZipsrAlloc{}\,GiB} & \textbf{\ConvSevenZipsrRes{}\,GiB} & \textbf{\ConvSevenZipsrTokS{}} & \textbf{\ConvSevenZipsrVal{}} & \textbf{\ConvSevenZipsrDeltaVsAdamw{}} \\
\midrule
\texttt{Llama\_1.42B} / A100 / 200s (3e-4, 32k) & FP32 AdamW (fused) & \ConvOneFiveAdamwBpp{} & \ConvOneFiveAdamwAlloc{}\,GiB & \ConvOneFiveAdamwRes{}\,GiB & \ConvOneFiveAdamwTokS{} & \ConvOneFiveAdamwVal{} & 0.0000 \\
\texttt{Llama\_1.42B} / A100 / 200s (3e-4, 32k) & bnb 8-bit AdamW & \ConvOneFiveBnbBpp{} & \ConvOneFiveBnbAlloc{}\,GiB & \ConvOneFiveBnbRes{}\,GiB & \ConvOneFiveBnbTokS{} & \ConvOneFiveBnbVal{} & -- \\
\texttt{Llama\_1.42B} / A100 / 200s (3e-4, 32k) & \textbf{ZipSR v2 (caut2d)} & \textbf{\ConvOneFiveZipsrBpp{}} & \textbf{\ConvOneFiveZipsrAlloc{}\,GiB} & \textbf{\ConvOneFiveZipsrRes{}\,GiB} & \textbf{\ConvOneFiveZipsrTokS{}} & \textbf{\ConvOneFiveZipsrVal{}} & \textbf{\ConvOneFiveZipsrDeltaVsAdamw{}} \\
\midrule
\texttt{Llama\_125M} / RX7800 / 300s (1.8e-3, 16k) & FP32 AdamW (fused) & \PartAAdamwBpp{} & \PartAAdamwVramGib{}\,GiB & -- & \PartAAdamwTokS{} & \PartAAdamwVal{} & +0.0000 \\
\texttt{Llama\_125M} / RX7800 / 300s (1.8e-3, 16k) & ZipSR (4b head, Caut off) & \PartAFourbitOffBpp{} & \PartAFourbitOffVramGib{}\,GiB & -- & \PartAFourbitOffTokS{} & \PartAFourbitOffVal{} & \PartAFourbitOffDelta{} \\
\texttt{Llama\_125M} / RX7800 / 300s (1.8e-3, 16k) & ZipSR (4b head, Caut on) & \PartAFourbitOnBpp{} & \PartAFourbitOnVramGib{}\,GiB & -- & \PartAFourbitOnTokS{} & \PartAFourbitOnVal{} & \PartAFourbitOnDelta{} \\
\texttt{Llama\_125M} / RX7800 / 300s (1.8e-3, 16k) & ZipSR (FP32 head, Caut off) & \PartAFpThreeTwoHeadBpp{} & \PartAFpThreeTwoHeadVramGib{}\,GiB & -- & \PartAFpThreeTwoHeadTokS{} & \PartAFpThreeTwoHeadVal{} & \PartAFpThreeTwoHeadDelta{} \\
\bottomrule
\end{tabular}%
}

\vspace{4pt}
\resizebox{\textwidth}{!}{%
\begin{tabular}{lrrrrrrrrr}
\toprule
\multicolumn{10}{l}{\textbf{(b) GPT2\_124M 4,000-Step (2.1B Tokens) Zero-Shot Downstream Parity \& USL Shape Check (RX 7800 XT)}} \\
\midrule
Arm & B/p & ARC-Easy & HellaSwag & LAMBADA & LAMB.\ PPL & PIQA & Macro Acc & Macro Prim & USL $|\Delta R_{\mathrm{fit}}|$ \\
\midrule
FP32 AdamW (fused) & \DownBaseBpp{} & \DownBaseArc{} & \DownBaseHella{} & \DownBaseLamb{} & \textbf{\DownBaseLambPpl{}} & \DownBasePiqa{} & \DownBaseMacroAcc{} & \DownBaseMacroPrim{} & 0.000 \\
bnb 8-bit AdamW & \DownBnbBpp{} & \DownBnbArc{} & \DownBnbHella{} & \DownBnbLamb{} & \DownBnbLambPpl{} & \DownBnbPiqa{} & \DownBnbMacroAcc{} & \DownBnbMacroPrim{} & \UslBnbVsBaseRfit{} \\
\textbf{ZipSR v2 (caut2d)} & \textbf{\DownZipsrBpp{}} & \textbf{\DownZipsrArc{}} & \textbf{\DownZipsrHella{}} & \textbf{\DownZipsrLamb{}} & \DownZipsrLambPpl{} & \textbf{\DownZipsrPiqa{}} & \textbf{\DownZipsrMacroAcc{}} & \textbf{\DownZipsrMacroPrim{}} & \textbf{\UslZipsrVsBaseRfit{}} \\
\bottomrule
\end{tabular}%
}
\end{table}

Table~\ref{tab:conv-down}(a) unifies all pretraining memory figures to GiB and marks legacy Triton v2 provenance explicitly. On A100 GPT-2 774M (1,000 steps), ZipSR v2 reaches \ConvSevenZipsrVal{} at \ConvSevenZipsrBpp{}\,B/p (\ConvSevenZipsrDeltaVsAdamw{} vs.\ FP32 AdamW \ConvSevenAdamwVal{}, \ConvSevenZipsrDeltaVsBnb{} vs.\ bnb 8-bit \ConvSevenBnbVal{}). On A100 ModernLlamaLM-1.42B (200 steps), ZipSR v2 hits \ConvOneFiveZipsrVal{} (\ConvOneFiveZipsrDeltaVsAdamw{} vs.\ AdamW \ConvOneFiveAdamwVal{}). On untied 125M ModernLlamaLM (RX 7800 XT, 300 steps), enabling Cautious on a 4-bit untied lm\_head worsens validation loss by \PartACautOnMinusOff{}\,nats (\PartAFourbitOnVal{} vs.\ \PartAFourbitOffVal{}), confirming our dot-segment exemption rule.

\paragraph{4,000-step downstream parity and honest LAMBADA disclosure.}
Table~\ref{tab:conv-down}(b) and Figure~\ref{fig:down-rlvr}(a) report deterministic FP32 math SDPA zero-shot accuracy at 4,000 steps (2.1B FineWeb-10B tokens). ZipSR reaches \DownZipsrMacroAcc{} macro accuracy at \DownZipsrBpp{}\,B/p (\DownZipsrVsBaseMacroAccPp\,pp vs.\ FP32 AdamW \DownBaseMacroAcc{}, \DownZipsrVsBnbMacroAccPp\,pp vs.\ bnb 8-bit \DownBnbMacroAcc{}). On the sub-metric where ZipSR trails FP32 AdamW, we report LAMBADA perplexity directly: ZipSR scores \DownZipsrLambPpl{} vs.\ \DownBaseLambPpl{} for FP32 AdamW (\DownZipsrVsBaseLambPplDelta{}), though still better than bnb 8-bit (\DownBnbLambPpl{}, \DownZipsrVsBnbLambPpl{}). USL trajectory shape matches baseline ($|\Delta R_{\mathrm{fit}}| = \UslZipsrVsBaseRfit{}$, cutoff-1500 extrapolation error \UslZipsrCutoffErrPct{}).

\subsection{Single-Seed Desktop RLVR Stability Check (Qwen2.5-1.5B)}
\label{sec:rlvr}

\begin{table}[t]
\centering
\caption{Single-seed full-parameter RLVR VRAM and stability validation using ZipSRAdamW (Emb32/LN32 + 2D BF16 SR, analytical \QwenOneFiveBTotBpp{}\,B/p persistent) on one 16\,GB AMD RX 7800 XT learner (ROCm 6.4, \texttt{Qwen/Qwen2.5-1.5B}, \texttt{dev\_500} = 400 GSM8K + 100 MATH, greedy decoding). Peak training reserved VRAM is \RlvrTrainPeakResGib{}\,GiB (\RlvrTrainPeakResGb{}\,GB) with \RlvrNonfinite{} nonfinite events. No optimizer-arm ablation is claimed here; a dual-seed rerun is underway.}
\label{tab:rlvr}
\small
\begin{tabular}{r r r r r}
\toprule
Learner Step & GSM8K ($n=400$) & MATH ($n=100$) & Overall ($n=500$) & Correct / 500 \\
\midrule
0 (Base) & \RlvrZeroGsm{} & \RlvrZeroMath{} & \RlvrZeroAll{} & \RlvrZeroCorrect{} \\
20 & \RlvrTwentyGsm{} & \RlvrTwentyMath{} & \RlvrTwentyAll{} & \RlvrTwentyCorrect{} \\
50 & \RlvrFiftyGsm{} & \RlvrFiftyMath{} & \RlvrFiftyAll{} & \RlvrFiftyCorrect{} \\
100 & \RlvrHundredGsm{} & \RlvrHundredMath{} & \RlvrHundredAll{} & \RlvrHundredCorrect{} \\
150 & \RlvrOneFiftyGsm{} & \RlvrOneFiftyMath{} & \RlvrOneFiftyAll{} & \RlvrOneFiftyCorrect{} \\
\textbf{200 (Final)} & \textbf{\RlvrTwoHundredGsm{}} & \textbf{\RlvrTwoHundredMath{}} & \textbf{\RlvrTwoHundredAll{}} & \textbf{\RlvrTwoHundredCorrect{}} \\
\midrule
$\Delta$ (Step $200 - 0$) & \RlvrDeltaGsmPp\,pp & \RlvrDeltaMathPp\,pp & \textbf{\RlvrDeltaAllPp\,pp} & +62 \\
\bottomrule
\end{tabular}
\end{table}

\begin{figure}[t]
  \centering
  \includegraphics[width=0.96\textwidth]{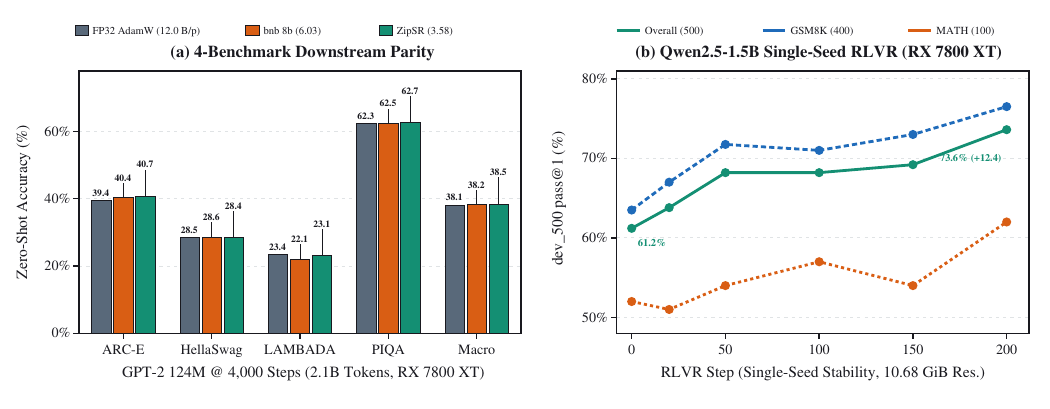}
  \caption{Downstream parity and single-seed desktop RLVR stability. (a)~4,000-step \texttt{GPT2\_124M} zero-shot accuracy across four benchmarks (RX 7800 XT, deterministic FP32 math SDPA). (b)~Single-seed \texttt{Qwen2.5-1.5B} RLVR trajectory on one 16\,GB AMD RX 7800 XT learner (\RlvrTrainPeakResGib{}\,GiB peak reserved VRAM, \RlvrNonfinite{} nonfinite events); no optimizer-arm ablation is claimed.}
  \label{fig:down-rlvr}
\end{figure}

Table~\ref{tab:rlvr} and Figure~\ref{fig:down-rlvr}(b) validate full-parameter RLVR stability on Qwen/Qwen2.5-1.5B \citep{qwen25_2024} (\QwenOneFiveBParams{} params, vocab=151,936; analytical Emb32/LN32 + 4b persistent footprint \QwenOneFiveBTotBpp{}\,B/p = \QwenOneFiveBWeightBpp{} wt + \QwenOneFiveBStateBpp{} state) on one 16\,GB RX 7800 XT learner. Over 200 steps, dev\_500 greedy pass@1 (400 GSM8K \citep{cobbe2021gsm8k} + 100 MATH \citep{hendrycks2021math}) moves from \RlvrZeroAll{} to \RlvrTwoHundredAll{} (\RlvrDeltaAllPp\,pp) within \RlvrTrainPeakResGib{}\,GiB peak reserved VRAM (\RlvrNonfinite{} nonfinite events, final max train-vs-infer KL \RlvrFinalKlMax{}). We frame this strictly as a single-seed VRAM and stability check with no optimizer-arm control; multi-seed RLVR replication is left to a dedicated follow-up study.

\section{Zero-Confounder SM120 $2\times 2$ Shootout}
\label{sec:p02v2}

\begin{figure}[t]
  \centering
  \includegraphics[width=0.98\textwidth]{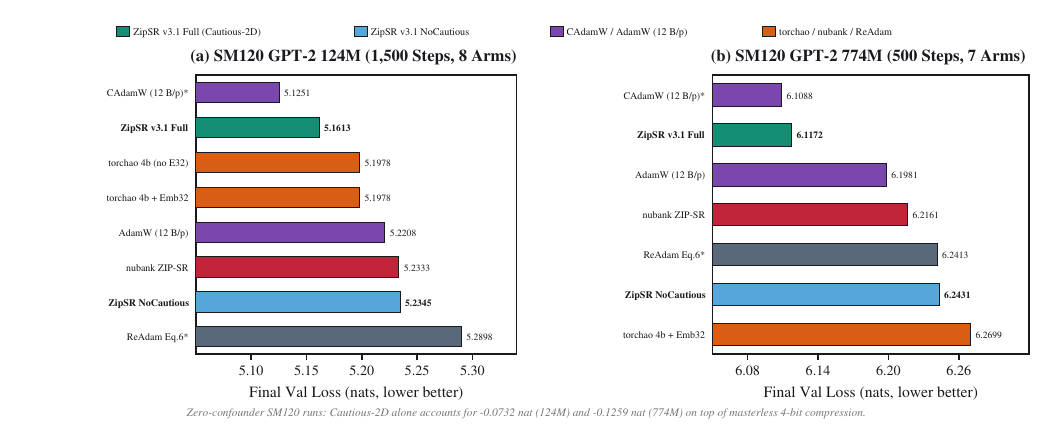}
  \caption{Zero-confounder SM120 $2\times 2$ ablation separating Cautious-2D from masterless 4-bit compression. (a)~124M (1,500 steps, 8 arms); (b)~774M (500 steps, 7 arms). Asterisks ($*$) denote unfused Python reference loops.}
  \label{fig:p02v2}
\end{figure}

To avoid conflating Cautious masking with 4-bit compression, Table~\ref{tab:p02-g4} and Figure~\ref{fig:p02v2} run a zero-confounder $2\times 2$ ablation on \HwGfourGpu{} (SM120) across 8 arms at 124M (1,500 steps) and 7 arms at 774M (500 steps). We include fixed ReAdam Eq.~6 reference code (verified $<10^{-6}$ vs.\ AdamW on selftest), physical \texttt{torchao} byte accounting (via \texttt{\_\_tensor\_flatten\_\_}), and official \texttt{nubank/adamw4bit} \citep{zipsr2026} (commit 2221636b, block\_size=128).

\begin{table}[t]
\centering
\caption{Zero-confounder RTX PRO 6000 Blackwell (SM120) $2\times 2$ shootout separating Cautious-2D from pure masterless 4-bit compression (FineWeb-10B, \texttt{vocab=50{,}304}, \texttt{seq=1024}, lr=6e-4, $\beta=(0.85,0.95)$, wd=0.1). Asterisks ($*$) mark unfused Python reference loops not comparable on kernel latency; all other arms including official \texttt{nubank/adamw4bit} (\texttt{2221636b}, \texttt{block\_size=128}) run on identical SM120 protocols.}
\label{tab:p02-g4}
\resizebox{\textwidth}{!}{%
\begin{tabular}{llrrrrrrr}
\toprule
Suite & Arm & Wt B/p & St B/p & Tot B/p & opt.step (ms) & Alloc/Res (GiB) & tok/s & Val Loss \\
\midrule
124M, 1500s & CAdamW (FP32 master, 2D Cautious) & 4.00 & 8.00 & 12.00 & 9.11* & 10.27/13.62 & 186{,}827 & 5.1251 \\
124M, 1500s & \textbf{ZipSRAdamW v3.1 Full (2D Cautious)} & \textbf{2.63} & \textbf{1.06} & \textbf{3.70} & \textbf{3.37} & \textbf{8.19/8.49} & \textbf{202{,}399} & \textbf{5.1613} \\
124M, 1500s & torchao 4-bit BF16 SR (no Emb32) & 2.00 & 1.06 & 3.06 & 19.53 & 8.46/9.33 & 210{,}286 & 5.1978 \\
124M, 1500s & torchao 4-bit BF16 SR + Emb32 & 2.63 & 1.06 & 3.70 & 18.83 & 8.19/8.59 & 177{,}281 & 5.1978 \\
124M, 1500s & AdamW (BF16 AMP, FP32 master) & 4.00 & 8.00 & 12.00 & 2.54 & 10.27/16.80 & 192{,}640 & 5.2208 \\
124M, 1500s & nubank ZIPSRAdamW4Bit (2221636b) & 4.00 & 1.00 & 5.00 & 43.77 & 9.49/13.00 & 154{,}870 & 5.2333 \\
124M, 1500s & ZipSRAdamW v3.1 NoCautious & 2.63 & 1.06 & 3.70 & 3.33 & 8.19/8.46 & 202{,}119 & 5.2345 \\
124M, 1500s & ReAdamW\_4bit Eq.~6 ref. & 4.00 & 0.51 & 4.51 & 38.49* & 9.72/13.16 & 159{,}762 & 5.2898 \\
\midrule
774M, 500s & CAdamW (FP32 master, 2D Cautious) & 4.00 & 8.00 & 12.00 & 43.49* & 15.17/19.82 & 36{,}218 & 6.1088 \\
774M, 500s & \textbf{ZipSRAdamW v3.1 Full (2D Cautious)} & \textbf{2.17} & \textbf{1.06} & \textbf{3.23} & \textbf{13.11} & \textbf{6.14/6.67} & \textbf{41{,}303} & \textbf{6.1172} \\
774M, 500s & AdamW (BF16 AMP, FP32 master) & 4.00 & 8.00 & 12.00 & 15.14 & 15.09/20.45 & 37{,}433 & 6.1981 \\
774M, 500s & nubank ZIPSRAdamW4Bit (2221636b) & 4.00 & 1.00 & 5.00 & 209.06 & 11.26/13.27 & 30{,}655 & 6.2161 \\
774M, 500s & ReAdamW\_4bit Eq.~6 ref. & 4.00 & 0.51 & 4.51 & 176.63* & 13.28/15.22 & 31{,}591 & 6.2413 \\
774M, 500s & ZipSRAdamW v3.1 NoCautious & 2.17 & 1.06 & 3.23 & 13.06 & 6.15/6.88 & 41{,}290 & 6.2431 \\
774M, 500s & torchao 4-bit BF16 SR + Emb32 & 2.17 & 1.06 & 3.23 & 54.55 & 6.14/7.28 & 38{,}115 & 6.2699 \\
\bottomrule
\end{tabular}%
}
\end{table}

The $2\times 2$ split cleanly separates both effects:
\begin{itemize}
  \item \textbf{Cautious-2D contribution.} Turning on 2D-only Cautious drops validation loss by \PzeroTwoOneTwoFourCautGain{}\,nats at 124M (\PzeroTwoOneTwoFourZipsrVal{} vs.\ 5.2345) and \PzeroTwoSevenSevenFourCautGain{}\,nats at 774M (\PzeroTwoSevenSevenFourZipsrVal{} vs.\ 6.2431). This mirrors the 12\,B/p FP32 master shift (\PzeroTwoOneTwoFourCadamwGain{}\,nat at 124M, \PzeroTwoSevenSevenFourCadamwGain{}\,nat at 774M). ZipSR Full finishes just \PzeroTwoSevenSevenFourGapCadamw{}\,nats from 12\,B/p CAdamW at 774M while cutting reserved VRAM from 19.82\,GiB to 6.67\,GiB.
  \item \textbf{Pure masterless 4-bit comparison (no Cautious).} At 774M, ZipSR NoCautious (6.2431) outperforms torchao+Emb32 (6.2699) and essentially ties fixed ReAdam Eq.~6 (\PzeroTwoSevenSevenFourReadamVal{}) at lower persistent memory (3.23 vs.\ 4.51\,B/p). At 124M, ZipSR NoCautious (5.2345) ties official nubank ZIP-SR (\PzeroTwoOneTwoFourNubVal{}) and beats ReAdam Eq.~6 (\PzeroTwoOneTwoFourReadamVal{}) while deleting the FP32 master copy (3.70 vs.\ 5.00/4.51\,B/p).
  \item \textbf{Kernel speed.} ZipSR v3.1 runs \PzeroTwoOneTwoFourAoVsZipsrX$\times$ faster than torchao and \PzeroTwoOneTwoFourNubVsZipsrX$\times$ faster than nubank at 124M (\PzeroTwoOneTwoFourZipsrOptMs{}\,ms vs.\ 19.53/\PzeroTwoOneTwoFourNubMs{}\,ms), and \PzeroTwoSevenSevenFourAoVsZipsrX$\times$ faster than torchao+Emb32 and \PzeroTwoSevenSevenFourNubVsZipsrX$\times$ faster than nubank at 774M (\PzeroTwoSevenSevenFourZipsrOptMs{}\,ms vs.\ 54.55/\PzeroTwoSevenSevenFourNubMs{}\,ms).
\end{itemize}

\section{Post-v0.1.0 Extensions (v0.1.1--v0.2.7): ROCm Wave32 Fix, torchao Head-to-Head, HostPolyakEMA, and Three-Domain Benchmarks}
\label{sec:v2ext}

Since the initial \texttt{v0.1.0} snapshot (v1 of this paper), we released \texttt{v0.1.1}--\texttt{v0.2.7} (\url{https://github.com/a2o-labs/zipsr-adamw}, Apache-2.0) closing the \texttt{gfx1101} Wave32 spill regression (note that Wave64 applies exclusively to AMD CDNA \texttt{gfx942}/\texttt{gfx90a}, not RDNA3 \texttt{gfx1101}), adding \texttt{HostPolyakEMA} (0\,B GPU VRAM), running a controlled 3-seed head-to-head comparison against \texttt{torchao.optim.AdamW4bit}, and validating real models across RLVR, full-parameter LLM SFT, diffusion/flow matching, and robotics control.

\subsection{ROCm Wave32 Spill Fix and HostPolyakEMA Tail Perplexity}
In \texttt{v0.1.1+} through \texttt{v0.2.7}, splitting HIP launch parameters (\texttt{num\_warps=1}, \texttt{num\_stages=1}, \texttt{waves\_per\_eu=2}, \texttt{blocks\_per\_program\_mt=4}) and hoisting 64-bit block bases into scalar SGPRs eliminated all VGPR and SGPR spills on AMD RX 7800 XT (ROCm 6.4, \texttt{gfx1101}, Wave32, Triton 3.5.1): Table~\ref{tab:v2-rocm-fix} summarizes the before/after timings.

\begin{table}[t]
  \centering
  \caption{RX 7800 XT (ROCm 6.4, \texttt{gfx1101}, Wave32) \texttt{opt.step()} median latency before and after the \texttt{v0.1.1+} Wave32 spill fix. Zero VGPR/SGPR spills remain in \texttt{v0.1.1+}--\texttt{v0.2.9}.}
  \label{tab:v2-rocm-fix}
  \begin{tabular}{lrrrrr}
    \toprule
    Model & AdamW Fused (ms) & v0.1.0 (ms) & v0.1.1+ (ms) & Speedup vs.\ Fused & Live Alloc (GiB) \\
    \midrule
    GPT-2 124M equiv (124.4M) & 9.05 & 11.73 & \textbf{3.59} & \textbf{2.52$\times$} & 0.75 vs.\ 1.86 \\
    ModernLlama 125M equiv (134.1M) & 9.36 & 11.52 & \textbf{3.89} & \textbf{2.41$\times$} & 0.74 vs.\ 2.00 \\
    \bottomrule
  \end{tabular}
\end{table}

On the 4,000-step GPT-2 124M RX 7800 XT checkpoint (2.1B FineWeb-10B tokens), adding \texttt{HostPolyakEMA} (an asynchronous FP32 Polyak/EMA shadow held strictly in pinned host RAM, 0.00\,GiB GPU VRAM delta) over the cosine tail reduces LAMBADA perplexity from \textbf{120.53 to 115.15 ($-$5.38)}, moves FineWeb validation loss from 3.5163 to 3.5073, and achieves \textbf{1204/5153 exact match} (vs.\ FP32 AdamW 1205/5153, 109.22 PPL) with 4-benchmark macro zero-shot accuracy \textbf{38.50\%} (vs.\ FP32 38.13\%).

\subsection{Head-to-Head vs.\ torchao.optim.AdamW4bit (A100 3-Seed + v0.2.7 Diagnostics)}
Table~\ref{tab:v2-torchao} reports a 5-arm controlled comparison on A100-SXM4-80GB (GPT-2 124M, FineWeb-10B, 1,000 steps $\times$ 65,536 tokens, 3 seeds; \texttt{torch 2.14.1+cu130}, \texttt{torchao 0.10.0}, \texttt{zipsr-adamw 0.2.5}). Arm C byte-matches ZipSR at 3.6991\,B/p (BF16 2D trunk, FP32 embedding with 4-bit state, FP32 state on small norms).

\begin{table}[t]
  \centering
  \caption{Controlled 5-arm 3-seed convergence and in-loop \texttt{opt.step()} median latency on A100-SXM4-80GB (GPT-2 124M, 1,000 steps). All 15 runs completed with 0 nonfinite steps.}
  \label{tab:v2-torchao}
  \begin{tabular}{lrrrr}
    \toprule
    Arm & Persistent B/p & Final Val Loss (mean $\pm$ sd) & In-Loop \texttt{opt.step()} (ms) & Peak Alloc (GiB) \\
    \midrule
    A \texttt{AdamW(fused)} & 12.0000 & 5.1758 $\pm$ 0.0089 & 2.09 & 8.61 \\
    B \texttt{torchao} 4-bit raw & 3.0635 & 5.1465 $\pm$ 0.0110 & 6.98 & 7.04 \\
    C \texttt{torchao} 4-bit matched & 3.6991 & 5.1455 $\pm$ 0.0054 & 6.67 & 7.34 \\
    D1 ZipSR no-cautious & 3.6991 & 5.1772 $\pm$ 0.0163 & \textbf{2.98} & 7.64 \\
    D2 ZipSR default (cautious) & 3.6991 & \textbf{5.0831 $\pm$ 0.0025} & 3.05 & 7.64 \\
    \bottomrule
  \end{tabular}
\end{table}

Like-for-like (D1 vs.\ C at 3.6991\,B/p), ZipSR is \textbf{2.24$\times$ faster inside the training loop}. We treat 2.24$\times$ as the conservative headline rather than the 17.8$\times$ isolated microbench ratio (67.73 vs.\ 3.80\,ms): \texttt{torchao/optim/adam.py} invokes per-parameter \texttt{torch.compile} inside the parameter loop, making isolated microbenches CPU-dispatch-bound (on RX 7800 XT, 24.26\,ms CPU submit vs.\ 24.26\,ms GPU event), whereas real training overlaps Dynamo guard checks with backward. Quality-wise, D1 ends \textbf{+0.032\,nats behind C} while closely tracking FP32 AdamW (5.1772 vs.\ 5.1758, $\Delta=+0.0014$). A CPU quantizer ablation (2,048$\times$128, 2\% 15$\times$ outlier gradients) shows \texttt{torchao}'s unsigned linear $[0.0625..1.0]$ second-moment codebook omits zero (\texttt{v\_rel\_rmse}=0.630 vs.\ ZipSR 0.049), flooring $v \ge 0.0625\,\mathrm{amax}$ and damping small-element steps in outlier blocks to 0.208$\times$ (\texttt{update\_norm\_ratio}=0.415$\times$). Default cautious masking (D2) finishes \textbf{$-$0.062\,nats below C} and $-$0.093\,nats below FP32 with the lowest seed variance.

Finally, \texttt{v0.2.7} resolves the +0.6--3.3\,GiB peak allocation gap previously observed at 1.5B/3.5B: the multi-tensor bucket builder (\texttt{build\_or\_get\_mt\_bucket}) retained dead gradient references inside \texttt{\_mt\_cache} after \texttt{zero\_grad(set\_to\_none=True)}. Clearing \texttt{entry["g"] = None} after launch frees 169 stale references (2.42\,GiB) on RX 7800 XT at 1.5B, reducing peak allocation from \textbf{11.78 to 9.60\,GiB ($-$2.18\,GiB)} and post-\texttt{zero\_grad} allocation from \textbf{9.11 to 6.69\,GiB} (verified on RX 7800 XT ROCm). Separately, a hard kill-gate on synthetic GRPO (\texttt{GPT-2 124M}) falsified our hypothesis that \texttt{bf16\_int8\_kahan} would be $\ge 3\times$ sparser per step than pure SR (1.640\% vs.\ 1.771\% at $\text{lr}=10^{-6}$, 6.605\% vs.\ 6.580\% at $\text{lr}=5\times10^{-6}$); ZipSR's async-RL advantage therefore rests on trainer-island VRAM shrink (3.0625--4.0625\,B/p vs.\ 16\,B/p, modeled in \texttt{zipsr-calc rl-fleet}) rather than per-step delta sparsity.

\subsection{Three-Domain Real-Model Results (RLVR, LLM SFT, Diffusion, Robotics)}
Table~\ref{tab:v2-domains} summarizes real-model runs added in \texttt{v0.2.2}--\texttt{v0.2.6} across four modalities (all logs published under Apache-2.0):
\begin{itemize}
  \item \textbf{RLVR (Gemma-4-E2B-it GRPO, SM120, 2 seeds):} Using \texttt{preset="rlvr"} (\texttt{row\_v\_int8\_m} 1.032\,B/p vocab state + \texttt{bf16\_int8\_kahan}), ZipSR ties FP32 AdamW across two seeds (\textbf{85.5\% vs.\ 85.5\%}; seed 43: 86.0\% vs.\ 82.0\%) with \textbf{5.52$\times$ smaller optimizer state} (6.25 vs.\ 34.49\,GiB) and 1.86--1.90$\times$ faster \texttt{opt.step()}.
  \item \textbf{LLM SFT + small-delta export (Qwen3.5-4B, SM120):} Full-parameter ZipSR cuts peak allocation from 73.47 to \textbf{34.68\,GiB} (497.3 vs.\ 532.7\,ms LoRA $r=16$) and exports a \textbf{58.2\,MB} PEFT LoRA ($r=16$). Adding zero-VRAM \texttt{HostAnchorW0} + WiSE-FT ($\alpha=0.7$, 38.02\,GiB) reduces forgetting delta NLL from +0.959 (LoRA $r=16$) to \textbf{+0.550} (fair FP32+Anchor+WiSE-FT control: 0.1639 target / +0.491 forget at 73.47\,GiB, 585.9\,ms).
  \item \textbf{Diffusion / Flow Matching (FLUX.1-schnell 11.89B, \texttt{imagenette2-320}, SM120):} Both \texttt{fp32\_adamw\_gpu\_ema} and \texttt{bnb\_8bit\_adamw\_gpu\_ema} OOM on 96\,GB. ZipSR + 0\,B GPU \texttt{HostPolyakEMA} fits in \textbf{81.93\,GiB} with the best val flow MSE (\textbf{0.46927} vs.\ 0.47498 diffusers LoRA $r=64$ and 0.47941 bnb8 no-EMA) and exports a \textbf{356.8\,MB} diffusers/ComfyUI LoRA (2.00$\times$ smaller than native 713.4\,MB).
  \item \textbf{Robotics VLA (LeRobot DiffusionPolicy 76.07M, 94.6\% Conv1d, \texttt{lerobot/pusht}, RX 7800 XT ROCm 6.4):} Optimizer state shrinks \textbf{3.79$\times$} (580.34 to 153.12\,MiB at $\text{lr}=10^{-4}$; 153.86\,MiB at $\text{lr}=2.5\times10^{-5}$). At $\text{lr}=10^{-4}$ (50 rollouts/arm), \texttt{zipsr\_bf16\_int8\_kahan} reaches \textbf{110.19} sum reward (vs.\ FP32 107.97, BF16 RTN 20.24). At $\text{lr}=2.5\times10^{-5}$, Kahan reaches \textbf{18.19} vs.\ FP32 16.49, \texttt{sr\_noeco} 14.99, and BF16 RTN 8.64. \emph{Honest caveat:} BF16 arms run at $\sim$252\,ms/step vs.\ FP32 $\sim$129\,ms/step ($\sim$1.95$\times$) due to ROCm \texttt{gfx1101} BF16 Conv1d overhead.
\end{itemize}

\begin{table}[t]
  \centering
  \caption{Selected three-domain real-model benchmarks (\texttt{v0.2.2}--\texttt{v0.2.6}) on SM120 (96\,GB) and RX 7800 XT (16\,GB, ROCm 6.4).}
  \label{tab:v2-domains}
  \begin{tabular}{llrrr}
    \toprule
    Workload (GPU) & Arm & Peak Alloc & Primary Metric & Export / State Note \\
    \midrule
    Qwen3.5-4B SFT (SM120) & \texttt{fp32\_adamw\_full} & 73.47\,GiB & 0.1999 NLL (+1.655 fgt) & 31.34\,GiB opt \\
    Qwen3.5-4B SFT (SM120) & \texttt{lora\_r16} & 10.81\,GiB & 0.1754 NLL (+0.959 fgt) & 532.7\,ms/step \\
    Qwen3.5-4B SFT (SM120) & \texttt{zipsr\_full} & \textbf{34.68\,GiB} & 0.2089 NLL (+1.183 fgt) & \textbf{497.3\,ms} · 58.2\,MB LoRA \\
    Qwen3.5-4B SFT (SM120) & ZipSR+Anchor+WiSE-FT & 38.02\,GiB & \textbf{0.1681 NLL (+0.550 fgt)} & 1.93$\times$ lower vs.\ FP32+Anc \\
    \midrule
    FLUX.1-schnell 11.89B (SM120) & FP32+EMA / bnb8+EMA & OOM (96\,GB) & --- & --- \\
    FLUX.1-schnell 11.89B (SM120) & \texttt{diffusers\_lora\_r64} & 28.04\,GiB & 0.47498 val MSE & 713.4\,MB native \\
    FLUX.1-schnell 11.89B (SM120) & \texttt{zipsr\_diffusion\_flow} & 81.93\,GiB & \textbf{0.46927 val MSE} & \textbf{356.8\,MB} LoRA \\
    \midrule
    PushT 76M $\text{lr}=10^{-4}$ (ROCm) & \texttt{fp32\_adamw} / \texttt{bf16\_rtn} & 2.28 / 1.78\,GiB & 107.97 / 20.24 reward & 580.3 / 290.2\,MiB opt \\
    PushT 76M $\text{lr}=10^{-4}$ (ROCm) & \texttt{zipsr\_bf16\_int8\_kahan} & 1.80\,GiB & \textbf{110.19 reward} & \textbf{153.1\,MiB} opt ($\sim$1.95$\times$ step) \\
    \bottomrule
  \end{tabular}
\end{table}

\section{Version 3 Cross-Silicon Expansion: Qwen3.5 WSD, MI300X, Apple M4, and Near-SRAM RTL}
\label{sec:v3ext}

Version~3 consolidates three released PyPI packages under Apache-2.0: \texttt{zipsr-adamw v0.2.9} (CUDA/ROCm, \url{https://pypi.org/project/zipsr-adamw/0.2.9/}), \texttt{zipsr-mlx v0.1.3} (Apple Silicon Metal~v3.1, \url{https://pypi.org/project/zipsr-mlx/0.1.3/}), and \texttt{zipsr-silicon v0.1.0} (0-DSP near-SRAM RTL hard-IP, \url{https://pypi.org/project/zipsr-silicon/0.1.0/}). We also document honest negative evidence on unfused XLA CPU compilation and hardware Amdahl boundaries.

\subsection{Qwen3.5-0.8B-Base WSD Parity and 4B-Base Preflight (A100-SXM4-80GB)}
Table~\ref{tab:v3-qwen35} summarizes 400-step WSD pretraining on \texttt{Qwen3.5-0.8B-Base} (A100-SXM4-80GB, \texttt{seq\_len}=2048, \texttt{mbs}=8, \texttt{ga}=32, 209.7M tokens, \texttt{1-sqrt} decay to 0.0, 0 non-finite steps). All 10/10 ZipSR endpoints match or beat \texttt{P2A-FP32} on both LAMBADA and WikiText-103. Switching \texttt{bf16\_sr\_noeco} $\to$ \texttt{bf16\_int8\_kahan} at step~320 (\texttt{P2A-C2\_C3}) zero-initializes 186 tensors and activates 444,618,372 non-zero \texttt{kahan\_i8} elements by step~322 with zero non-finite events. At \texttt{Qwen3.5-4B-Base} preflight (\texttt{grad\_ckpt}=True), FP32 AdamW OOMs at (\texttt{2048, mbs=4}) (77.041\,GiB) and exceeds a 76.5\,GiB cap at (\texttt{mbs=2}) (77.920\,GiB, 168,775.39\,ms/step), whereas ZipSR \texttt{bf16\_sr\_noeco} runs (\texttt{mbs=4}) at 50.947\,GiB reserved (\textbf{$-$26.973\,GiB}, 139,162.88\,ms/step, \textbf{+21.28\%} throughput).

\begin{table}[t]
  \centering
  \caption{\texttt{Qwen3.5-0.8B-Base} 400-step WSD parity on A100-SXM4-80GB (0 non-finite steps across all arms).}
  \label{tab:v3-qwen35}
  \begin{tabular}{lrrrrr}
    \toprule
    Arm / Endpoint & FineWeb-Edu Val ($\Delta$) & LAMBADA PPL ($\Delta$ / Rel) & Hits / 5153 & WT-103 PPL ($\Delta$) & Peak A/R (GiB) \\
    \midrule
    \texttt{P2A-FP32} (raw) & 2.621584 (0.000000) & 12.9684 (0.0000 / 0.00\%) & 2527 & 14.4620 (0.0000) & 71.5522 / 73.6934 \\
    \texttt{P2A-C1} (\texttt{swa\_full\_fp32}) & 2.622696 (+0.001112) & \textbf{12.5715} ($-$0.3969 / $-$3.06\%) & \textbf{2572} & 14.3287 ($-$0.1333) & \textbf{66.4816 / 73.0430} \\
    \texttt{P2A-C1} (raw, \texttt{sr\_noeco}) & 2.621983 (+0.000399) & 12.6883 ($-$0.2801 / $-$2.16\%) & 2559 & \textbf{14.3221} ($-$0.1399) & 66.4816 / 73.0430 \\
    \texttt{P2A-C2\_C3} (raw, \texttt{kahan}) & \textbf{2.621818} (+0.000234) & 12.7177 ($-$0.2507 / $-$1.93\%) & 2553 & 14.3269 ($-$0.1351) & 66.9454 / 73.2051 \\
    \bottomrule
  \end{tabular}
\end{table}

\subsection{Dual Tesla T4 (SM75) Fine-Tuning Delta Spectrum and Kahan Causal Ablation}
On dual NVIDIA Tesla T4 GPUs (SM75, NCCL), \texttt{Qwen2.5-0.5B} GSM8K fine-tuning (200 steps) reduces peak allocation by $-$32.21\% (6.4087 vs.\ 9.4539\,GiB), while full-parameter \texttt{Qwen2.5-1.5B} (1.54B) completes 150 steps on a single T4 (14.0216 / 14.1973\,GiB, 0 non-finite) where FP32 AdamW OOMs at \texttt{opt\_step} (13.8527 / 14.4199\,GiB). On \texttt{gpt2-medium} (355M) $\times$ GSM8K, pure \texttt{bf16\_sr\_noeco} cuts allocated VRAM by $-$60.45\% but inflates update \texttt{stable\_rank\_mean} to 26.0622 (4.15$\times$ FP32's 6.2735); enabling \texttt{bf16\_int8\_kahan} (+0.2840\,GiB, still $-$56.16\% vs.\ FP32) reduces \texttt{stable\_rank\_mean} to \textbf{7.6811}, eliminating \textbf{92.89\%} of excess stable rank ($r=16$ $\rho_{r,\text{global}}$ improves from 0.134406 to 0.424354). Multi-rank 12L HSDP (300 steps) and 8L OLMoE (200 steps, 0 spills) pass bit-exact $2\to 2$ and $2\to 1$ DCP reloads.

\subsection{AMD Instinct MI300X (gfx942, Wave64) and Unfused XLA CPU Negative Evidence}
On AMD Instinct MI300X (CDNA3 \texttt{gfx942}, \textbf{Wave64}, 191.688\,GiB HBM3, ROCm 10.2, PyTorch 2.15, Triton 3.9), our 3$\times$3 HBM3 launch sweep (1.07B synthetic) selects \texttt{num\_warps=1, blocks\_per\_program=4}, accelerating pure \texttt{opt.step()} over default \texttt{num\_warps=2} from 17.3548 to \textbf{12.1439\,ms} (1.43$\times$, SR) and from 19.0257 to \textbf{13.0273\,ms} (1.46$\times$, Kahan) with 0 live spills. Single-card synthetic scaling fits 4B (20.951\,GiB SR / 25.062\,GiB Kahan vs.\ 65.206\,GiB FP32), 14B (68.297\,GiB SR / 81.981\,GiB Kahan vs.\ FP32 OOM), and 32B Kahan \texttt{sib\_chunked} (\textbf{126.508\,GiB}). We honestly report three CDNA3 gaps: at 124M, ZipSR runs 3.311 vs.\ 1.4669\,ms fused AdamW (0.443$\times$); raw \texttt{amdgcn} assembly of \texttt{EPILOGUE=4} variants shows 8--10 SGPR spills despite Triton reporting 0; and 32B \texttt{bf16\_sr\_noeco} errored (\texttt{hipErrorInvalidValue}) while Kahan succeeded.

Separately, \texttt{jax 0.11.1} CPU XLA \texttt{memory\_analysis()} establishes a negative proof against unfused XLA execution: although \texttt{zipsr\_xla\_jit} shrinks input \texttt{argument\_bytes} by 2.77$\times$ vs.\ \texttt{optax.adamw} (0.63 vs.\ 1.73\,GB at 124M; 1.80 vs.\ 4.99\,GB at 355M), \texttt{temp\_bytes} balloons to 1.30\,GB / 3.75\,GB, raising \texttt{total\_hbm\_bytes} by \textbf{+11.38\%} (1.93 vs.\ 1.73\,GB; 5.56 vs.\ 4.99\,GB) and slowing runtime by \textbf{8.33$\times$--8.35$\times$} (1201.98 vs.\ 144.29\,ms; 3544.94 vs.\ 424.69\,ms). The same CPU XLA run also reproduces DAZ/FTZ subnormal corruption (\texttt{e8m0\_got=127} instead of 0), motivating fused Pallas/Triton kernels.

\subsection{Apple Silicon M4 (\texttt{zipsr-mlx v0.1.3}, Metal v3.1)}
Table~\ref{tab:v3-mlx} updates Apple Silicon M4 results from \texttt{v0.1.0} to the released \texttt{zipsr-mlx v0.1.3} (Apple M4 16.0\,GiB, macOS 15.3.2, \texttt{mlx v0.29.3}, \texttt{wired\_limit\_modified=false}, 12/12 Metal tests passing). Combining \texttt{eval\_chunk\_size=8}, \texttt{consume\_grads=True}, and giant-island \texttt{shapeless=False} fusion reduces \texttt{Qwen2.5-1.5B} peak memory from 13.5721\,GiB (\texttt{v0.1.2}) to \textbf{10.2620\,GiB} (\textbf{$-$3.3101\,GiB / $-$24.4\%}, inside the 10.67\,GiB recommended working set) at \textbf{6.7844\,GiB} active and 0.8694\,GiB cache. Median step time drops to \textbf{1055.1\,ms} (1055.062\,ms \texttt{nocautious}, 2.31$\times$ vs.\ \texttt{v0.1.2} / 4.06$\times$ vs.\ \texttt{v0.1.1}) and \textbf{1094.2\,ms} (1094.216\,ms \texttt{cautious}, 2.19$\times$ vs.\ \texttt{v0.1.2} / 3.70$\times$ vs.\ \texttt{v0.1.1}), outperforming \texttt{stock\_adamw\_bf16\_rtn} (11.921\,GiB peak, 1404.4\,ms/step) with 0 NaN/Inf. At \texttt{seq\_len=512} with gradient checkpointing (10-step smoke), peak memory remains 10.4009\,GiB (2771.5\,ms/step, loss 1.665046 $\to$ 0.072273, 0 NaN/Inf).

\begin{table}[t]
  \centering
  \caption{Apple M4 (16.0\,GiB, \texttt{mlx v0.29.3}) \texttt{Qwen2.5-1.5B} progression through released \texttt{zipsr-mlx v0.1.3}. Projected \texttt{mlx >= v0.30.1} donation gains are listed separately from measured \texttt{v0.29.3} figures.}
  \label{tab:v3-mlx}
  \begin{tabular}{lrrrr}
    \toprule
    Configuration (16.0\,GiB M4) & Active (GiB) & Peak (GiB) & Median Step (ms) & Notes \\
    \midrule
    \texttt{stock\_adamw\_bf16\_rtn} & 8.626 & 11.921 & 1404.4 & Baseline (no master) \\
    \texttt{zipsr-mlx v0.1.2} (\texttt{mlx v0.29.3}) & 6.7844 & 13.5721 & 2438.2 / 2399.5 & \texttt{nocautious} / \texttt{cautious} \\
    \textbf{\texttt{zipsr-mlx v0.1.3}} (\texttt{nocautious}, \texttt{mlx v0.29.3}) & \textbf{6.7844} & \textbf{10.2620} & \textbf{1055.1} & $-$3.3101\,GiB vs.\ \texttt{v0.1.2} \\
    \textbf{\texttt{zipsr-mlx v0.1.3}} (\texttt{cautious}, \texttt{mlx v0.29.3}) & \textbf{6.7844} & \textbf{10.2620} & \textbf{1094.2} & 0 NaN/Inf, 0-ULP 4-arm \\
    \texttt{zipsr-mlx v0.1.3} (\texttt{seq=512}, \texttt{grad\_ckpt}) & 6.7844 & 10.4009 & 2771.5 & 1.665046 $\to$ 0.072273 \\
    \bottomrule
  \end{tabular}
\end{table}

\paragraph{Strict separation of upstream \texttt{mlx} donation fix and 24\,GB+ boundary.}
Direct inspection of upstream \texttt{ml-explore/mlx} \texttt{compiled.cpp} confirms an inverted donation guard (\texttt{in.is\_donatable() \&\& is\_constant(i)}) in \texttt{v0.29.3}--\texttt{v0.30.0}, fixed in \texttt{v0.30.1} (\texttt{!is\_constant(i)}). Upgrading to \texttt{mlx >= v0.30.1} (Python $\ge$ 3.10) is projected to unlock an \emph{additional} $-$2.608 to $-$3.043\,GiB buffer-donation saving beyond the measured \texttt{v0.29.3} result of 10.2620\,GiB; we report the measured and projected figures strictly separately. On 24\,GB+ Macs without memory swapping, single-graph \texttt{mx.compile} stock AdamW can still execute faster until a custom C++ MLX primitive replaces per-chunk dispatch. Section~\ref{sec:v4-mlx} reports released \texttt{zipsr-mlx v0.2.3}, which ships the \texttt{mlx >= v0.30.1} donation fix and C++26 zero-CoW primitives.

\subsection{\texttt{zipsr-silicon v0.1.0}: 0-DSP Near-SRAM RTL Hard-IP and Roofline Boundary}
Cycle-accurate roofline modeling across 180 grid points explicitly rejects datacenter HBM-replacement pretraining: at $T_{\text{tok}} \ge 262{,}144$ and $d_{\text{model}} \ge 2048$, mixed-precision AdamW accounts for $\le$0.302\% of total step time (Amdahl ceiling $\le$1.003$\times$). We therefore anchor \texttt{zipsr-silicon v0.1.0} strictly as an \textbf{LPDDR5X / small-batch RLVR near-SRAM optimizer hard-IP}, where optimizer share reaches \textbf{33.369\%--71.942\%} ($T_{\text{tok}} \le 2{,}048$), yielding up to \textbf{3.4475$\times$} end-to-end speedup and \textbf{5.2245$\times$} SRAM parameter multiplier (392-bit / 49\,B per 16 parameters = 3.0625\,B/p vs.\ 16.0\,B/p). Its 16$\times$16 (256-bank) XOR checkerboard 1R1W SRAM clears 16,384 \texttt{Verilator 5.048} cycles with 0 conflicts and 0 mismatches (negative controls trip 256/256 unskewed and 64/64 same-address hazards). \texttt{Yosys 0.62} verifies \textbf{0 DSP / 0 \texttt{\$mul/\$div/\$mod}} across all 9 RTL modules (\texttt{nearsram\_zipsr\_hardip\_top}: 2,973 LUT / 1,262 FF / 0 DSP Xilinx; 2,259 LUT4 / 1,173 FF / 0 DSP ECP5). Standard-cell PnR (area in $\text{mm}^2$, power in mW, sign-off $F_{\max}$) requires an external PDK and is not claimed here.

\paragraph{Cross-reference to companion papers.}
Two separate companion manuscripts extend this family without duplicating their main experimental tables here: Paper~2 develops colocated RLVR weight synchronization, the monotonic \texttt{ZDR2} wire protocol, and reversible weight-DAG rollback; Paper~3 addresses orthogonalized matrix optimizers (\texttt{ZipSR-Muon} and \texttt{Decoupled ZipSR-Dion}) under $\le$3.012\,B/2D-p across CUDA, ROCm, and Apple Metal~v3.1.

\section{Version 4 Production Release (\texorpdfstring{\texttt{v0.3.0--v0.3.2}}{v0.3.0-v0.3.2}): Zero-Offload 32B ZeRO-3, Cross-Gen Bit-Exactness, RL/Engram Bridges, \texorpdfstring{$\mu$P}{muP} Transfer, Intel PVC, \texorpdfstring{\texttt{sm\_120}}{sm\_120} Closures, MLX \texorpdfstring{\texttt{v0.2.3}}{v0.2.3}, and External Replications}
\label{sec:v4ext}

Version~4 advances the Apache-2.0 cross-silicon family from \texttt{zipsr-adamw v0.3.0} (commit \texttt{abe46ab44790}, 164 Python modules under \texttt{src/zipsr\_adamw/}, single core dependency \texttt{torch>=2.4}, 572 CPU tests, 12/12 Z3 formal checks, 3/3 TLA+ refinement checks, and 4/4 golden checkpoints) through \texttt{v0.3.2} (commit \texttt{789e1f29a983}, 174 Python modules under \texttt{src/zipsr\_adamw/}, \texttt{core\_non\_kernels\_loc = 7,492}, \texttt{core\_total\_loc = 15,578}, 827 passed / 2 skipped CPU tests, \texttt{mypy 2.5.0} 0/175 files, 13/13 formal checks, 3/3 TLA+ checks, \texttt{PUBLIC\_ABI\_DIFF = 0}), alongside \texttt{zipsr-mlx v0.2.3} (commit \texttt{d925a787736b}, 18/18 release assets including \texttt{macosx\_15\_0\_arm64} C++26 zero-CoW wheels; 5 \texttt{cp310}/\texttt{cp313} wheels built on GitHub Actions \texttt{macos-15} and 6 \texttt{cp311}/\texttt{cp312} wheels built offline on local M4 without OIDC SLSA attestations, while all 6 core assets carry full SLSA \texttt{.intoto.jsonl}/\texttt{.sigstore.json} and CycloneDX SBOM; 127/127 CPU and 43/43 M4 Metal tests), and \texttt{zipsr-silicon v0.1.0} (unchanged from Version~3, commit \texttt{ce86c05c9e94}). Figures~\ref{fig:v4-cloud} and~\ref{fig:v4-mup-plus1} overview the cross-hardware footprint, parity boundaries, and scaling results; Subsections~\ref{sec:v4-intel-pvc}--\ref{sec:v4-podd-v3} add the \texttt{v0.3.1--v0.3.2} three-pod silicon closures.

\subsection{Dual-Platform Zero-Offload 32B DeepSpeed ZeRO-3 and Multi-GPU FSDP2/HSDP/DCP}
\label{sec:v4-zero3}

\begin{figure}[t]
  \centering
  \includegraphics[width=0.98\textwidth]{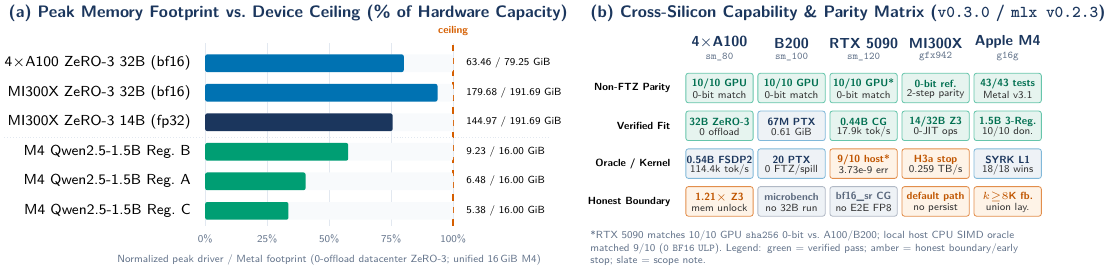}
  \caption{Version~4 cross-silicon memory footprint and capability matrix. (a)~Normalized peak driver or Metal memory footprint against device capacity for zero-offload datacenter DeepSpeed ZeRO-3 (4$\times$A100 32B, MI300X 14B/32B) and unified 16.0\,GiB Apple M4 \texttt{zipsr-mlx v0.2.3} (\texttt{Qwen2.5-1.5B} Regimes A--C). (b)~Summary of cross-generation non-FTZ parity, verified model fits, kernel/oracle findings, and honest engineering boundaries.}
  \label{fig:v4-cloud}
\end{figure}

Table~\ref{tab:v4-zero3} and Figure~\ref{fig:v4-cloud} summarize Version~4 multi-GPU and large-model memory-unlock measurements. On DeepSpeed ZeRO-3 ($\ge 0.20.2$, verified on \texttt{0.20.4}), zero-fork \texttt{aliased\_fp32\_sub\_groups} eliminates the FP32 master copy (\texttt{fp32\_master\_bytes = 0}) with \texttt{0.0} mismatch between 1-rank and 4-rank states (\texttt{w1 vs.\ w4}). On 4$\times$A100-SXM4-80GB (\texttt{sm\_80}, 79.25\,GiB/GPU, NVLink), 1.5B persists at 3.0631\,B/p, while zero-offload 32B fits at \textbf{3.0626\,B/p} with allocated/reserved/driver peaks of 55.2151 / 61.4062 / \textbf{63.4561\,GiB} ($<$79.25\,GiB, median step 3413.316\,ms). Elastic reshard checks on \texttt{blocks.0.down.weight} (524,288 elements) verify \texttt{4$\to$2} (\texttt{direct\_block128\_0ulp}, 0-bit exact roundtrip) and \texttt{4$\to$3} (\texttt{aligned128\_direct\_0ulp} plus \texttt{fp32\_streaming\_lossless}).

On a single AMD Instinct MI300X (\texttt{gfx942}, 191.69\,GiB, \texttt{DS\_BUILD\_OPS=0}, PyTorch \texttt{2.15.0+rocm10.2.0}, Triton \texttt{3.9.0}), zero-JIT execution (\texttt{jit\_compile\_count = 0}, 0 non-finite steps) fits 14B (14,245,319,680 params) with native \texttt{fp32} gradients at 3.0627\,B/p (13/13 zero-copy aliases, 130.6277 / 141.3672 / 144.9733\,GiB, 2331.818\,ms/step) and fits 32B (32,763,417,600 params, \texttt{bf16} grads, 1,548 aliases) at 3.0626\,B/p (30/30 zero-copy aliases, 169.2038 / 176.0781 / \textbf{179.6841\,GiB} $<$191.69\,GiB, 3045.251\,ms/step). We enforce three scope rules: (1)~ZeRO-3 is reported strictly as a \textbf{memory unlock}, not a speedup---on a 100-step 1.5B head-to-head run, \texttt{zipsr\_zero3} executes at 356.8264 vs.\ 293.7863\,ms/step (\textbf{1.2146$\times$} overhead) and 13.7209 vs.\ 9.6563\,GiB transient peak allocated VRAM; (2)~zero-offload 32B requires \texttt{grad\_accum\_dtype="bf16"} (\texttt{allow\_bf16\_grads=True}) on both 4$\times$A100 and MI300X; and (3)~\texttt{70B@8$\times$80G} remains an unmeasured analytical projection.

In separate native distributed runs on 4$\times$A100-SXM4-80GB, a 0.5421B synthetic Transformer (\texttt{8L\_2048D}, \texttt{gbt=8192}, 200 steps) reaches \textbf{114,358.88\,tok/s} under FSDP2 (\texttt{step\_ms\_p50 = 68.7509\,ms}, mean 71.6341\,ms, \texttt{opt\_ms\_p50 = 5.4172\,ms}, 1.4672 / 2.2090 / 3.7842\,GiB VRAM, 2.7831\,GiB RSS, 0 spills, 0 non-finite). Elastic \texttt{DCP 4$\to$3} preserves norms exactly (\texttt{67.775927154801}, 0.0\,abs diff, clip 0.16), \texttt{2$\times$2} HSDP detects and resyncs injected drift to \texttt{0.0}, and a separate 14B \texttt{plan\_memory()} check classifies it as \texttt{resident} (12.0003\,GiB static, 27.6653\,GiB est.\ peak). On consumer Blackwell 1$\times$RTX~5090 (\texttt{sm\_120}, 31.42\,GiB), a 0.4381B model (\texttt{12L\_1536D}, \texttt{gbt=2048}, 200 steps) under CUDAGraph \texttt{ZipSRAdamW(mode="bf16\_sr\_noeco", capturable=True)} reaches \textbf{17,911.77\,tok/s} (113.7076\,ms p50, 59.8677\,ms opt, 3.6958 / 3.8848 / 4.5938\,GiB VRAM, 3.0803\,GiB RSS, 0 host syncs, 0 spills), alongside separate \texttt{sm\_120} checks confirming \texttt{tcgen05\_fail\_closed = true}, \texttt{fp8\_scaled\_mm = 0.0296\,ms} vs.\ \texttt{bf16\_gemm = 0.0316\,ms}, \texttt{cudagraph = 0.0394\,ms}, \texttt{muon\_stream = 2342.015\,ms}, and \texttt{plan\_memory()} 1.5B/3B/7B \texttt{resident} fits (3.4277 / 6.5783 / 11.0856\,GiB). These throughputs are strictly locked to \texttt{0.5421B} FSDP2 (not 14B) and \texttt{0.4381B bf16\_sr\_noeco} CUDAGraph (not end-to-end \texttt{Split-MXFP8}).

\begin{table}[t]
\centering
\small
\caption{Version~4 (\texttt{zipsr-adamw v0.3.0}, \texttt{038c10153aa3}) multi-GPU DeepSpeed ZeRO-3, FSDP2/HSDP/DCP, consumer Blackwell \texttt{RTX~5090}, and non-FTZ parity verification. All ZeRO-3 32B zero-offload rows require \texttt{grad\_accum\_dtype="bf16"} (\texttt{allow\_bf16\_grads=True}). \texttt{MI300X} 14B keeps native FP32 gradients. Throughput numbers carry explicit model-size and path locks.}
\label{tab:v4-zero3}
\begin{tabular}{@{}lllrrl@{}}
\toprule
Hardware / Stack & Workload & Precision / Grads & Peak VRAM (GiB) & Timing / Speed & Scope / Verification Note \\
\midrule
4$\times$A100-SXM4 80GB & ZeRO-3 32B (0 offload) & 3.0626\,B/p, bf16 & 55.22 / 61.41 / 63.46 & 3413.316\,ms & $<$79.25\,GiB; 4$\to$2, 4$\to$3 reshard \\
4$\times$A100-SXM4 80GB & ZeRO-3 1.5B (100s) & 3.0631\,B/p, bf16 & 13.72 vs.\ 9.66\,GiB & 356.83 vs.\ 293.79\,ms & 1.2146$\times$ step; memory unlock \\
1$\times$MI300X 192GB & ZeRO-3 14B (0-JIT) & 3.0627\,B/p, fp32 & 130.63 / 141.37 / 144.97 & 2331.818\,ms & \texttt{DS\_BUILD\_OPS=0}; 13/13 alias \\
1$\times$MI300X 192GB & ZeRO-3 32B (0-JIT) & 3.0626\,B/p, bf16 & 169.20 / 176.08 / 179.68 & 3045.251\,ms & $<$191.69\,GiB; 30/30 alias \\
4$\times$A100-SXM4 80GB & FSDP2 0.5421B (200s) & \texttt{bf16\_sr}, gbt=8192 & 1.47 / 2.21 / 3.78 & 114,358.88\,tok/s & NOT 14B tok/s; DCP 4$\to$3 0\,B \\
1$\times$RTX 5090 31.42GB & CG 0.4381B (200s) & \texttt{bf16\_sr\_noeco} & 3.70 / 3.88 / 4.59 & 17,911.77\,tok/s & NOT E2E \texttt{Split-MXFP8} \\
\midrule
A100 / B200 / 5090 & Non-FTZ \texttt{FU-W1} & \texttt{tier2\_nv\_noftz\_ptx} & 0.61\,GiB (B200) & 18--20 PTX, 0 FTZ & 10/10 GPU 0-bit (5090 host 9/10)$^{\dagger}$ \\
1$\times$MI300X 192GB & CDNA3 persist (H3a) & 79 regs, 0 spill & --- & 0.2586\,TB/s & Early stop vs.\ 0.3424/0.779\,TB/s \\
1$\times$Tesla T4 (\texttt{sm\_75}) & \texttt{OPT-1} 2D vs.\ 1D & 32-tensor bucket & --- & 32.7$\times$--34.6$\times$ & 28,671/28,672 0-ULP (idx=4026)$^{\ddagger}$ \\
\bottomrule
\end{tabular}
\vspace{2pt}
\parbox{0.98\textwidth}{\scriptsize $^{\dagger}$All 10/10 \texttt{gpu\_sha256} digests (incl.\ \texttt{C4\_emb\_rowv\_int8\_m} = \texttt{2bb0307ddb215f90}) match 0-bit across \texttt{sm\_80/sm\_100/sm\_120} and match the standard x86 FMA oracle on A100/B200; on the RTX~5090 host node, the local CPU SIMD oracle matched 9/10 (\texttt{max\_abs\_err = 3.725290298461914e-09} $\le 10^{-8}$, 0 BF16 ULP). Peak VRAM triples list allocated / reserved / driver peak. $^{\ddagger}$Sole difference at \texttt{i=0, offset=0, idx=4026} is 1 BF16 ULP from NVPTX FMA contraction order across a half-ULP tie.}
\end{table}

\subsection{Cross-Generation Non-FTZ Bit-Exactness (\texorpdfstring{\texttt{sm\_80/100/120}}{sm\_80/100/120}) and Kernel Boundaries}
\label{sec:v4-parity}

Dual-tier non-FTZ CUDA math (\texttt{tier2\_nv\_noftz\_ptx}, 0 FTZ hits, 0 spills) produces \textbf{10/10 bit-identical 256-bit \texttt{gpu\_sha256} digests} across A100 (\texttt{sm\_80}, 18 PTX), B200 (\texttt{sm\_100}, 20 PTX, 0.6133\,GiB driver peak, 16.463\,s wall), and RTX~5090 (\texttt{sm\_120}, 20 PTX), including \texttt{C4\_emb\_rowv\_int8\_m} (\texttt{2bb0307ddb215f90}), matching the standard x86 IEEE-754 FMA oracle at 0-ULP on A100 and B200. We preserve a transparent dual-layer disclosure on RTX~5090: its raw local host check reports 9/10 against the local CPU ATen SIMD oracle (\texttt{84c92d8fe4e4c5eb}), where \texttt{C4\_emb\_rowv\_int8\_m} differs by \texttt{3.725290298461914e-09} ($\le 10^{-8}$, 0 BF16 ULP, \texttt{fma\_diff\_bits = 53}, \texttt{fma\_max\_ulp = 66}, quantized and raw-CPU-bound checks passing), whereas all 10/10 GPU outputs remain 0-bit identical across all three GPU generations.

We also document two honest kernel boundaries. First, our CDNA3 persistent-kernel probe on MI300X achieves 0-bit 2-step parity with 79 registers, 0 VGPR spills, and no scratch allocation, but reaches only 0.2586\,TB/s (10.5088\,ms) vs.\ reference 0.3424\,TB/s (7.9374\,ms, 0.7553$\times$) and baseline 0.779\,TB/s (0.332$\times$); \texttt{v0.3.0} therefore stops early, retains the default kernel path, and claims zero CDNA3 persistent-kernel speedup. Second, on Tesla T4 (\texttt{sm\_75}), the 2D-vs-1D cross-kernel check matches 28,671/28,672 elements (99.9965\%) at 0-ULP, with one element (\texttt{i=0, offset=0, idx=4026}) shifting by 1 BF16 ULP due to NVPTX FMA contraction order across a half-ULP tie.

\subsection{Zero-Fork RLVR/SGLang, \texorpdfstring{\texttt{LoopCD$\times$Dual-Engram}}{LoopCD x Dual-Engram} Tier-1, Path F2, and \texorpdfstring{\texttt{PLUS-4a}}{PLUS-4a}}
\label{sec:v4-bridges}

Two optional integrations add zero core LOC delta and zero new hard dependencies via PEP~562 lazy imports:
\begin{itemize}
  \item \textbf{\texttt{v0.3.0-miles} (\texttt{integrations/miles/}, commit \texttt{54afad4bc686}).} Four modules (721 LOC) wrap \texttt{EPILOGUE=4} \texttt{DeltaBuffers} with fail-closed overflow detection (\texttt{AnchorFullSyncRequired}), 0\,B empty short-circuit (\texttt{OVERWRITE\_U16}/\texttt{XOR\_U16} 0-bit parity on RX~7800~XT, 0.0037\,GiB peak), \texttt{data\_ptr}-stable in-place \texttt{Split-MXFP8} scatter, a \texttt{TOP\_INCOMPATIBLE} guard when \texttt{true\_on\_policy=True} and \texttt{train\_forward\_mxfp8=False}, and Megatron/FSDP2/TorchTitan bindings (\texttt{fp32\_master\_bytes = 0}). The analytical 3.0625 vs.\ 14.0\,B/p saving (78.1\%, or $+35.7$--$40.8$\,GiB/GPU KV-cache capacity at 3.5B--4.0B trainable params/GPU) is an \textbf{unmeasured analytical projection} pending a live multi-GPU Miles/SGLang/NIXL RDMA cluster run.
  \item \textbf{\texttt{LoopCD$\times$Dual-Engram} Tier-1 (\texttt{integrations/engram/}, commit \texttt{f81896162f4c}).} Seven modules (1,386 LOC, \texttt{PUBLIC\_ABI} unchanged) supply \texttt{DualEngramTable} (24,000,056$\times$64 pageable CPU table plus a 0.0625\,GiB double-buffered $2\times 32$\,MiB pinned slab; 3.0398\,GiB \texttt{lazy\_row\_v\_nomom} or 4.5598\,GiB \texttt{lazy\_row\_v\_int8\_m} Host RAM), \texttt{DualEndEngramGate} (\texttt{RMSNorm} $\varepsilon=10^{-5}$, \texttt{use\_reentrant=False} checkpoint-safe), cold-slot (\texttt{ls=0}) preservation in \texttt{flush\_lazy\_rows()} (0-bit at \texttt{wd=0.0}, $\le 1$ BF16 ULP \texttt{3.052e-5} at \texttt{wd=0.05}), monotonic \texttt{LoopCD} backoff ($\Delta_{\mathrm{TV}} \le 0.025$), and the \texttt{a2o.engram\_dual\_v1} 8\,MiB streaming SafeTensors wire protocol with \texttt{CVE-2026-65920} path/header sandbox guards. This bridge is strictly \textbf{Tier-1 CPU/contract verified}; GPU dual-stream H2D/D2H overlap, full physical allocation, and Tier-2 quality runs are deferred.
\end{itemize}
Two single-GPU RX~7800~XT (\texttt{gfx1101}) experiments complete the bridge suite. In \textbf{Path~F2} (FineWeb-Edu 2.0B tail window, steps 3500$\to$3815, seed~42, 0.0 fork diff), \texttt{T2\_alg1\_warmtail} latches to \texttt{bf16\_int8\_kahan} at step~3516 (+81.0\,MiB Kahan residual, $-$45.2\% static weight+opt bytes vs.\ \texttt{T0}, 5.7402 vs.\ 6.4766\,GiB reserved) and finishes at 3.449037 vs.\ \texttt{T1\_bf16\_sr} 3.449252 ($-$0.000215\,nats, recovering 79.3\% of the 0.000271 gap to \texttt{T0\_fp32\_master} 3.448981; 0 non-finite). Because $-$0.000215 does not clear the pre-registered $-$0.001\,nats win threshold, Path~F2 is reported strictly as an \textbf{honest no-regression pass}. In \textbf{\texttt{PLUS-4a}} (124M GRPO, 1,024/1,024 steps, simulated \texttt{finish\_weight\_update} boundary), \texttt{Split-MXFP8} dirty-block reload achieves 0 non-finite steps, 0\,B shadow-vs-infer mismatch, 2.7512$\times$ COO and 5.0294$\times$ bitmask payload compression vs.\ dense linear \texttt{vec32}, and 5.3945\,GiB peak reserved memory.

\subsection{Masterless \texorpdfstring{$\mu$P}{muP} Transfer (\texorpdfstring{\texttt{PLUS-5}}{PLUS-5}) and \texorpdfstring{\texttt{Split-MXFP8}}{Split-MXFP8} Basin (\texorpdfstring{\texttt{PLUS-1}}{PLUS-1})}
\label{sec:v4-mup-plus1}

\begin{figure}[t]
  \centering
  \includegraphics[width=0.98\textwidth]{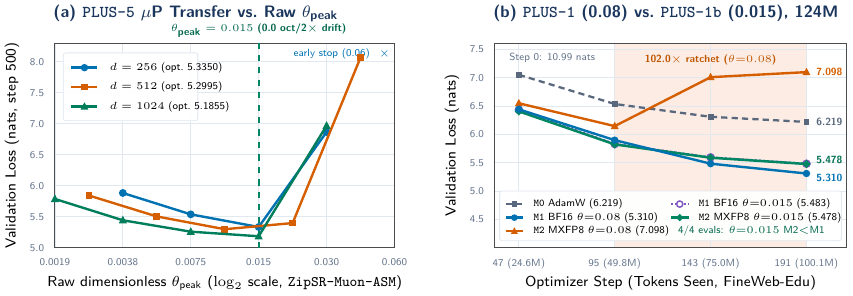}
  \caption{Cloud NVIDIA L4 (\texttt{sm\_89}) scaling and stability diagnostics. (a)~\texttt{PLUS-5} CompleteP ($\alpha=1.0$) \texttt{val\_loss\_step500} vs.\ raw dimensionless $\theta_{\text{peak}}$ for masterless BF16-SR \texttt{ZipSR-Muon-ASM}; all three widths align near $\theta_{\text{peak}}=0.015$ (0.0\,oct/2$\times$ discrete grid drift). (b)~Paired \texttt{PLUS-1} ($\theta_{\text{peak}}=0.08$) and recentered \texttt{PLUS-1b} ($\theta_{\text{peak}}=0.015$) 124M validation trajectories under 500$\times$ Layer-6 outlier stress: at 0.08, \texttt{M2} diverges under the 102.0$\times$ \texttt{E8M0} ratchet while \texttt{M1} reaches 5.3100; at 0.015, \texttt{M2} rebalances to 1.1016$\times$ and beats \texttt{M1} at all 4/4 evals (5.4780 vs.\ 5.4826).}
  \label{fig:v4-mup-plus1}
\end{figure}

Table~\ref{tab:v4-mup-plus1} and Figure~\ref{fig:v4-mup-plus1} report two cloud NVIDIA L4 (\texttt{sm\_89}) FineWeb-Edu studies. In \textbf{\texttt{PLUS-5}} (39 runs: 34 recentered covering 36 logical cells plus 5 supercritical boundary rows at $\theta_{\text{base}}=0.06$, CompleteP $\alpha=1.0$, 500 steps, dual 250/500 horizons, seed~42, ref.\ \texttt{038d97f8bb74}), masterless BF16-SR \texttt{ZipSR-Muon-ASM} (3.0078\,B/2D-p) matches \texttt{FP32-Master Muon} (8.0\,B/2D-p) on 6/6 discrete (width, horizon) grid optima (0.0\,oct/2$\times$ relative drift). Working in native dimensionless $\theta_{\text{peak}}$ coordinates removes a redundant $1/\sqrt{m_w}$ scaling term that otherwise over-compensates by $+0.5$\,oct/2$\times$ ($+0.4612$ quad); constant $\theta_{\text{peak}}=0.015$ delivers \textbf{0.0\,oct/2$\times$ discrete grid drift}, \textbf{$-$0.0388\,oct/2$\times$ quadratic drift} ($\le 0.15$), and \textbf{0.0\,nats $d=256\to 1024$ transfer regret} (5.334987 at $d=256$, 5.185474 at $d=1024$). Depth $L\in\{4,8,16\}$ improves monotonically with 0 non-finite runs (5.420297 $\to$ 5.334987 $\to$ 5.280200 ASM; 5.279187 $\to$ 5.279653 $\to$ 5.209175 FP32). We co-disclose the 500-step low-bit noise floor relative to FP32-Master ($+0.055334$, $+0.116178$, and $+0.063371$\,nats at $d=256,512,1024$, single seed~42).

In \textbf{\texttt{PLUS-1}} (124M, 191 steps, 100.14M tokens, \texttt{gbt=524,288}, \texttt{ga=64}, 500$\times$ Layer-6 outlier stress, seed~42, non-contracting IEEE update with 0/32,768 CPU-vs-Triton flips and \texttt{max\_w\_sq\_rel\_err = 9.26e-8}), \texttt{M0} (\texttt{bf16\_adamw}) finishes at 6.219335 (\texttt{opt} 21.047\,ms, L6 ratio 2571.48$\times$) and \texttt{M1} (\texttt{bf16\_muon\_asm}, 3.01\,B/2D-p) finishes at \textbf{5.310031} ($-$0.909304 vs.\ \texttt{M0}, \texttt{opt} 170.6958\,ms = 8.11$\times$ \texttt{M0} / $+0.93\%$ E2E, L6 amplification 3.671875). Under aggressive $\theta_{\text{peak}}=0.08$ (5.33$\times$ above 0.015), \texttt{M2} (\texttt{split\_mxfp8\_muon\_asm}, 2.508791\,B/2D-p, 0\,B shadow, $-$49.951172\% controlled 2D-layer FSDP2 AllGather bytes, 0 NaN/Inf/\texttt{0x7F}/\texttt{0xFF}) leads \texttt{M0} at step~95 (6.145963 vs.\ 6.536251, min train loss 6.010114 at step~87) but diverges to \textbf{7.098476} ($+1.788445$ vs.\ \texttt{M1}, grad norm max 6816.935086, 135/191 clipped, L6 \texttt{480.0 / 52.0 / 9.23}). The failure traces to a 102.0$\times$ asymmetric \texttt{E8M0} up-shift/down-shift ratchet (0.040292 / 0.000395 mean rate; 5.70\% tiles/step in steps 1--95) interacting with unclamped updates at $\theta_{\text{peak}}=0.08$.

Recentering only $\theta_{\text{peak}}$ from 0.08 to the \texttt{PLUS-5} transfer anchor \textbf{0.015} with zero code changes (\textbf{\texttt{PLUS-1b}}, identical 124M model, shards, seed~42, and 0-bit pre-check) closes the root cause completely. At $\theta_{\text{peak}}=0.015$, \texttt{M2} beats \texttt{M1} (\texttt{bf16\_muon\_asm}) at \textbf{all 4/4 evaluation points}: \texttt{s47} 6.406108 vs.\ 6.431739 ($-$0.025631\,nats), \texttt{s95} 5.823697 vs.\ 5.830180 ($-$0.006483\,nats), \texttt{s143} 5.588736 vs.\ 5.594604 ($-$0.005868\,nats), and \texttt{s191} \textbf{5.477952} vs.\ \textbf{5.482640} (\textbf{$-$0.004688\,nats}; $-$0.741383\,nats vs.\ same-seed \texttt{M0} 6.219335; \texttt{opt} 180.5276 vs.\ 171.0596\,ms). Mean \texttt{E8M0} up-shift/down-shift rates rebalance from 102.0$\times$ down to \textbf{1.1016$\times$} (0.002813 / 0.002553), Layer-6 statistics align tightly with \texttt{M1} (\texttt{row0\_max\_abs} 28.0 vs.\ 29.5, \texttt{rows1\_31\_median\_abs} 0.070312 vs.\ 0.071777, ratio 398.22 vs.\ 410.99), peak gradient norm drops from 6816.935086 to \textbf{61.87279} (\texttt{M1} 61.172962), clipping matches (88/191 vs.\ 87/191), and all safety counters (\texttt{nonfinite}, \texttt{nan\_0x7f}, \texttt{e0m0\_neg\_s4}, \texttt{e8m0\_0xff}) remain zero. Three disclosure boundaries apply jointly: (1)~we report the $\theta_{\text{peak}}=0.08$ negative result (7.098476) alongside $\theta_{\text{peak}}=0.015$ (5.477952 $<$ 5.482640), noting that unshared-exponent BF16-SR \texttt{M1} at $\theta_{\text{peak}}=0.08$ (5.310031, Layer-6 amplification 3.671875) still attains lower 191-step loss than both 0.015 arms; (2)~this study covers 124M parameters, 191 steps (100.14M tokens), single seed~42, and 500$\times$ Layer-6 outlier injection, not a 2.0B-token pretraining conclusion; and (3)~the $-$49.95\% AllGather reduction applies strictly to controlled 2D-quantized layers, whereas whole-model 14B--70B deployments retaining BF16 on sensitive layers project $-$27.7\% to $-$30.4\%.

\begin{table}[t]
\centering
\small
\caption{Panel~(a): \texttt{PLUS-5} CompleteP ($\alpha=1.0$) width and depth \texttt{val\_loss\_step500} on FineWeb-Edu (cloud NVIDIA L4, \texttt{sm\_89}, 500 steps, seed~42). Panel~(b): \texttt{PLUS-1} ($\theta_{\text{peak}}=0.08$) and recentered \texttt{PLUS-1b} ($\theta_{\text{peak}}=0.015$) 124M pilots (191 steps, 100.14M tokens, 500$\times$ Layer-6 outlier stress, seed~42).}
\label{tab:v4-mup-plus1}
\begin{tabular}{@{}llrrrl@{}}
\toprule
\multicolumn{6}{l}{\textbf{Panel (a): \texttt{PLUS-5} Optimal \texttt{val\_loss\_step500} across Width $d$ and Depth $L$ (\texttt{39} runs)}} \\
\midrule
Sweep Axis & Slice & FP32-Master (8.0\,B/2D-p) & \texttt{ZipSR-Muon-ASM} (3.0078\,B/2D-p) & $\Delta$ (nats) & Raw $\theta_{\text{peak}}$ / Note \\
\midrule
Width ($L=8$) & $d=256$ & 5.279653 ($m=1.0$) & 5.334987 ($m=1.0$) & +0.055334 & $\theta_{\text{peak}}=0.015$ (opt.) \\
Width ($L=8$) & $d=512$ & 5.183284 ($m=1.0$) & 5.299462 ($m=1.0$) & +0.116178 & \texttt{1/sqrt(m\_w)} over-comp. \\
Width ($L=8$) & $d=1024$ & 5.122103 ($m=2.0$) & 5.185474 ($m=2.0$) & +0.063371 & $\theta_{\text{peak}}=0.015$ (0.0 drift) \\
Depth ($d=256$) & $L=4 \to 8 \to 16$ & 5.2792$\to$5.2797$\to$5.2092 & 5.4203$\to$5.3350$\to$5.2802 & +0.0710 ($L=16$) & 0 non-finite all depths \\
\midrule
\multicolumn{6}{l}{\textbf{Panel (b): \texttt{PLUS-1} ($\theta_{\text{peak}}=0.08$) and \texttt{PLUS-1b} ($\theta_{\text{peak}}=0.015$) 124M Pilots (500$\times$ L6 Stress)}} \\
\midrule
Arm ($\theta_{\text{peak}}$) & 2D Bytes/p & \texttt{val@95} & \texttt{val@191} (final) & $\Delta$ vs.\ M0 & Stability / Latency Note \\
\midrule
\texttt{M0} \texttt{bf16\_adamw} (ref.) & 3.06\,B/p & 6.536251 & 6.219335 & baseline & \texttt{opt} 21.05\,ms; L6 2571.48$\times$ \\
\texttt{M1} \texttt{bf16\_muon\_asm} (0.08) & 3.01\,B/p & 5.898093 & \textbf{5.310031} & $-$0.909304 & \texttt{opt} 170.70\,ms; L6 amp.\ 3.671875$^{\dagger}$ \\
\texttt{M2} \texttt{split\_mxfp8} (0.08) & 2.5088\,B/p & 6.145963 & 7.098476 & +0.879141 & 102.0$\times$ ratchet; L6 480/52 (9.23)$^{\dagger}$ \\
\texttt{M1} \texttt{bf16\_muon\_asm} (0.015) & 3.01\,B/p & 5.830180 & 5.482640 & $-$0.736695 & \texttt{opt} 171.06\,ms; L6 29.5/0.0718 (410.99) \\
\texttt{M2} \texttt{split\_mxfp8} (0.015) & 2.5088\,B/p & 5.823697 & 5.477952 & $-$0.741383 & 4/4 $<$M1 ($-$0.004688); 1.1016$\times$ bal.$^{\ddagger}$ \\
\bottomrule
\end{tabular}
\vspace{2pt}
\parbox{0.98\textwidth}{\scriptsize $^{\dagger}$At $\theta_{\text{peak}}=0.08$, \texttt{M2} remained finite (0 NaN/Inf/\texttt{0x7F}/\texttt{0xFF}) and led \texttt{M0} at step~95, but diverged via an asymmetric 102.0$\times$ \texttt{E8M0} up-shift/down-shift ratio (0.040292 / 0.000395), while BF16-SR \texttt{M1} (no shared block exponent) reached 5.310031 with Layer-6 amplification 3.671875. $^{\ddagger}$At the \texttt{PLUS-5} anchor $\theta_{\text{peak}}=0.015$, \texttt{M2} beats \texttt{M1} at all 4/4 evals (\texttt{s47}: 6.406108 vs.\ 6.431739, \texttt{s95}: 5.823697 vs.\ 5.830180, \texttt{s143}: 5.588736 vs.\ 5.594604, \texttt{s191}: 5.477952 vs.\ 5.482640), restoring \texttt{E8M0} balance to 1.1016$\times$ (0.002813 / 0.002553), \texttt{max\_grad\_norm} 61.87279 (88/191 clipped vs.\ \texttt{M1} 87/191), and Layer-6 (28.0 / 0.070312, 398.22$\times$) at \texttt{opt} 180.53\,ms. Scope: 124M, 191 steps (100.14M tokens), single seed~42 with 500$\times$ L6 stress (not a 2.0B-token result); $-$49.95\% AllGather applies to controlled 2D layers vs.\ $-$27.7\% to $-$30.4\% whole-model 14B--70B with BF16-retained sensitive layers.}
\end{table}

\subsection{Apple Silicon \texorpdfstring{\texttt{zipsr-mlx v0.2.3}}{zipsr-mlx v0.2.3}: C++26 Zero-CoW, 3D MoE Lazy Decay, and M3+ SYRK}
\label{sec:v4-mlx}

Table~\ref{tab:v4-mlx-v023} reports released \texttt{zipsr-mlx v0.2.3} on the same 16.0\,GiB Apple M4 (macOS~15.3.2, \texttt{mlx 0.33.0}, \texttt{wired\_limit\_modified=false}, \texttt{swap\_delta\_mb=0.0}). Ten of ten Path~B C++26 primitives donate buffers at 1.0$\times$ (\texttt{extra\_live\_bytes = 0}, 43/43 Metal tests). On \texttt{Qwen2.5-1.5B} (\texttt{row\_v\_int8\_m}), three regimes trade latency against peak RAM: Regime~A (unclipped single-graph, \texttt{seq=64}) reaches \textbf{6.4794\,GiB / 406.579\,ms}; Regime~B (two-stage \texttt{P1a}, \texttt{max\_grad\_norm=1.0}) reaches 8.6429\,GiB / 690.181\,ms (\texttt{seq=64}) and 9.2294\,GiB / 2193.328\,ms (\texttt{seq=512}, \texttt{gc}); and opt-in Regime~C (\texttt{experimental\_p1b=True}, unclipped) holds flat peak memory at \textbf{5.3687\,GiB / 599.348\,ms} (\texttt{seq=64}) and \textbf{5.3765\,GiB / 2799.258\,ms} (\texttt{seq=512}). For 3D MoE, $O(1)$ lazy weight decay ($W_{\text{sat}}=405$, $0.95^{405}<10^{-9}$) maintains 0.00166 error against analytic 0.995508 (vs.\ 0.011426 eager multi-step SR random-walk drift), passes 0-bit \texttt{double\_flush} idempotence, and achieves 1.218$\times$ speedup at $[8,512,512]$ (33.93 vs.\ 41.341\,ms, peak/active 1.4493$\times$) and 1.02$\times$ at $[64,512,512]$ (109.337 vs.\ 111.531\,ms, 1.327$\times$). Pure Layer-0 \texttt{plan\_memory()} (zero \texttt{mlx} import, 16,384\,B page aligned) calibrates 4/4 M4 presets with $-0.0005\%$ to $-0.0001\%$ persistent error and $+1.3973\%$ to $+1.8290\%$ peak error (zero underestimation). Finally, M3+ (\texttt{arch\_gen$\ge$15}) L2-gated \texttt{direct\_l1} \texttt{zipsr\_bf16\_syrk} (2.00\,KiB TG, $-$81.4\%, 0 K-loop barriers) wins 18/18 aligned shapes $\le 4096$ ($+5.63\%$ to $+26.78\%$, median $+16.3\%$), auto-falling back to the 8.75\,KiB \texttt{union} layout for $k\ge 8192$ to avoid M4's L2 cliff ($-10.78\%$, $-36.84\%$, $-46.29\%$).

\setlength{\textfloatsep}{12pt}\setlength{\floatsep}{10pt}
\begin{table}[t]
\centering
\footnotesize
\renewcommand{\arraystretch}{0.92}
\caption{Apple Silicon \texttt{zipsr-mlx v0.2.3} (16.0\,GiB M4, macOS~15.3.2, \texttt{mlx 0.33.0}, Path~B C++26 zero-CoW primitives, 10/10 1.0$\times$ buffer donation, \texttt{swap\_delta\_mb=0.0}). Panel~(a) shows the three-regime \texttt{Qwen2.5-1.5B} trainer (\texttt{row\_v\_int8\_m}). Panel~(b) reports pure Layer-0 \texttt{plan\_memory()} calibration (zero \texttt{mlx} import, 16,384\,B page aligned) and 3D MoE $O(1)$ lazy decay ($W_{\text{sat}}=405$).}
\label{tab:v4-mlx-v023}
\begin{tabular}{@{}llrrrl@{}}
\toprule
\multicolumn{6}{l}{\textbf{Panel (a): Three-Regime \texttt{Qwen2.5-1.5B} on 16.0\,GiB M4 (\texttt{mlx 0.33.0})}} \\
\midrule
Regime / Config & Seq & Peak (GiB) & Median Step (ms) & vs.\ Stock / Mode & Scope / Tradeoff \\
\midrule
Regime A (auto, noclip) & 64 & 6.4794 & 406.579 & 20.3$\times$ vs.\ stock & Single-graph byte-exact \\
Regime B (\texttt{P1a}, clip=1.0) & 64 / 512\,gc & 8.6429 / 9.2294 & 690.181 / 2193.328 & 11.9$\times$ (\texttt{seq=64}) & Two-stage global L2 clip \\
Regime C (\texttt{P1b}, noclip) & 64 / 512 & 5.3687 / 5.3765 & 599.348 / 2799.258 & Latency-for-RAM & Flat RAM, opt-in only \\
\midrule
\multicolumn{6}{l}{\textbf{Panel (b): \texttt{plan\_memory()} Calibration (4/4 M4 Presets) \& M3+ \texttt{direct\_l1} SYRK}} \\
\midrule
Component / Preset & Setting & Persist Err.\ & Peak Err.\ & Underest.? & Key Measurement \\
\midrule
\texttt{500m} / \texttt{1.5b} & \texttt{fp32} emb & $-$0.0005\% / $-$0.0002\% & +1.829\% / +1.6166\% & False / False & Zero underestimation \\
\texttt{1.5b-emb} / \texttt{moe-switch} & \texttt{rowv} / \texttt{fp32} & $-$0.0001\% / $-$0.0001\% & +1.6001\% / +1.3973\% & False / False & 16,384\,B page aligned \\
3D MoE lazy decay & [8,512,512] & \texttt{wd\_err}=0.00166 & \texttt{peak/act}=1.4493$\times$ & --- & 33.93 vs.\ 41.341\,ms (1.218$\times$) \\
3D MoE lazy decay & [64,512,512] & \texttt{wd\_err}=0.00166 & \texttt{peak/act}=1.327$\times$ & --- & 109.337 vs.\ 111.531\,ms (1.02$\times$) \\
\texttt{direct\_l1} SYRK & $\le 4096$ & 2.00\,KiB TG & $-$81.4\% TG & --- & 18/18 wins, med +16.3\%$^{\dagger}$ \\
\bottomrule
\end{tabular}
\vspace{2pt}
\parbox{0.98\textwidth}{\scriptsize $^{\dagger}$Shapes at $k \ge 8192$ hit M4's L2 cliff ($-$10.78\%, $-$36.84\%, $-$46.29\%) and auto-fall back to the 8.75\,KiB \texttt{union} layout. On 24\,GB+ Macs without swapping, single-graph \texttt{mx.compile} stock AdamW can remain competitive. Eager 8-step SR drift on inactive experts reaches 0.011426 vs.\ 0.00166 for lazy decay against analytic 0.995508.}
\end{table}

\subsection{Independent External Replications: Ologan Trilogy (\texorpdfstring{\texttt{Sleek}}{Sleek})}
\label{sec:v4-ologan}

Table~\ref{tab:v4-ologan} summarizes the public \texttt{ologan/sleek-experiments} trilogy (commit \texttt{ecbf7f6e}, \texttt{BSD-3-Clause}, RTX~5070~Ti 15.526\,GiB, \texttt{sm\_120a}) under \textbf{strict stack separation}: zero-PyTorch \texttt{Sleek} PTX numbers are never pooled with native \texttt{zipsr-adamw} Triton benchmarks. In \textbf{Part~1} \citep{ologan2026part1}, a 355M 4-arm orthogonal decomposition (100.01M tokens, 1,526 steps, seed~42) isolates pure 4-bit \texttt{zipsr\_sr\_nocautious} raw FineWeb loss at 4.658157 vs.\ \texttt{fp32\_adamw} 4.649799 (\textbf{$+$0.008358\,nats}; raw only, as FP32 SWA is marked \texttt{swa\_valid=false}), pure \texttt{Cautious-2D} at $-$0.079309\,nats (4.578848), and net $-$0.070951\,nats, cutting driver peak VRAM by $-$4.041\,GiB (13.942$\to$9.901\,GiB; accounted peak $-$2.981\,GiB, 11.493$\to$8.512\,GiB; opt state 0.889 vs.\ 3.966\,GiB = 4.463$\times$). Single-arm \texttt{Cautious-2D} fits 774M (12.490\,GiB driver vs.\ 17.880\,GiB planned FP32 OOM) and 1.0B (15.086\,GiB vs.\ 22.407\,GiB OOM). In \textbf{Part~2} \citep{ologan2026part2} (joint study with A2O Labs), shared 3.0078125\,B/2D-p \texttt{ZipSR+Muon} matches 5/5 SHA-256 parity and measures \textbf{1.069$\times$} on an \emph{isolated cold-L2 kernel} (64\,MiB flush, 19.5108 vs.\ 20.8573\,ms, \texttt{Sleek 0.2.3}), while E2E step ratios are 1.004$\times$ (124M, $+0.00230$\,nats) and 1.001$\times$ (355M, $+0.00637$\,nats, historical \texttt{Sleek 0.2.1}); 1.0B Muon is a 20-step residency/OOM check only (13.218\,GiB accounted / 14.977\,GiB driver vs.\ 19.117\,GiB planned FP32 Muon OOM). In \textbf{Part~3} \citep{ologan2026part3} (seed~20261228), a 256$\times$256 200-step synthetic oracle validates \texttt{decoupled\_bf16pr\_int8\_rtn} ($\rho_\perp=1.0025$ at \texttt{b64} / 1.0030 at \texttt{b128} vs.\ \texttt{bf16\_mt} 1.0777; all 4 coupled INT8 arms fail), paired with an analytic 1.0B $r/d=1/8$ ledger (2.020\,GiB, 5.45$\times$ vs.\ FP32 AdamW, 2.11$\times$ vs.\ FP32 Dion) and 120/120 README-declared zero-spill Blackwell PTX~8.8 cubins (732.6--797.3\,GB/s cold-L2 BF16-I/O single-kernel microbench, 1.77$\times$--1.89$\times$ vs.\ FP32-I/O); no LLM pretraining convergence or live 1.0B GPU fit is claimed for \texttt{ZipSR-Dion}.

\begin{table}[t]
\centering
\footnotesize
\renewcommand{\arraystretch}{0.92}
\caption{\textbf{Separate External Stack (NOT pooled with native PyTorch/Triton benchmarks):} Summary of the public \texttt{ologan/sleek-experiments} trilogy (\texttt{BSD-3-Clause}, zero-PyTorch \texttt{Sleek} PTX, commit \texttt{ecbf7f6e}) on RTX~5070~Ti (15.526\,GiB, \texttt{sm\_120a}).}
\label{tab:v4-ologan}
\begin{tabular}{@{}llll@{}}
\toprule
Part / Role & Stack / Ref & Verified Result (Exact Scope) & Mandatory Non-Claim / Limit \\
\midrule
Part 1: \texttt{ZipSR-AdamW} & \texttt{Sleek 0.2.3} & 355M (100.01M tok, s42): \texttt{noC} raw 4.6582 vs.\ & Raw val ONLY; \texttt{fp32\_adamw} SWA invalid \\
(External replication) & \citet{ologan2026part1} & FP32 4.6498 (+0.0084\,nats); C2D $-$0.0793\,nats; & (\texttt{swa\_valid=false}). $-$4.041\,GiB is driver \\
 & & driver $-$4.041\,GiB (acct.\ $-$2.981\,GiB); 774M/1B fit & peak; 774M/1.0B are single-arm C2D \\
\midrule
Part 2: \texttt{ZipSR + Muon} & \texttt{Sleek 0.2.3} / \texttt{0.2.1} & 3.008\,B/2D-p, 5/5 SHA-256 parity; 1.069$\times$ & 1.069$\times$ is \textbf{isolated cold-L2 kernel only}; \\
(Joint study w/\ A2O) & \citet{ologan2026part2} & cold-L2 kernel (19.5108 vs.\ 20.8573\,ms); 1.0B: & E2E 1.004$\times$ (124M) / 1.001$\times$ (355M) on \\
 & & 13.22 acct.\ / 14.98 drv.\ vs.\ 19.12\,GiB OOM & \texttt{0.2.1}; 1.0B is 20-step check only \\
\midrule
Part 3: \texttt{ZipSR + Dion} & \texttt{Sleek 0.2.3} & 256$\times$256 200-step oracle: $\rho_{\perp}=1.0025$ (\texttt{b64}), & Synthetic square oracle + analytic ledger \\
(External oracle/PTX) & \citet{ologan2026part3} & 1.0030 (\texttt{b128}) vs.\ \texttt{bf16\_mt} 1.0777; 1.0B $r/d$=1/8 & ONLY; NO LLM pretraining convergence \\
 & & 2.020\,GiB (5.45$\times$); 120/120 cubins in README & and NO 1.0B live-GPU training run \\
\bottomrule
\end{tabular}
\end{table}

\subsection{Fourth-Silicon Intel Max 1100 PVC Verification (\texorpdfstring{\texttt{v0.3.1 r11}}{v0.3.1 r11} and \texorpdfstring{\texttt{v0.3.2 Tier 4A}}{v0.3.2 Tier 4A})}
\label{sec:v4-intel-pvc}

Table~\ref{tab:v4-intel-pvc} documents native upstream \texttt{torch.xpu} (\texttt{torch 2.14.1+xpu}, \texttt{triton-xpu 3.8.0}, \texttt{oneccl 2022.1.1}; \texttt{IPEX} archived after PyTorch~2.8 with zero active dependency) on 2$\times$ Intel Data Center GPU Max~1100 PVC (48.0\,GiB HBM2e/GPU, 1228.8\,GB/s theoretical peak/GPU, phoenixNAP \texttt{d3.g2.c1.xlarge} at USD\,2.49/hr). Two critical runtime fixes enable native PVC execution: folding unsigned 64-bit Level-Zero USM pointers ($\ge 2^{63}$) into signed two's-complement \texttt{int64} descriptors (\texttt{\_ptr\_to\_i64}, zero overhead on CUDA/ROCm pointers $<2^{63}$), and refining SPIR-V \texttt{FPFastMathMode(40)} filtering to \texttt{0x2001e} (blocking \texttt{DenormFlushToZero(4460)} and unsafe fast-math flags while permitting LLVM IEEE FMA \texttt{AllowContractFastINTEL(0x10000)} and \texttt{NotNaN(0x1)}). Missing \texttt{python3.10-dev} (\texttt{Python.h}) silently triggers an eager fallback that regresses a 1.0B step from 75.0773\,ms to 14860.0413\,ms (197.9$\times$).

In \texttt{v0.3.1} (\texttt{Pod~E~r11}, commit \texttt{2898b82ab1ff}), cold-cache compilation scans \texttt{spv=65} (\texttt{ftz\_4460=0}) and \texttt{zebin=56} (0 spill bytes), measuring 126.3096\,GB/s on \texttt{ZipSR-AdamW} (10.2791\% of peak). Zero-offload \texttt{FSDP2+XCCL} reaches 1700.39\,tok/s on \texttt{Qwen2.5-7B} (USD\,0.4068/1M\,tok; 25.2442 alloc / 40.0547 resv / 47.8186 drv / 10.9528\,GiB RSS) and 639.28\,tok/s on \texttt{Qwen2.5-14B} with \texttt{step\_in\_backward} (USD\,1.0819/1M\,tok; 30.7246 / 44.3711 / 47.1904 / 15.5376\,GiB; chunked \texttt{fsync} checkpoints of 15.699\,GB optimizer / 45.239\,GB full in 34.538578\,s). Unit-conversion note: raw JSON cost fields in \texttt{r11} (3895.0052) and \texttt{Tier~4A} (3949.3742) omitted division by 3600\,s/hr; the true costs are \textbf{USD\,1.0819} and \textbf{USD\,1.0970} per 1M tokens respectively (do not cite unscaled raw fields as USD costs).

In \texttt{v0.3.2 Tier~4A} (commit \texttt{13d02f387724}, 3,217\,s wall, USD\,2.49 total, clean teardown), \texttt{s1\_doctor\_syrk} passes correctness (\texttt{spv=2}, \texttt{ftz\_4460=0}, 0 spills, \texttt{bitwise\_sym\_all=true}, \texttt{varlen\_syrk max\_abs\_err=0.000244}, Polar Express orthogonality 0.241942/0.241415/0.241411 $\le$ 0.25), while disclosing that \texttt{triton-xpu 3.8.0} \texttt{SYRK} runs at 0.1713$\times$--0.2499$\times$ vs.\ oneMKL \texttt{torch.bmm}---so \texttt{3.8.0} users should set \texttt{ZIPSR\_MUON\_SYRK\_MODE=matmul} (two minor \texttt{doctor} probe quirks, \texttt{ocloc --version} and \texttt{pytorch-triton-xpu} package-name lookup, are deferred to \texttt{v0.3.3}). On bandwidth (\texttt{s2\_pvc\_bw}), \textbf{\texttt{KS-ALG2-PVC-BW = FAIL}}: across 7/7 zero-spill arms, best \texttt{A1\_foreach\_mt} achieves 125.1669\,GB/s (10.1861\% peak, 0.991$\times$ of \texttt{r11}, below the 430.0\,GB/s gate), enlarging \texttt{TILE\_ROWS} ($1\to 4\to 8$) lowers throughput (103.6222$\to$94.9508\,GB/s), and \texttt{128}-GRF beats \texttt{256}-GRF (71.3584\,GB/s) by +33.06\%; re-testing with upstream \texttt{intel-xpu-backend-for-triton 3.9.1} is deferred to \texttt{v0.3.3}. On \texttt{Qwen2.5-14B} memory (\texttt{s3\_qwen14b}), three levers (\texttt{L1+L2+L3}) drive \texttt{W\_STEP\_0} driver memory down to \textbf{39.58\,GiB} ($\le$43.0\,GiB, alloc 21.25 / resv 37.60\,GiB, $-$7.61\,GiB vs.\ \texttt{r11}), but calling L4 \texttt{torch.xpu.empty\_cache()} (\texttt{W\_L4\_FLUSH}: resv 22.88 / drv 34.22\,GiB) causes Level-Zero to retain \textbf{11.34\,GiB} in its USM pool, driving steady steps \texttt{W\_STEP\_1..14} to \textbf{47.9547\,GiB} (\texttt{peak\_allocated=29.02}, \texttt{peak\_reserved=37.6035\,GiB}; \textbf{\texttt{KS-ALG2-PVC-14B-MEM = FAIL}}). Our documentation therefore explicitly \textbf{disables L4 \texttt{torch.xpu.empty\_cache()}} on Intel XPU (630.48\,tok/s, \textbf{USD\,1.0970/1M\,tok}; 15-step L4-free rerun deferred to \texttt{v0.3.3}).

\begin{table}[t]
\centering
\footnotesize
\renewcommand{\arraystretch}{0.92}
\caption{Fourth-silicon native \texttt{torch.xpu} (\texttt{triton-xpu 3.8.0}, zero \texttt{IPEX} after PyTorch 2.8) verification on 2$\times$ Intel Data Center GPU Max 1100 PVC (48.0\,GiB HBM2e/GPU, 1228.8\,GB/s peak/GPU, phoenixNAP \texttt{d3.g2.c1.xlarge}, USD\,2.49/hr). Co-reports four-metric VRAM (\texttt{alloc / resv / drv / rss}). Unit-corrected costs divide raw JSON fields by 3600\,s/hr; never cite unscaled raw fields as USD costs.}
\label{tab:v4-intel-pvc}
\begin{tabular}{@{}llll@{}}
\toprule
Run / Stage & Workload / Config & Key Measurement & Status / Operational Finding \\
\midrule
\texttt{r11} Stage~1 & 1.0B \texttt{ZipSR-AdamW} & 75.0773\,ms vs.\ 14860.0413\,ms eager & \textbf{197.9$\times$} (missing \texttt{python3.10-dev} \\
(\texttt{2898b82ab1ff}) & + 2-GPU \texttt{XCCL} & 4.7471\,GiB alloc; \texttt{spv=4/viol=0} & triggers silent eager fallback) \\
\texttt{r11} Stage~2 & HBM2e BW + \texttt{Qwen2.5-7B} & 126.3096\,GB/s (10.2791\% peak); 7B: & \texttt{spv=65/zebin=56/0 spills}; 7B drv \\
(\texttt{2898b82ab1ff}) & \texttt{FSDP2+XCCL}, 0 offload & 1700.39\,tok/s, \textbf{USD\,0.4068/1M\,tok} & 47.8186\,GiB (alloc/resv 25.2442/40.0547) \\
\texttt{r11} Stage~3 & \texttt{Qwen2.5-14B} (\texttt{sib}) & 639.28\,tok/s, \textbf{USD\,1.0819/1M\,tok} & drv 47.1904\,GiB (alloc/resv 30.7246/44.3711, \\
(\texttt{2898b82ab1ff}) & + chunked \texttt{fsync} ckpt & ckpt 15.699/45.239\,GB (34.54\,s) & rss 15.5376); raw 3895.0052/3600 erratum \\
\midrule
\texttt{Tier 4A} \texttt{s1} & \texttt{doctor} + \texttt{SYRK} & \texttt{spv=2, ftz\_4460=0, 0 spills}; & \textbf{PASS} (correctness); \texttt{SYRK} 0.1713$\times$--0.2499$\times$ \\
(\texttt{13d02f387724}) & \texttt{varlen\_syrk}, Polar Exp. & \texttt{max\_abs\_err=0.000244}, ortho $\le$0.25 & vs.\ oneMKL: set \texttt{ZIPSR\_MUON\_SYRK\_MODE=matmul} \\
\texttt{Tier 4A} \texttt{s2} & \texttt{A0--A5} HBM2e sweep & Best \texttt{A1\_foreach\_mt}: \textbf{125.1669\,GB/s} & \textbf{\texttt{KS-ALG2-PVC-BW = FAIL}} ($<$430.0\,GB/s); \\
(\texttt{13d02f387724}) & 7/7 arms, 0 spills & (10.1861\% peak, 0.991$\times$ \texttt{r11}) & 128-GRF beats 256-GRF +33.06\%; 3.9.1 $\to$ \texttt{v0.3.3} \\
\texttt{Tier 4A} \texttt{s3} & \texttt{Qwen2.5-14B} & Pre-L4 \texttt{W\_STEP\_0}: \textbf{39.58\,GiB drv} & \textbf{\texttt{KS-ALG2-PVC-14B-MEM = FAIL}} post-L4; \\
(\texttt{13d02f387724}) & \texttt{L1+L2+L3} + L4 test & Post-L4: \textbf{47.9547\,GiB drv} (29.02/37.6035); & L4 \texttt{empty\_cache()} retains 11.34\,GiB USM pool \\
 & (USD\,2.49 total, 3217\,s) & 630.48\,tok/s, \textbf{USD\,1.0970/1M\,tok} & (\textbf{disable L4}); raw 3949.3742/3600 erratum \\
\bottomrule
\end{tabular}
\end{table}

\subsection{Blackwell \texorpdfstring{\texttt{sm\_120}}{sm\_120} \texorpdfstring{\texttt{Tier 4B}}{Tier 4B}: \texorpdfstring{\texttt{Split-MXFP8 v2}}{Split-MXFP8 v2} 2.0B, \texorpdfstring{\texttt{INFRA-16}}{INFRA-16}, and Golden Parity}
\label{sec:v4-tier4b-sm120}

Table~\ref{tab:v4-tier4b-sm120} summarizes \texttt{v0.3.2 Tier~4B} executed on free Google Colab G4 (NVIDIA RTX PRO 6000 Blackwell, 94.9708\,GiB, \texttt{sm\_120}, USD\,0.00, commit \texttt{13d02f387724}). On \texttt{INFRA-16} (\texttt{CC 12.0}), toggling \texttt{enable\_fp\_fusion} produces \texttt{0.0} difference (\texttt{regs 24/24}, \texttt{spills 0/0}, \texttt{syrk\_bitwise\_sym=true}), and \texttt{verify\_triton\_formal} passes 12/13 checks (8/8 \texttt{z3 5.5.0} SMT + 4/4 static); the 16 \texttt{.ftz.f32} hits arise strictly inside the synthetic \texttt{\_infra16\_ieee\_probe\_kernel} calling \texttt{libdevice}, not in production \texttt{kernels/nv\_noftz\_math.py} (verified 20/20 PTX with 0 FTZ on RTX~5090 \texttt{sm\_120}). The 10-step \texttt{A0} anchor aligns with sealed \texttt{Pod~C~r8} (\texttt{val\_step0 = 10.992798} vs.\ 10.992784, $\Delta = 0.000014 \le 0.001$\,nats).

On the full 2.0B \texttt{Split-MXFP8~v2} run (\texttt{A2}, 3,815/3,815 steps, 2,000,158,720 tokens, 8,784.164\,s, 227,700.52\,tok/s, \texttt{step\_ms\_p50 = 2,297.833\,ms}, 14.2168 / 18.4941 / 17.6123\,GiB, \texttt{bf16\_floor\_fraction = 0.097222} $\le$ 0.10, 2.557307\,B/2D-p [+0.048516 vs.\ \texttt{r8~A1}], 0 non-finite / \texttt{0x7F} / \texttt{0xFF}), validation loss ends at \textbf{3.230704} ($+$0.004046\,nats vs.\ \texttt{r8~A0 = 3.226658}, $+$0.000282\,nats vs.\ \texttt{r8~A1 = 3.230422}). Because this exceeds the $+$0.0020\,nats gate (\textbf{\texttt{KS-ALG3-LOSS = FAIL}}), \texttt{masterless\_2p5bp.py} remains strictly locked at \texttt{QUALIFICATION\_STATUS = "EXPERIMENTAL\_SFT\_RLVR\_PREFERRED"} and default from-scratch pretraining stays on 3.0625\,B/p \texttt{bf16\_sr\_noeco}. Finally, \texttt{sm\_120} golden parity against \texttt{sm\_89} fixtures is reported precisely as \textbf{4/5 suites strict 0-ULP} (\texttt{triton\_v3\_multitensor}, \texttt{triton\_fp8\_epilogue}, \texttt{triton\_moe3d}, and \texttt{triton\_target\_ema}); inside \texttt{triton\_v3\_single}, every BF16, Kahan, SR, and 4-bit state tensor is 0-ULP, while two FP32 master \texttt{p} outputs show cross-generation differences (\texttt{cap\_fp32/p}: 1/512 elements, \texttt{max\_ulp=4}, $2.33\times 10^{-10}$; \texttt{fp32\_caut\_l1/p}: 4/512 elements, \texttt{max\_ulp=1}, $3.73\times 10^{-9}$).

\begin{table}[t]
\centering
\footnotesize
\renewcommand{\arraystretch}{0.92}
\caption{\texttt{v0.3.2 Tier 4B} verification on free Google Colab G4 (NVIDIA RTX PRO 6000 Blackwell, 94.9708\,GiB, \texttt{sm\_120}, USD\,0.00, commit \texttt{13d02f387724}, \texttt{SHA16SUMS=8b8136f231e5601b}) contrasted against sealed \texttt{Pod C r8} baselines (\texttt{6c191c253a40}, RTX~4090). Strict golden-parity wording separates \texttt{4/5} \texttt{0-ULP} suites from two \texttt{triton\_v3\_single} FP32 master \texttt{p} diffs ($\le$4\,ULP).}
\label{tab:v4-tier4b-sm120}
\begin{tabular}{@{}llll@{}}
\toprule
Check / Arm & Scale / Footprint & Key Metric & Verdict / Disclosure \\
\midrule
\texttt{r8 A0\_bf16\_full} & 2.0B (3,815 steps, s42), 3.007815\,B/p & \texttt{val\_final = 3.226658}; 109,795.97\,tok/s & Sealed baseline (14.0722 alloc / 19.918 drv) \\
\texttt{r8 A1\_pure\_mxfp8} & 2.0B (3,815 steps, s42), 2.508791\,B/p & \texttt{val\_final = 3.230422} (+0.003764 vs.\ A0) & Sealed baseline (14.1798 alloc / 18.998 drv) \\
\texttt{Tier 4B A0} anchor & 10-step anchor (\texttt{sm\_120}) & \texttt{val\_step0 = 10.992798} vs.\ 10.992784 & \textbf{PASS} ($\Delta=0.000014 \le 0.001$\,nats) \\
\texttt{Tier 4B A2} & 2.0B (2,000,158,720\,tok, 8,784.164\,s) & \texttt{val\_final = \textbf{3.230704}}; 227,700.52\,tok/s & \textbf{\texttt{KS-ALG3-LOSS = FAIL}} (+0.004046 vs.\ A0, \\
(\texttt{Split-MXFP8 v2}) & 2.557307\,B/2D-p, floor 0.097222 & 14.2168 / 18.4941 / 17.6123\,GiB; 0 non-fin. & +0.000282 vs.\ A1); keep \texttt{EXPERIMENTAL\_SFT\_RLVR} \\
\midrule
\texttt{INFRA-16} & \texttt{CC 12.0}, \texttt{enable\_fp\_fusion} & 0.0 diff (regs 24/24, spills 0/0); 12/13 formal & \textbf{PASS}; 16 \texttt{.ftz.f32} solely from synthetic \\
(\texttt{z3 5.5.0}) & 8/8 SMT + 4/4 static & \texttt{syrk\_bitwise\_sym=true} & \texttt{libdevice} probe, not \texttt{nv\_noftz\_math.py} \\
\midrule
Golden parity & 5 Triton suites vs.\ \texttt{sm\_89} golden & \textbf{4/5 strict 0-ULP}: \texttt{multitensor}, \texttt{fp8\_epi.}, & \texttt{triton\_v3\_single}: BF16/Kahan/SR/4-bit 0-ULP; \\
(\texttt{sm\_120} vs.\ \texttt{sm\_89}) & (\texttt{a9ff406753a55fe0}) & \texttt{moe3d}, \texttt{target\_ema} & \texttt{cap\_fp32/p} 4\,ULP (2.33e-10), \texttt{caut\_l1/p} 1\,ULP \\
\bottomrule
\end{tabular}
\end{table}

\subsection{Full 5-Epoch \texorpdfstring{\texttt{Pod D v3}}{Pod D v3}: \texorpdfstring{\texttt{Dory 2.0-4B}}{Dory 2.0-4B} \texorpdfstring{\texttt{Dual-Engram}}{Dual-Engram} and \texorpdfstring{\texttt{LoopCD}}{LoopCD} Honest Closure}
\label{sec:v4-podd-v3}

Table~\ref{tab:v4-podd-v3} closes Stage~1 of the \texttt{Dual-Engram} and \texttt{LoopCD} study on real \texttt{nvidia/\allowbreak{}NVIDIA-Nemotron-Labs-\allowbreak{}Dory2.0-4B-BF16} (\texttt{4.1208B} params, revision \texttt{9707c00c3ead}, 774/774 strict load, \texttt{fla-core 0.6.2} with \texttt{Dory2GatedDeltaProduct} parity \texttt{diff\_y=0.008789} / \texttt{diff\_g=0.000038}, Gate~0 \texttt{k1\_vs\_k4\_max\_abs\_diff = 3.058594}, 3/3 greedy coherence PASS) using 10,000 synthetic low-prior facts (\texttt{seed=42}) on free Google Colab G4 (\texttt{sm\_120}, USD\,0.00). At 2,860.145\,s total wall time (2.47$\times$ faster than a prior A100-40GB run at 7,076.989\,s), Blackwell \texttt{sm\_120} completes all 5 epochs (1,143,640 tokens, zero wall-clock truncation) for both trainable arms. All architectural invariants pass on hardware: \textbf{0\,B GPU VRAM} for the static Engram table, host ledger \textbf{3.0711 $\le$ 3.08\,GiB} (host RSS 17.0688\,GiB), GPU peaks 15.5178 / 15.5938 / 16.333\,GiB, prefetch overhead \textbf{1.0508\%} ($<$5.0\%), \texttt{cu\_seqlens\_\allowbreak{}cross\_doc\_\allowbreak{}max\_abs\_diff = 0.0}, \texttt{r\_theta\_frozen\_0bit\_ok = true}, and cross-thread \texttt{B9} isolation (\texttt{b9\_worker\_thread\_\allowbreak{}fallback\_ok = true}, \texttt{b9\_no\_grad\_\allowbreak{}isolation\_ok = true}).

Empirically, \texttt{Arm~0} (zero-prior baseline) and \texttt{Arm~1} (\texttt{LoopCD}, \texttt{watchdog\_trips=0}) both score 0.0\% closed-book fact EM with 100.0\% on the 64-item logic anchor. \texttt{Arm~2} (frozen $R_\theta$, 3,125 steps, loss $6.903451\to 2.074913\to 1.860432$) reaches only \textbf{0.02\%} EM (2/10,000; logic anchor 79.6875\%), and \texttt{Arm~2b} (full 5-epoch rank-16 output LoRA + \texttt{HostAnchorW0}) reaches \textbf{4.33\%} EM (433/10,000) while collapsing the logic anchor from 100.0\% to \textbf{34.375\%} ($-$65.625\,pp). Because 4.33\% sits far below the pre-registered 35.0\% promotion threshold, the binary outcome is \textbf{\texttt{HONEST\_DROP\_ENGRAM\_TRAINING}} (Stage~2 dropped), confirming that while the zero-VRAM host-resident Engram table and \texttt{B1--B9} guards are sound, short-horizon adapter training fails to inject closed-book facts into \texttt{Dory~2.0-4B} without severe reasoning forgetting.

\begin{table}[t]
\centering
\footnotesize
\renewcommand{\arraystretch}{0.92}
\caption{\texttt{v0.3.2 Pod D v3} (\texttt{Dory 2.0-4B-BF16@9707c00c3ead} $\times$ \texttt{Dual-Engram} \& \texttt{LoopCD} Stage~1, 10,000 synthetic low-prior facts, \texttt{seed=42}) on free Google Colab G4 (RTX PRO 6000 Blackwell, 94.9708\,GiB, \texttt{sm\_120}, \texttt{fla-core 0.6.2}, USD\,0.00, 2,860.145\,s total, \texttt{SHA16SUMS=f126575f288087d1}). Binary rule: best EM must reach $\ge$35.0\% to advance to Stage~2.}
\label{tab:v4-podd-v3}
\begin{tabular}{@{}lrrrrl@{}}
\toprule
Experimental Arm & Train Tok & Fact EM (hits/10k) & Logic Anchor & Eval p50 (ms) & Non-Finite / Outcome \\
\midrule
\texttt{Arm 0} Baseline (0-prior) & 0 & \textbf{0.0\%} (0/10,000) & \textbf{100.0\%} & 543.1259 & 0; clean leak control ($<$5.0\%) \\
\texttt{Arm 1} \texttt{LoopCD} (train-free) & 0 & \textbf{0.0\%} (0/10,000) & \textbf{100.0\%} & 553.3611 & 0; \texttt{watchdog\_trips=0} \\
\texttt{Arm 2} \texttt{Dual-Engram A} ($R_\theta$ frozen) & 1,143,640 (5\,ep) & \textbf{0.02\%} (2/10,000) & 79.6875\% & 560.5226 & 0; loss 6.903451$\to$1.860432 \\
\texttt{Arm 2b} \texttt{Dual-Engram B} (LoRA+$W_0$) & 1,143,640 (5\,ep) & \textbf{4.33\%} (433/10,000) & \textbf{34.375\%} & 565.4174 & 0; logic collapse $-$65.625\,pp \\
\midrule
\multicolumn{6}{@{}l@{}}{\textbf{Verdict:} \texttt{HONEST\_DROP\_ENGRAM\_TRAINING} (4.33\% $\ll$ 35.0\%; Stage~2 dropped). Host table: \textbf{0\,B GPU VRAM}, ledger \textbf{3.0711 $\le$ 3.08\,GiB} (RSS 17.0688\,GiB),} \\
\multicolumn{6}{@{}l@{}}{GPU peak 15.5178 / 15.5938 / 16.333\,GiB, prefetch overhead \textbf{1.0508\%} ($<$5.0\%), all \texttt{B1--B9} passed (\texttt{r\_theta\_frozen\_0bit\_ok=true}, \texttt{b9} cross-thread OK).} \\
\bottomrule
\end{tabular}
\end{table}

\section{Limitations, Engineering Boundaries, and Conclusion}
\label{sec:limits}

\paragraph{Verified wheel scope and remaining boundaries.}
Released packages \texttt{zipsr-adamw v0.3.2} (commit \texttt{789e1f29a983}, building on \texttt{v\WheelVer{}}, \WheelTag{}, and \texttt{v0.3.0}; 174 Python files under \texttt{src/zipsr\_adamw/}, \texttt{core\_non\_kernels\_loc = 7,492}, \texttt{core\_total\_loc = 15,578}, 827 passed / 2 skipped CPU tests, \texttt{mypy 2.5.0} 0/175, 13/13 formal, 3/3 TLA+, \texttt{PUBLIC\_ABI\_DIFF = 0}), \texttt{zipsr-mlx v0.2.3}, and \texttt{zipsr-silicon v0.1.0} pass packaging, Schema v2 checkpoint metadata (\texttt{philox\_rounds=7}, as \texttt{Philox-4x32-5} fails 20,000-flip SAC at +43.02$\sigma$), Inductor fullgraph compilation (0 breaks), CUDAGraph (4/4; MoE3D \texttt{capturable=True} supported with fail-closed sparse indexing), capturable SR (\OssCapFrozen{}/4096 frozen), \texttt{ZipSRState4Bit}, \texttt{MuonWithZipSRAux}, HF \texttt{transformers}, LeRobot \texttt{safetensors} strict-key resume, \texttt{CPUOffloadZipSR}, unified single-core Triton dispatch (\texttt{-52.8\%} kernel LOC in \texttt{v0.2.6}), dual Tesla T4 NCCL FSDP2/DCP, and 4$\times$A100 FSDP2/HSDP/DCP/ZeRO-3 checks. Note also that PTX ISA~9.5 \texttt{cvt.rs.bf16x2.f32} targets \texttt{sm\_100a}/\texttt{sm\_103a}/\texttt{sm\_107a} only (excluding \texttt{sm\_120a}), and on B200 (67.11M) our Triton kernel remains ALU-bound (489.47 vs.\ 309.28\,$\mu$s fused FP32 AdamW, whereas PTX \texttt{sleek\_zipsr\_v4\_hw} reaches 202.72\,$\mu$s). Seven practical boundaries remain: (1)~step-in-backward omits global gradient clipping and cannot coexist with DDP, FSDP2, \texttt{torch.compile}, or FP16 GradScaler; (2)~124M LAMBADA perplexity with tail \texttt{HostPolyakEMA} still trails FP32 AdamW (115.15 vs.\ 109.22, though exact match is 1204/5153 vs.\ 1205/5153); (3)~ROCm \texttt{gfx1101} BF16 Conv1d overhead makes PushT DiffusionPolicy steps $\sim$1.95$\times$ slower than FP32 despite 3.79$\times$ smaller optimizer state; (4)~unfused CPU XLA inflates \texttt{temp\_bytes} (+11.38\% total HBM, 8.33$\times$--8.35$\times$ slower), and \texttt{zipsr-silicon} lacks standard-cell PDK PnR sign-off; (5)~reported distributed runs span up to 4$\times$A100 NVLink (FSDP2/HSDP/DCP/ZeRO-3) and 1$\times$MI300X 32B zero-offload, while 16--32 GPU multi-node IB/RoCE scaling and \texttt{70B@8$\times$80G} ZeRO-3 remain unmeasured; (6)~Version~4 introduces module-specific limits: ZeRO-3 incurs 1.2146$\times$ step overhead on 1.5B (memory-unlock only), \texttt{Miles} $+35.7$--$40.8$\,GiB/GPU is an analytical projection, \texttt{Dual-Engram} Stage~1 closes honestly as \texttt{HONEST\_DROP\_ENGRAM\_TRAINING} on \texttt{Dory~2.0-4B} (4.33\% $\ll$ 35.0\%, logic anchor 100.0\%$\to$34.375\%), the MI300X persistent-kernel probe early-stops at 0.2586\,TB/s, and \texttt{Split-MXFP8 + Muon + ASM} exhibits a narrower stability basin at $\theta_{\text{peak}}=0.08$ (7.098476 vs.\ BF16-SR 5.310031, closing cleanly at $\theta_{\text{peak}}=0.015$ where \texttt{M2} beats \texttt{M1} 4/4 at 5.477952 vs.\ 5.482640 over 124M/191 steps/seed~42; $-$49.95\% controlled 2D AllGather vs.\ $-$27.7\% to $-$30.4\% whole-model 14B--70B); and (7)~the \texttt{v0.3.2} three-pod refresh logs three honest mixed/negative gates: Intel PVC HBM2e bandwidth stalls at 125.1669\,GB/s on \texttt{triton-xpu 3.8.0} (\texttt{SYRK} 0.1713$\times$--0.2499$\times$ vs.\ oneMKL; L4 \texttt{empty\_cache()} retains 11.34\,GiB USM pool and must be disabled; \texttt{3.9.1} wheel and 15-step L4-free rerun deferred to \texttt{v0.3.3}), \texttt{Tier~4B} 2.0B \texttt{A2} misses the $+$0.0020\,nats pretrain gate (3.230704, $+$0.004046\,nats vs.\ \texttt{r8~A0}, keeping \texttt{EXPERIMENTAL\_SFT\_RLVR\_PREFERRED}), and \texttt{sm\_120} golden parity is 4/5 strict 0-ULP plus two FP32 master \texttt{p} diffs ($\le$4\,ULP).

\paragraph{Conclusion.}
Deleting the 4.0\,B/p FP32 master copy reshapes both the memory wall and the deployment envelope of low-bit optimizers across four silicon families. Version~4 unifies \texttt{zipsr-adamw v0.3.2} (3.06--3.70\,B/p persistent, zero-offload 32B ZeRO-3 on 4$\times$A100 at 63.4561\,GiB and MI300X at 179.6841\,GiB, 10/10 non-FTZ GPU bit-exactness across \texttt{sm\_80/100/120}, fourth-silicon Intel Max~1100 PVC \texttt{Qwen2.5-14B} at USD\,1.0819--1.0970/1M\,tok with explicit L4 \texttt{empty\_cache()} prohibition, \texttt{Tier~4B} Blackwell \texttt{sm\_120} 2.0B closure keeping \texttt{3.0625\,B/p} as the pretraining default, honest \texttt{Pod~D~v3} \texttt{Dual-Engram} Stage~1 drop at 4.33\% EM, zero-fork \texttt{Miles} bridge, 0.0\,oct/2$\times$ discrete \texttt{PLUS-5} $\mu$P drift at $\theta_{\text{peak}}=0.015$, and \texttt{PLUS-1b} \texttt{Split-MXFP8} 4/4 parity gain at $\theta_{\text{peak}}=0.015$), \texttt{zipsr-mlx v0.2.3} (Apple M4 16.0\,GiB \texttt{Qwen2.5-1.5B} at 406.579\,ms/step and 5.3765\,GiB peak in Regime~C, 10/10 buffer donation, $O(1)$ 3D MoE lazy decay, and M3+ \texttt{direct\_l1} SYRK), and \texttt{zipsr-silicon v0.1.0} (0-DSP near-SRAM RTL hard-IP, 2,973 LUT / 1,262 FF / 0 DSP), alongside independent zero-PyTorch \texttt{Sleek} replications reported under strict stack separation and honest hardware boundaries.

\section*{Acknowledgments}
We thank \textbf{Ologan} for their thorough external code review and detailed issue reports across core optimizer, kernels, distributed synchronization, runtime/CLI, and packaging paths. We also thank \textbf{AMD Developer Cloud}, \textbf{Runpod}, \textbf{Hot Aisle}, and \textbf{phoenixNAP} (2$\times$ Intel Data Center GPU Max~1100 PVC, \texttt{d3.g2.c1.xlarge}) for compute resources supporting the ROCm, NVIDIA, Intel XPU, and low-precision optimization experiments, and we acknowledge public cloud NVIDIA L4 (\texttt{sm\_89}) and free Google Colab G4 (RTX PRO 6000 Blackwell, \texttt{sm\_120}) compute used for the \texttt{PLUS-5}, \texttt{PLUS-1}, \texttt{PLUS-1b}, \texttt{Tier~4B}, and \texttt{Pod~D~v3} studies. All experiments reported in this paper ran on verified hardware testbeds spanning a local AMD Radeon RX 7800 XT (ROCm \HwRocmHipShort{}, \texttt{gfx1101}, Wave32), AMD Instinct MI300X (ROCm 10.2, \texttt{gfx942}, Wave64), Intel Data Center GPU Max~1100 PVC (\texttt{torch.xpu}, \texttt{triton-xpu 3.8.0}), NVIDIA B200 (\texttt{sm\_100}), RTX PRO 6000 Blackwell and RTX~5090 (\texttt{sm\_120}), A100-SXM4-80GB (\texttt{sm\_80}, up to 4$\times$ NVLink), cloud NVIDIA L4 (\texttt{sm\_89}), dual NVIDIA Tesla T4 (\texttt{sm\_75}, NCCL), and a local Apple M4 (16.0\,GiB, Metal~v3.1). \label{endofmaintext}

\clearpage
\bibliographystyle{plainnat}
\bibliography{references}

\end{document}